\documentclass[10pt,twocolumn,letterpaper]{article}
\usepackage[pagenumbers]{cvpr} 

\usepackage{cuted} 

\usepackage{currfile} 

\usepackage{caption} 
\usepackage{multirow}
\usepackage{float}
\usepackage{needspace}
\definecolor{cvprblue}{rgb}{0.21,0.49,0.74}
\usepackage[pagebackref,breaklinks,colorlinks,allcolors=cvprblue,hypertexnames=false]{hyperref}

\def\confName{CVPR}
\def\confYear{2027}

\title{DF³-3DGS: Learning from Cross-View Inconsistency for Distractor-free Feed-forward 3D Gaussian Splatting}

\author{
Wenjie Mu\textsuperscript{1,}\thanks{Equal contribution.} \quad
Tong Wu\textsuperscript{1,$\ast$} \quad
Jingxiao Han\textsuperscript{1} \quad
Zhan Li\textsuperscript{1} \quad
Ziniu Liu\textsuperscript{1} \quad
Chuanzhou Su\textsuperscript{2} \quad
Xuanyi Shen\textsuperscript{3} \\
Fan Lu\textsuperscript{1} \quad
Junqiao Zhao\textsuperscript{1,}\thanks{Corresponding author.} \quad
Tiantian Feng\textsuperscript{1} \quad
Chen Ye\textsuperscript{1} \quad
Guang Chen\textsuperscript{1,4} \\[4pt]
\textsuperscript{1}Tongji University \quad
\textsuperscript{2}The University of Hong Kong \\
\textsuperscript{3}Columbia University \quad
\textsuperscript{4}Shanghai Innovation Institute
}

\begin{document}
\maketitle

\begin{abstract}
Existing geometry backbone-based feed-forward neural rendering methods exhibit strong geometric modeling capabilities but remain vulnerable to unreliable observations in distractor-corrupted scenes, causing reconstruction degradation;
although distractor-free feed-forward methods can handle transient distractors, they rely heavily on external semantic or pose priors. 
We propose DF³-3DGS, a feed-forward 3D Gaussian Splatting (3DGS) framework that directly recovers static 3D Gaussians from unposed multi-view images containing distractors.
Our key observation is that pretrained geometry backbones implicitly encode discriminative cues related to geometric consistency, 
yielding distinguishable feature responses between transient distractors and static structures, which enables reliable distractor awareness without external priors.
Driven by this, we design a distractor-free training strategy:
we train a lightweight distractor head on the geometry backbone's output features in a self-supervised manner to localize distractors;
then use its predictions to restrict distractor propagation in cross-view interactions while gating the opacities of their corresponding Gaussians to eliminate residual distractors.
Importantly, to prevent such explicit intervention from degrading reconstruction performance in static scenes, we distill this robust modeling capability into the base feed-forward model, achieving effective distractor suppression while preserving the model's original geometric modeling capability and inference efficiency.
Experiments show that DF³-3DGS outperforms existing baselines in distractor-corrupted scenes while maintaining performance comparable to the base feed-forward model on static scenes, exhibiting broad scene applicability.

\end{abstract}    
\section{Introduction}
To overcome the per-scene optimization of vanilla Neural Radiance Fields (NeRF) \cite{mildenhall2021nerf} and 3D Gaussian Splatting (3DGS) \cite{kerbl20233d}, feed-forward neural rendering methods have emerged \cite{xu2024murf,tanay2024global,chen2025explicit,charatan2024pixelsplat,chen2024mvsplat,zhao2025generalizable,chen2024lara}, directly predicting scene representations from sparse inputs and improving inference efficiency while maintaining reconstruction quality. 
Building upon this, recent studies have incorporated pretrained geometry backbones to enhance geometry modeling capabilities, e.g., NoPoSplat \cite{ye2025no} with MASt3R \cite{leroy2024grounding}, AnySplat \cite{jiang2025anysplat} with VGGT \cite{wang2025vggt} and YoNoSplat \cite{ye2026yonosplat} with $\pi^3$ \cite{wang2026pi}.
However, these methods typically assume static scenes \cite{bao20253d,xiao2026neural}, whereas real-world scenes often contain transient distractors such as pedestrians and vehicles, which disrupt cross-view correspondences and introduce erroneous supervision, causing reconstruction degradation.

Distractor-free methods such as NeRF on-the-go \cite{ren2024nerf}, WildGaussians \cite{kulhanek2024wildgaussians} and SpotLessSplats \cite{sabour2025spotlesssplats} mitigate the impact of distractors on scene reconstruction through uncertainty modeling, learnable embeddings and robust feature optimization, respectively.
However, such methods require costly per-scene optimization and struggle to generalize to unseen scenes \cite{chen2024nerf,xu2024wild,dahmani2024swag,fu2025robustsplat,wang2025desplat,chen2026dgshpc,wang2025degauss}.
Recent studies have explored distractor-free feed-forward methods.
MU-GeNeRF \cite{MU2026GeNeRF} decouples source- and target-view uncertainties to modulate supervision for distractor suppression;
DGGS \cite{bao2026distractorfree} prunes Gaussians to remove distractors using binary masks derived from 3D consistency and semantic priors; 
GenWildSplat \cite{gupta2026genwildsplat} employs a frozen semantic segmentation network to filter specific distractor categories.
Nevertheless, the above methods rely heavily on ground-truth poses or external semantic priors, limiting their generalization and practicality in real-world scenes.

Some recent studies have found that pretrained geometry backbones can capture motion-related cues when establishing cross-view correspondences. 
Easi3R \cite{chen2025easi3r} discovers that DUSt3R's \cite{wang2024dust3r} cross-attention reflects camera and object motion patterns,
and accordingly achieves dynamic region segmentation and 4D reconstruction;
VGGT-$\Omega$ \cite{wang2026vggt} observes that its internal representations can distinguish moving regions from static backgrounds without ground-truth supervision. 
However, these works have neither thoroughly analyzed the relationship between cross-view interactions and these internal responses, nor leveraged them for distractor awareness across different motion states.

In this paper, we propose DF³-3DGS, a feed-forward 3DGS framework that directly recovers a static 3D Gaussian representation from unposed multi-view images containing distractors.
We observe that pretrained geometry backbones implicitly encode discriminative cues related to geometric consistency, 
yielding distinguishable feature responses between transient distractors and static structures, which enables reliable distractor awareness without external priors. 
Based on this, we design a distractor-free training strategy:
we train a lightweight distractor head on the geometry backbone's output features in a self-supervised manner to localize distractors;
then use its predictions to restrict distractor propagation in cross-view interactions while gating the opacities of their corresponding Gaussians to eliminate residual distractors.
Importantly, to prevent such explicit intervention from degrading reconstruction performance in static scenes, we distill this robust modeling capability into the base feed-forward model, achieving effective distractor suppression while preserving the model's original geometric modeling capability and inference efficiency.
Experiments show that DF³-3DGS remains robust to distractors across different semantic categories, outperforming existing baselines; meanwhile, it maintains performance comparable to the base feed-forward model in static scenes, demonstrating broad scene applicability.


\section{Related Work}
\paragraph{Feed-forward Neural Rendering}
Feed-forward neural rendering has recently attracted considerable attention for its efficient inference and strong generalization  \cite{miao2025evolsplat,min2024epipolar,tang2025hisplat,jia2025h3r,liu2025monosplat,xu2025depthsplat,zhang2025transplat}. 
Methods such as GDB-NeRF \cite{fang2025depth}, MuGS \cite{lou2025mugs} and MVSGaussian \cite{liu2024mvsgaussian} achieve high-quality sparse-view reconstruction through depth guidance and multi-view feature aggregation. 
Subsequently, CoPoNeRF \cite{hong2024unifying}, SelfSplat \cite{kang2025selfsplat} and PF3plat \cite{hong2025pf3plat} extend feed-forward architectures to unposed inputs, eliminating the dependence on ground-truth camera poses. 
Recent methods further incorporate pretrained geometry backbones to enhance geometric modeling capabilities: SPFSplat \cite{huang2025no} adopts MASt3R \cite{leroy2024grounding}, AnySplat \cite{jiang2025anysplat} leverages VGGT \cite{wang2025vggt} and YoNoSplat \cite{ye2026yonosplat} employs $\pi^3$ \cite{wang2026pi}, delivering impressive performance in challenging large-baseline and unconstrained-view scenarios \cite{lin2026depth}.
However, these methods remain constrained by the static-scene assumption and lack approaches to identifying and handling unreliable observations, struggling with complex scenes containing transient distractors.

\paragraph{Distractor-free 3D Reconstruction}
Early distractor-free methods aim to mitigate transient distractors during scene reconstruction:
RobustNeRF \cite{sabour2023robustnerf} treats distractors as outliers and filters them during optimization using a robust loss; NeRF on-the-go \cite{ren2024nerf} predicts pixel-wise uncertainty to dynamically modulate supervision for distractor suppression; 
GS-W \cite{zhang2024gaussian} and WildGaussians \cite{kulhanek2024wildgaussians} introduce appearance and transient embeddings to separate static structures from transient distractors.
Nevertheless, these methods are built upon the per-scene optimization paradigm and lack cross-scene generalization capabilities \cite{tang2026dronesplat+,zhang2025rgs,li2025modeling,chen2022hallucinated,li2026robust,yang2023cross,lin2025hybridgs}.
Recent works have shifted towards feed-forward architectures:
MU-GeNeRF \cite{MU2026GeNeRF} leverages ground-truth poses to verify multi-view consistency for distractor awareness and suppresses their impact via a heteroscedastic loss; 
DGGS \cite{bao2026distractorfree} predicts binary masks using cross-view 3D consistency and semantic priors, and prunes Gaussians accordingly to remove distractors; 
GenWildSplat \cite{gupta2026genwildsplat} employs a frozen semantic segmentation network to filter specific distractor categories; 
WildRayZer \cite{chen2026wildrayzer} predicts motion masks from reconstruction residuals of a frozen static renderer and masks dynamic objects in token space. 
In contrast, DF³-3DGS exploits cross-view geometric consistency within pretrained geometry backbones for distractor awareness, requiring no external priors and handling transient distractors across diverse semantic categories and motion states.
Moreover, unlike RobustVGGT \cite{han2026emergent}, which leverages geometric consistency to perform outlier view rejection, DF³-3DGS achieves finer-grained intra-view local distractor suppression.
\begin{figure*}[t]
  \centering
  \begin{subfigure}[t]{.325\textwidth}
    \centering
    \includegraphics[width=\linewidth]{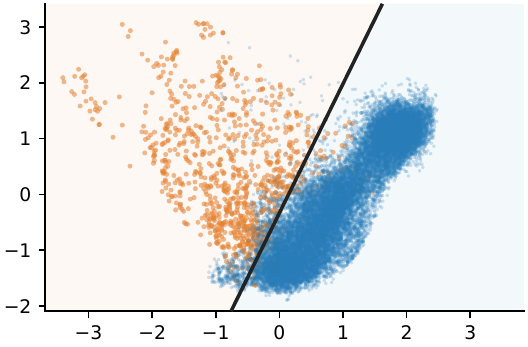}
    \caption{Cross-View Interaction}\label{fig:l35_scatter_cross_view}
  \end{subfigure}\hfill
  \begin{subfigure}[t]{.325\textwidth}
    \centering
    \includegraphics[width=\linewidth]{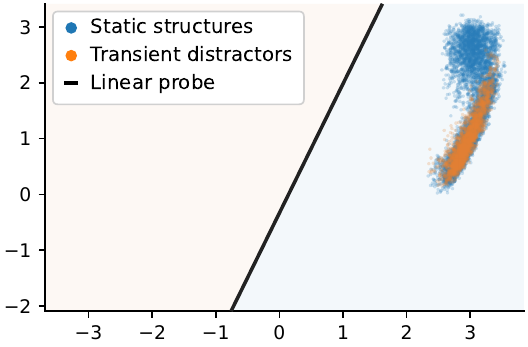}
    \caption{Restricted Interaction (w/o probe retraining)}\label{fig:l35_scatter_fixed}
  \end{subfigure}\hfill
  \begin{subfigure}[t]{.325\textwidth}
    \centering
    \includegraphics[width=\linewidth]{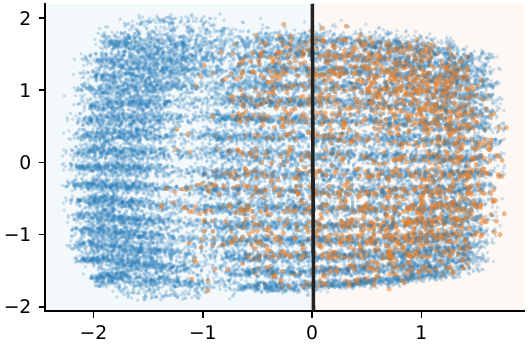}
    \caption{Restricted Interaction (w/ probe retraining)}\label{fig:l35_scatter_retrained}
  \end{subfigure}
  \vspace{-4pt} 
  \caption{\textbf{Feature separability analysis.} The 35th-layer features are projected into a 2D space via PCA, showing the distributions under cross-view interaction and restricted interactions; 
  for (c), the PCA projection is re-fitted following probe retraining.
  Under cross-view interaction, transient distractors and static structures are linearly separable, whereas they are highly entangled under restricted interactions.}
  \label{fig:l35_scatter}
\end{figure*}

\section{Observation}
\label{sec:obser}
\begin{figure}[!htbp]
  \centering
  \includegraphics[width=0.98\linewidth]{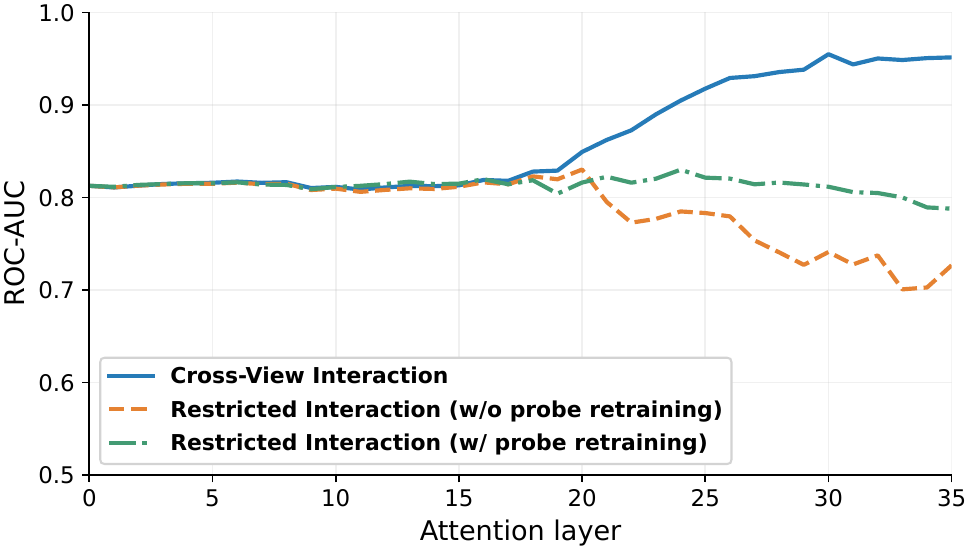}
  \vspace{-4pt} 
  \caption{\textbf{Effect of cross-view interaction on feature separability.} We report the linear probe ROC-AUC across attention layers under cross-view interaction and restricted interactions. The results show that deeper-layer feature separability strongly depends on geometric consistency established via cross-view interactions. Note that Layer 0 captures single-view DINO \cite{oquab2024dinov} semantics.}
  \label{fig:layer_auc}
\end{figure}

We investigate a fundamental issue: given a set of unposed views $\mathcal I=\{I_i\}_{i=1}^{N}$, does the pretrained geometry backbone contain cues capable of distinguishing transient distractors from static structures, and how do these cues relate to cross-view interactions?
To investigate this, we conduct a diagnostic analysis using the frozen YoNoSplat \cite{ye2026yonosplat}. 
Specifically, we extract intermediate representations $\mathbf h_{\ell,p}$ from different attention layers and train a linear probe for each layer using ground-truth masks as supervision:
\begin{equation}
y_{\ell,p}=\sigma\left(\mathbf w_\ell^\top\mathbf h_{\ell,p}+\mathbf b_\ell\right)
\label{eq:linear_probe}
\end{equation}
where $y_{\ell,p}$ represents the predicted probability that spatial token $p$ at $\ell$-th attention layer belongs to a distractor region; 
$\mathbf w_\ell$ and $\mathbf b_\ell$ are the learnable parameters of the $\ell$-th layer probe; and $\sigma$ is the Sigmoid function.
We train the linear probes on a subset of scenes from the RobustNeRF \cite{sabour2023robustnerf} and DAVIS \cite{pont20172017} datasets, and evaluate them on unseen scenes to assess the separability of transient distractors and static structures across different attention layers' feature spaces.

\begin{figure}[!htbp]
  \centering
\begin{minipage}{\linewidth}
\centering
\setlength{\tabcolsep}{0pt}
\begin{tabular}{@{}r@{\hspace{.008\linewidth}}c@{\hspace{.010\linewidth}}c@{\hspace{.010\linewidth}}c@{\hspace{.010\linewidth}}c@{\hspace{.010\linewidth}}c@{}}
\rotatebox[origin=c]{90}{\parbox[c]{.17\linewidth}{\centering\scriptsize Input view}} &
\raisebox{-.5\height}{\includegraphics[width=.18\linewidth]{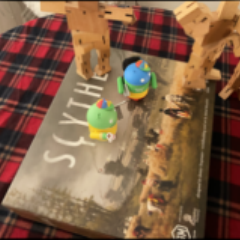}} &
\raisebox{-.5\height}{\includegraphics[width=.18\linewidth]{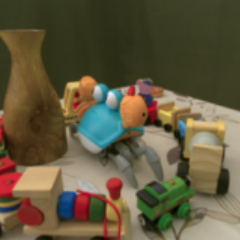}} &
\raisebox{-.5\height}{\includegraphics[width=.18\linewidth]{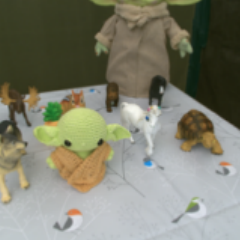}} &
\raisebox{-.5\height}{\includegraphics[width=.18\linewidth]{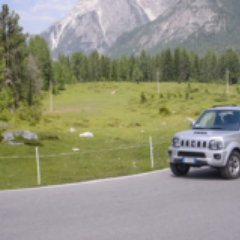}} &
\raisebox{-.5\height}{\includegraphics[width=.18\linewidth]{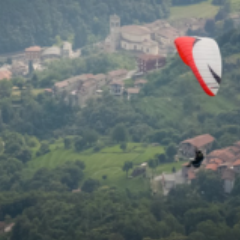}} \\\noalign{\vskip .5pt}
\rotatebox[origin=c]{90}{\parbox[c]{.17\linewidth}{\centering\scriptsize GT mask}} &
\raisebox{-.5\height}{\includegraphics[width=.18\linewidth]{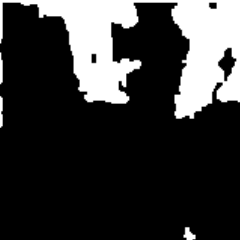}} &
\raisebox{-.5\height}{\includegraphics[width=.18\linewidth]{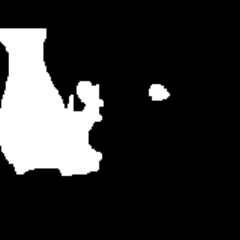}} &
\raisebox{-.5\height}{\includegraphics[width=.18\linewidth]{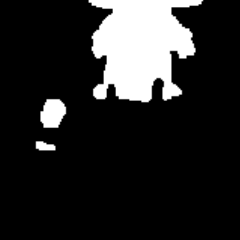}} &
\raisebox{-.5\height}{\includegraphics[width=.18\linewidth]{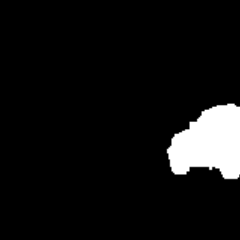}} &
\raisebox{-.5\height}{\includegraphics[width=.18\linewidth]{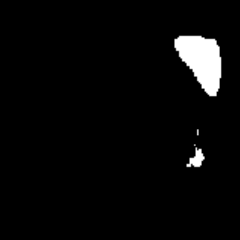}} \\\noalign{\vskip .5pt}
\rotatebox[origin=c]{90}{\parbox[c]{.17\linewidth}{\centering\scriptsize Cross-view}} &
\raisebox{-.5\height}{\includegraphics[width=.18\linewidth]{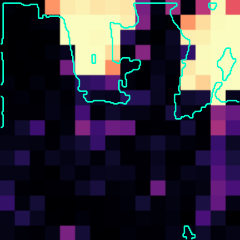}} &
\raisebox{-.5\height}{\includegraphics[width=.18\linewidth]{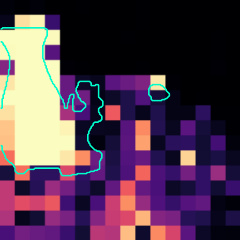}} &
\raisebox{-.5\height}{\includegraphics[width=.18\linewidth]{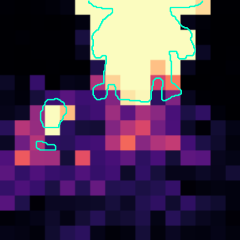}} &
\raisebox{-.5\height}{\includegraphics[width=.18\linewidth]{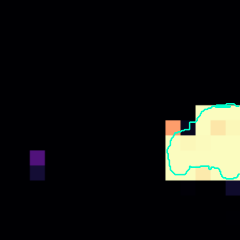}} &
\raisebox{-.5\height}{\includegraphics[width=.18\linewidth]{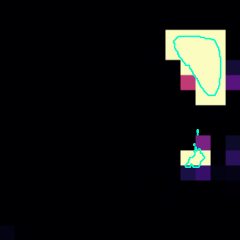}} \\\noalign{\vskip .5pt}
\rotatebox[origin=c]{90}{\parbox[c]{.18\linewidth}{\centering\scriptsize Restr. w/o retr.}} &
\raisebox{-.5\height}{\includegraphics[width=.18\linewidth]{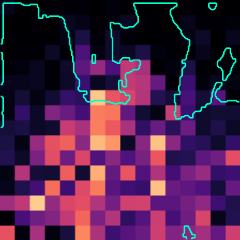}} &
\raisebox{-.5\height}{\includegraphics[width=.18\linewidth]{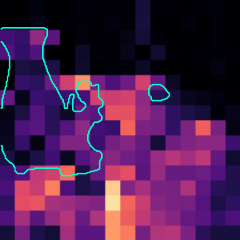}} &
\raisebox{-.5\height}{\includegraphics[width=.18\linewidth]{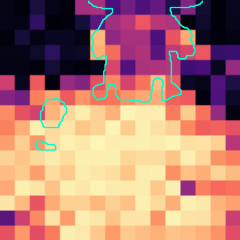}} &
\raisebox{-.5\height}{\includegraphics[width=.18\linewidth]{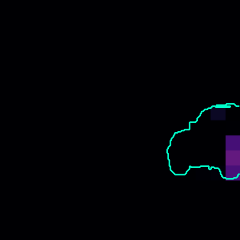}} &
\raisebox{-.5\height}{\includegraphics[width=.18\linewidth]{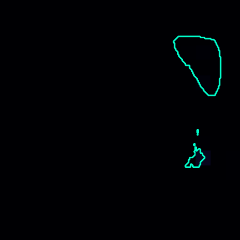}} \\\noalign{\vskip .5pt}
\rotatebox[origin=c]{90}{\parbox[c]{.18\linewidth}{\centering\scriptsize Restr. w/ retr.}} &
\raisebox{-.5\height}{\includegraphics[width=.18\linewidth]{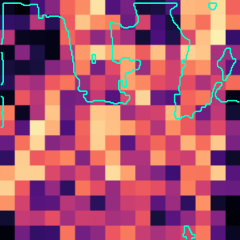}} &
\raisebox{-.5\height}{\includegraphics[width=.18\linewidth]{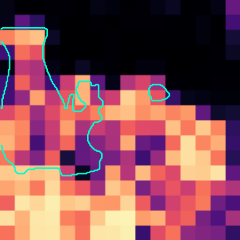}} &
\raisebox{-.5\height}{\includegraphics[width=.18\linewidth]{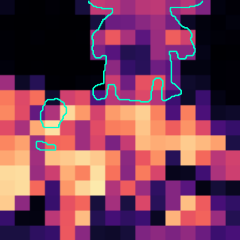}} &
\raisebox{-.5\height}{\includegraphics[width=.18\linewidth]{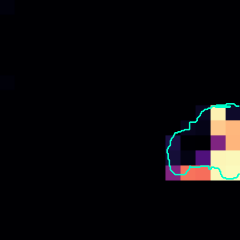}} &
\raisebox{-.5\height}{\includegraphics[width=.18\linewidth]{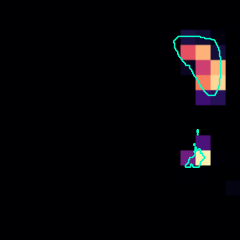}} \\
\end{tabular}
\end{minipage}

  \vspace{-4pt} 
  \caption{\textbf{Visualization of deep feature responses.}  Under cross-view interaction, feature responses highly correspond to the distractor regions, whereas restricted interaction produces disordered responses; even in the moving object-dominated DAVIS dataset (the fourth/fifth columns), its response intensity remains weaker than under normal interaction. }
  \label{fig:l35_responses}
\end{figure}

As shown in Fig.~\ref{fig:l35_scatter}(\hyperref[fig:l35_scatter_cross_view]{a}) and Fig.~\ref{fig:layer_auc}, simple linear probes can capture the distinct feature responses of transient distractors and static structures, with more pronounced separability in deeper layers.
Fig.~\ref{fig:l35_responses} further visualizes the 35th-layer feature responses (i.e., $y_{35,p}$), where high-response regions primarily correspond to distractor regions. This indicates that the internal representations of the pretrained geometry backbone contain discriminative cues with cross-scene adaptability.
To verify whether this separability benefits from cross-view interaction, we conduct a control setting: restricting global attention within individual views to block inter-view interaction.
As shown in Fig.~\ref{fig:layer_auc}, restricting cross-view interaction has marginal impact on feature separability in shallow layers, but markedly reduces it in deeper layers. 
This depth-dependent trend is consistent with prior analyses \cite{sun2026avggt,wang2026block} that early global-attention layers contribute less to cross-view correspondence than later layers. 
Even after retraining the linear probe using the control group's features, it remains significantly weaker than under normal cross-view interaction.
This suggests that such separability strongly depends on the geometric consistency established through cross-view interactions, rather than single-view semantics and appearance.
Fig.~\ref{fig:l35_scatter}(\hyperref[fig:l35_scatter_fixed]{b},\,\hyperref[fig:l35_scatter_retrained]{c}) and Fig.~\ref{fig:l35_responses} corroborate this---without cross-view interaction, feature separability between transient distractors and static structures is markedly reduced.

Based on the above observations, we find that pretrained geometry backbones implicitly encode discriminative cues related to geometric consistency through cross-view interactions, yielding markedly distinguishable feature responses between transient distractors and static structures, thereby naturally providing robust, prior-free guidance for learning distractor awareness.

\begin{figure*}[!t]
  \centering
  \includegraphics[width=\textwidth]{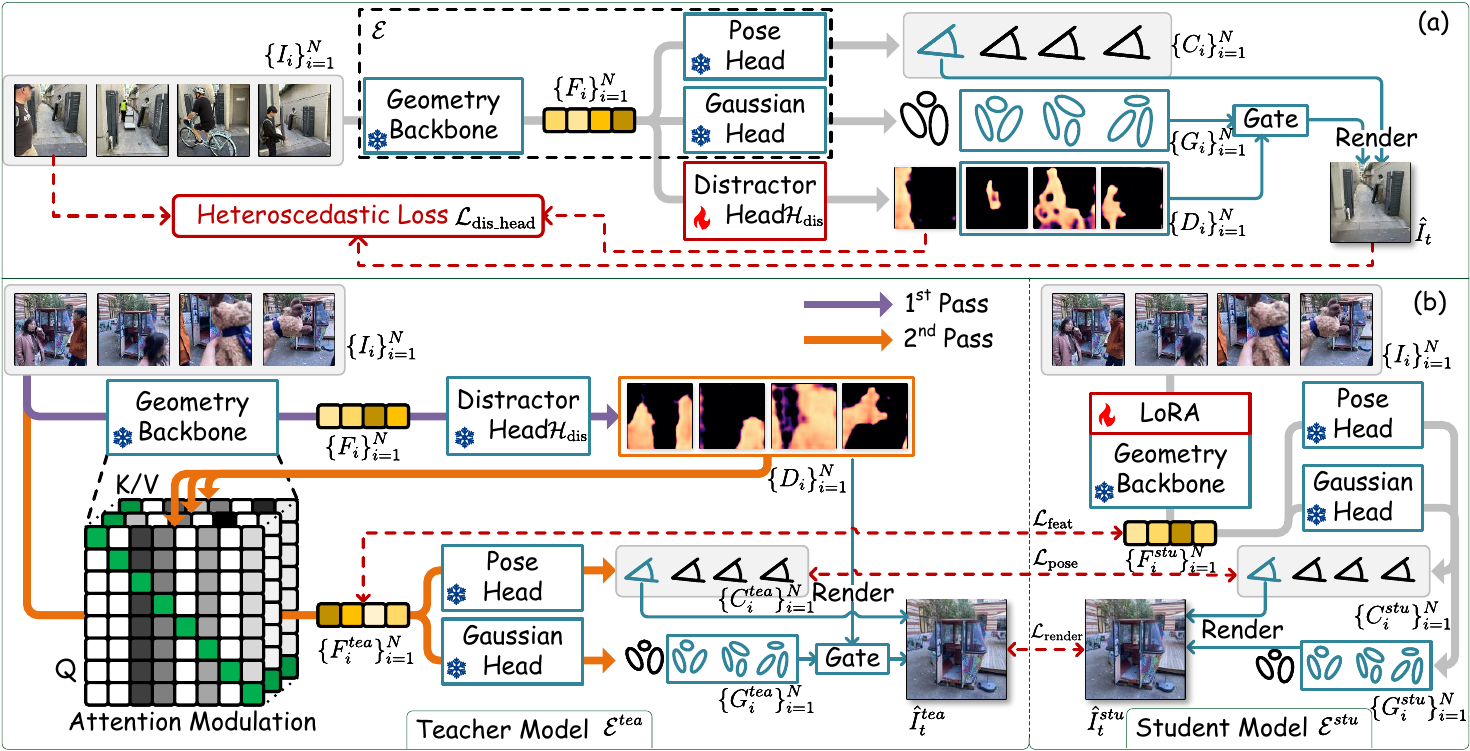}
  \vspace{-1.2em}
  \caption{\textbf{Overview of DF³-3DGS.} 
  Given a set of unposed views $\mathcal I=\{I_i\}_{i=1}^{N}$, 
  \textbf{(a)} the frozen feed-forward model $\mathcal{E}$ extracts their features $F_i$, Gaussian sets $G_i$, and camera parameters $C_i$; these outputs are then combined to construct a heteroscedastic loss to train the distractor head $\mathcal{H}_{\mathrm{dis}}$ in a self-supervised manner for distractor localization.
  \textbf{(b)} After training $\mathcal{H}_{\mathrm{dis}}$, the first forward pass predicts distractor maps $D_i$, and the second pass uses $D_i$ to modulate attention computation and gate corresponding Gaussians' opacities, producing the distractor-free teacher model $\mathcal{E}^{tea}$;
  a student model $\mathcal{E}^{stu}$ is then initialized from $\mathcal{E}$ to acquire the robust modeling capability of $\mathcal{E}^{tea}$ via multi-level distillation losses, enabling it to recover reliable scene geometry without explicit intervention. }
  \label{Fig:arch}
  \vspace{-0.2em}
\end{figure*}
\section{Methods}
Fig.~\ref{Fig:arch} shows the DF³-3DGS pipeline.
First, to learn distractor awareness, we train a lightweight distractor head $\mathcal{H}_{\mathrm{dis}}$ using the output features of the frozen feed-forward model $\mathcal E$ by minimizing a heteroscedastic loss (Sec. \ref{sec:learning}).
Next, we use the predictions of $\mathcal{H}_{\mathrm{dis}}$ to restrict distractor propagation within the geometry backbone (Sec. \ref{sec:attention}) and gate the opacities of the corresponding Gaussians during rendering, thereby constructing a distractor-free teacher model $\mathcal E^{tea}$.
Finally, we transfer the robust modeling capability of $\mathcal E^{tea}$ to the student model $\mathcal{E}^{stu}$ via a multi-level distillation loss (Sec. \ref{sec:distillation});
at inference, it requires neither the distractor head nor explicit intervention, enabling robust scene reconstruction in a single feed-forward pass.

\subsection{Learning Distractor Awareness}
\label{sec:learning}
We train a lightweight distractor head to predict the spatial distribution of transient distractors in each view.
Concretely, we use $\mathcal E$ to jointly encode all views $\mathcal I$, obtaining their features $F_i$, Gaussian sets $G_i$ and camera parameters $C_i$:
$\{F_i, G_i,C_i\}_{i=1}^{N} = \mathcal E (\mathcal I)$;
since $F_i$ encodes the geometric consistency formed by cross-view interactions, we introduce a lightweight distractor head $\mathcal H_{\mathrm{dis}}$ to predict continuous distractor maps:
\begin{equation}
D_i = \mathcal H_{\mathrm{dis}}(F_i), \qquad D_i\in[0,1]^{H\times W}
\label{eq:eq2}
\end{equation}
For a target view $I_t$, where $t\in\{1,\ldots,N\}$, we exclude its own Gaussian set $G_t$ and render solely using the remaining source views $\{I_i\}_{i \neq t}$, thereby preventing the transient distractors in $I_t$ from being directly fitted by its own Gaussians $G_t$.
Let $\alpha_i$ denote the opacity in the Gaussian set $G_i$; we gate it based on $D_i$: $\tilde{\alpha}_i = (1-D_i)\odot\alpha_i$, obtaining the Opacity-Gated $\tilde{ G}_i$.
The rendering process can be expressed as:
\begin{equation}
\hat I_t = \mathcal R \left( \bigcup_{\substack{i= 1,i\ne t}}^{N} \tilde{G}_i, C_t \right)
\label{eq:eq3}
\end{equation}
where $\mathcal R$ denotes the differentiable rasterizer \cite{kerbl20233d}.
Since transient distractors cannot be consistently explained by the source views, their corresponding regions produce larger reconstruction errors.
Therefore, following the heteroscedastic loss formulation in \cite{martin2021nerf,kim2023up}, we utilize $D_t$ to adaptively modulate the supervision to train the distractor head:

\begin{equation}
\mathcal{L}_{\mathrm{dis\_head}} = \frac{\Vert{}I_t - \hat I_t\Vert{}_2^2}{2\sigma_t^2} + \log\sigma_t, \quad \sigma_t^2 = \frac{\sigma_0^2}{1-D_t}
\end{equation}
Here, $\sigma_0^2$ denotes the base residual variance for static pixels; a larger $D_t$ adaptively down-weights the reconstruction error, while the $\log\sigma_t$ term avoids the trivial solution $D_t\equiv1$.

\subsection{Distractor-Aware Attention Modulation}
\label{sec:attention}
After training the distractor head $\mathcal H_{\mathrm{dis}}$, directly using $D_i$ to gate the corresponding Gaussians' opacities suppresses distractors at the rendering level but cannot inhibit their propagation within the geometry backbone.
We therefore modulate the attention computation using $D_i$ to restrict distractor propagation in cross-view interaction.
Specifically, we first average $D_i$ across the patch dimension to obtain the token-level distractor map $\bar D_i$;
for simplicity, the image tokens across all views $\mathcal I$ are flattened and denoted as $\{T_j\}_{j=1}^{J}$, with $\bar D_j$ representing the distractor value for token $T_j$.
We then let \(q,k\in\{1,\ldots,J\}\) index the $\mathbf{Q}$uery and $\mathbf{K}$ey/$\mathbf{V}$alue tokens, respectively, and modulate attention using the distractor map $\bar D$:
\begin{equation}
s_{qk}=\frac{\mathbf Q_{T_q}^{\top}\mathbf K_{T_k}}{\sqrt{\mathbf d}}+\log w_{qk}, \quad  w_{qk}= \begin{cases} 1-\bar D_k,&q\neq k\\ 1,&q=k \end{cases}
\label{eq:5}
\end{equation}
where $\mathbf d$ is the attention head dimension.
To prevent a token’s own contribution from being excessively suppressed, we apply diagonal preservation to leave self-attention terms ($q=k$) unmodulated, allowing each token to retain its own observation during representation updates. 
Thus, all tokens retain their $\mathbf{Q}$uery functionality, while a larger $\bar D_k$ reduces the contribution of $T_k$ as a $\mathbf{K}$ey/$\mathbf{V}$alue to other tokens. Finally, we apply Softmax normalization to obtain attention weights and compute the aggregated features:
\begin{equation}
A_{qk}=\frac{\exp(s_{qk})}{\sum_{k'=1}^{J}\exp(s_{qk'})}, \quad Y_q=\sum_{k=1}^{J}A_{qk}\mathbf V_{T_k}
\end{equation}

\subsection{Robustness Integration via Distillation}
\label{sec:distillation}
As illustrated in Fig.~\ref{Fig:arch}, based on the distractor map $D_i$ obtained from the first feed-forward pass, we modulate the attention in selected attention layers during the second feed-forward pass to restrict distractor propagation in cross-view interactions;
and further utilize $D_i$ to gate the corresponding Gaussians' opacities to eliminate residual distractors.
However, $\mathcal H_{\mathrm{dis}}$ is limited by the distractor-corrupted training distribution, and using $D_i$ for explicit intervention can impair the model's original geometric modeling capability.
To address this, we distill this robust modeling capability into the base feed-forward model, enabling reliable distractor suppression without the distractor head while maintaining reconstruction performance in static scenes.

Specifically, we define the aforementioned two-stage feed-forward pipeline as the teacher model $\mathcal E^{tea}$ and freeze its parameters;
we initialize the student model $\mathcal E^{stu}$ from the original feed-forward model $\mathcal E$, optimizing only the LoRA \cite{hu2022lora} parameters inserted into the attention layers during training.
Given the same input $\mathcal I$, the teacher and student models produce:
$\{F_i^{tea}, \tilde G_i^{tea}, C_i^{tea}\}_{i=1}^{N} = \mathcal E^{tea}(\mathcal I)$,
$\{F_i^{stu}, G_i^{stu}, C_i^{stu}\}_{i=1}^{N} = \mathcal E^{stu}(\mathcal I)$.
The distillation objective is defined as:
\begin{equation}
\mathcal L_{\mathrm{distill}} = \mathcal L_{\mathrm{feat}} + \mathcal L_{\mathrm{render}} + \mathcal L_{\mathrm{pose}}
\end{equation}
Here, $\mathcal L_{\mathrm{feat}}$ enforces feature consistency between the two models via cosine distance:
\begin{equation}
\mathcal L_{\mathrm{feat}} = 1 - \frac{F_t^{stu} \cdot F_t^{tea}}{\left\Vert{}F_t^{stu}\right\Vert{}_2 \left\Vert{}F_t^{tea}\right\Vert{}_2}\end{equation}
and $\mathcal L_{\mathrm{render}}$ constrains their respective rendering results:
\begin{equation}
\mathcal L_{\mathrm{render}} = \operatorname{MSE}\!\left(\hat I_t^{stu}, \hat I_t^{tea}\right) + \lambda\operatorname{LPIPS}\!\left(\hat I_t^{stu}, \hat I_t^{tea}\right)
\end{equation}
The $\mathcal L_{\mathrm{pose}}$ aligns their camera parameters and is formulated as: $\mathcal L_{\mathrm{pose}} = \left\Vert{} C_t^{stu} - C_t^{tea} \right\Vert{}_2^2$.
After distillation, the student model $\mathcal E^{stu}$ achieves robust scene reconstruction in a single forward pass at inference.

\section{Experiments}
\subsection{Experiment Settings}
We adopt YoNoSplat \cite{ye2026yonosplat} as the base feed-forward model $\mathcal E$. 
To train the distractor head $\mathcal H_{\mathrm{dis}}$, we use the AdamW optimizer with a learning rate of $2 \times 10^{-4}$ and a batch size of $1$ for $40 \text{k}$ iterations. 
During distillation, we use a learning rate of $1 \times 10^{-4}$, a batch size of $1$ and $10 \text{k}$ iterations.
$\sigma_0^2$ and $\lambda$ are set to $0.03$ and $0.2$, respectively.
Both training and inference take $N=6$ distractor-corrupted views as input.
We apply attention modulation to layers $\ell\in\{9, 11, 13, 15, 17, 19, 21, 23, 25, 27, 29\}$ of the geometry backbone, restricting this operation exclusively to the image tokens rather than the camera and register tokens. 
The resolution is set to $224 \times 224$, and all experiments are conducted on a single NVIDIA A6000 GPU.

\subsection{Benchmark Settings}
For distractor-corrupted scenes, we compare against three distractor-free feed-forward methods: MU-GeNeRF \cite{MU2026GeNeRF}, GenWildSplat \cite{gupta2026genwildsplat} and WildRayZer \cite{chen2026wildrayzer}.
All methods are trained on DF3DV-1K \cite{lu2026df3dv} and On-the-go \cite{ren2024nerf}, evaluated in-domain on DF3DV-41 and On-the-go, and assessed out-of-domain on RobustNeRF \cite{sabour2023robustnerf}; 
we further compare with two per-scene optimization methods: WildGaussians \cite{kulhanek2024wildgaussians} and RobustSplat \cite{fu2025robustsplat}.
For static scenes, we compare with YoNoSplat \cite{ye2026yonosplat} on RE10K \citep{zhou2018stereo} and DL3DV-140 \citep{ling2024dl3dv}.

\subsection{Comparisons with Baselines}
\paragraph{Robust Modeling Evaluation}
\begin{table*}[t]
\centering
\caption{\textbf{Quantitative comparison on distractor-corrupted scenes.} 
$\dagger$ represents direct inference using frozen pretrained weights; whereas others are trained or fine-tuned on the distractor-corrupted datasets. Additional direct inference results are provided in the Appendix.}
\vspace{-0.4em}
\label{tab:robust_modeling}
\setlength{\tabcolsep}{3pt}
\begin{tabular}{l|ccc|ccc|ccc}
\toprule
\multicolumn{1}{c|}{\multirow{2}{*}{Method}} & \multicolumn{3}{c|}{DF3DV-41} & \multicolumn{3}{c|}{On-the-go} & \multicolumn{3}{c}{RobustNeRF} \\
\cmidrule(lr){2-4}\cmidrule(lr){5-7}\cmidrule(lr){8-10}
 & PSNR$\uparrow$ & SSIM$\uparrow$ & LPIPS$\downarrow$ & PSNR$\uparrow$ & SSIM$\uparrow$ & LPIPS$\downarrow$ & PSNR$\uparrow$ & SSIM$\uparrow$ & LPIPS$\downarrow$ \\
\midrule
WildGaussians (NeurIPS 2024)  & 16.85 & 0.605 & 0.394 & 17.37 & 0.552 & 0.312 & 17.16 & 0.662 & 0.297 \\
RobustSplat (ICCV 2025) & 17.55 & 0.632 & 0.360 & 17.90 & 0.560 & 0.356 & 18.93 & 0.710 & 0.346 \\
GenWildSplat (CVPR 2026) & 13.76 & 0.338 & 0.503 & 13.83 & 0.243 & 0.559 & 14.02 & 0.418 & 0.524 \\
MU-GeNeRF$^{\dagger}$ (CVPR 2026) & 14.60 & 0.350 & 0.593 & 14.60 & 0.218 & 0.619 & 14.73 & 0.394 & 0.614 \\
WildRayZer (CVPR 2026) & 14.28 & 0.389 & 0.692 & 14.19 & 0.275 & 0.741 & 15.24 & 0.509 & 0.633 \\
YoNoSplat (ICLR 2026) & 16.76 & 0.393 & 0.436 & 16.15 & 0.275 & 0.471 & 17.49 & 0.505 & 0.439 \\
YoNoSplat$^{\dagger}$ (frozen) & 19.16 & 0.622 & 0.287 & 18.52 & 0.574 & 0.288 & 21.64 & 0.762 & 0.237 \\
\textbf{DF³-3DGS (Ours)} & \textbf{20.95} & \textbf{0.676} & \textbf{0.244} & \textbf{20.70} & \textbf{0.621} & \textbf{0.227} & \textbf{23.14} & \textbf{0.788} & \textbf{0.198} \\
\bottomrule
\end{tabular}
\end{table*}

\begin{figure*}[t]
\centering
\setlength{\tabcolsep}{1.1pt}
\vspace{-0.8em}
\begin{tabular}{@{}*{8}{c@{\hspace{1pt}}}c@{}}
\scriptsize WildGaussians & \scriptsize RobustSplat & \scriptsize GenWildSplat & \scriptsize MU-GeNeRF & \scriptsize WildRayZer & \scriptsize YoNoSplat & \scriptsize YoNoSplat$^{\dagger}$ & \scriptsize Ours & \scriptsize GT\\
\includegraphics[width=.109\textwidth]{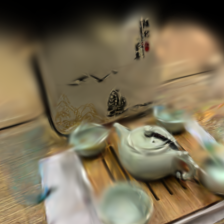} & \includegraphics[width=.109\textwidth]{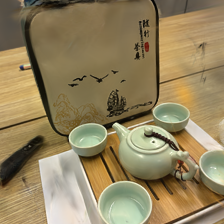} & \includegraphics[width=.109\textwidth]{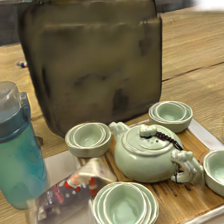} & \includegraphics[width=.109\textwidth]{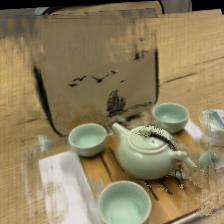} & \includegraphics[width=.109\textwidth]{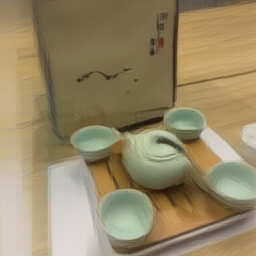} & \includegraphics[width=.109\textwidth]{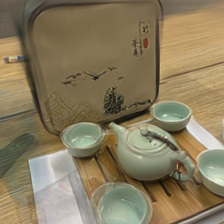} & \includegraphics[width=.109\textwidth]{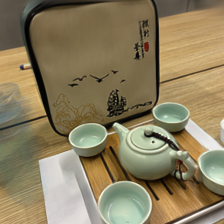} & \includegraphics[width=.109\textwidth]{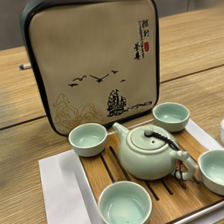} & \includegraphics[width=.109\textwidth]{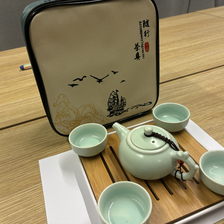}\\[-2pt]
\includegraphics[width=.109\textwidth]{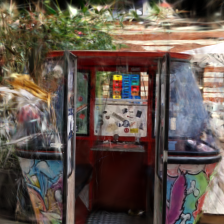} & \includegraphics[width=.109\textwidth]{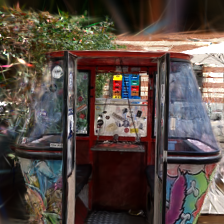} & \includegraphics[width=.109\textwidth]{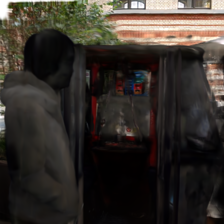} & \includegraphics[width=.109\textwidth]{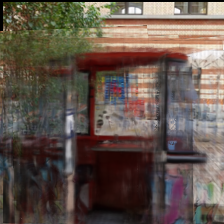} & \includegraphics[width=.109\textwidth]{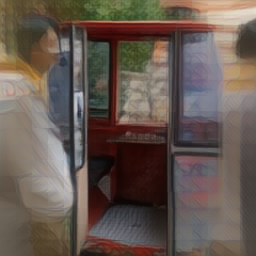} & \includegraphics[width=.109\textwidth]{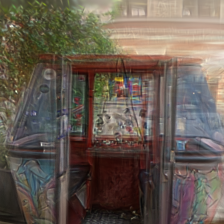} & \includegraphics[width=.109\textwidth]{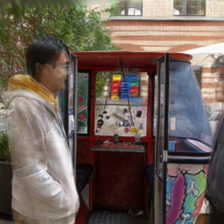} & \includegraphics[width=.109\textwidth]{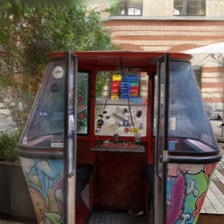} & \includegraphics[width=.109\textwidth]{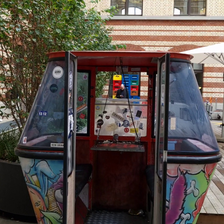}\\[-2pt]
\includegraphics[width=.109\textwidth]{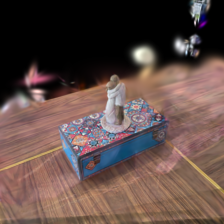} & \includegraphics[width=.109\textwidth]{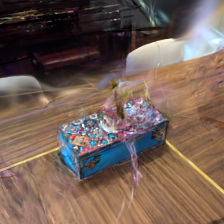} & \includegraphics[width=.109\textwidth]{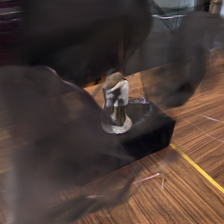} & \includegraphics[width=.109\textwidth]{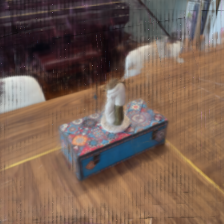} & \includegraphics[width=.109\textwidth]{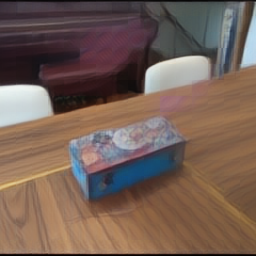} & \includegraphics[width=.109\textwidth]{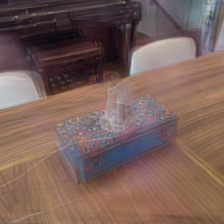} & \includegraphics[width=.109\textwidth]{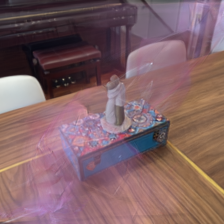} & \includegraphics[width=.109\textwidth]{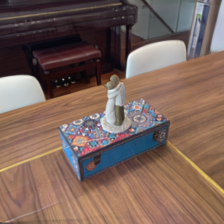} & \includegraphics[width=.109\textwidth]{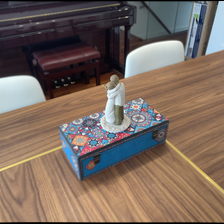}\\[-2pt]
\includegraphics[width=.109\textwidth]{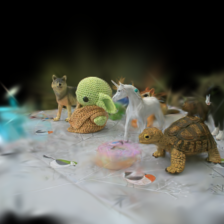} & \includegraphics[width=.109\textwidth]{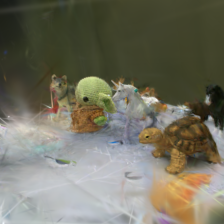} & \includegraphics[width=.109\textwidth]{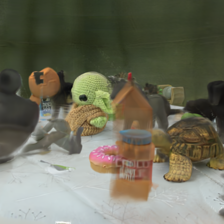} & \includegraphics[width=.109\textwidth]{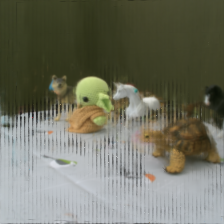} & \includegraphics[width=.109\textwidth]{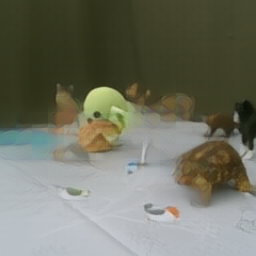} & \includegraphics[width=.109\textwidth]{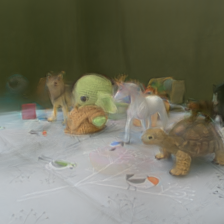} & \includegraphics[width=.109\textwidth]{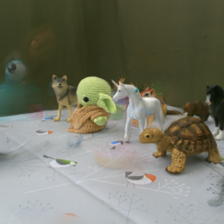} & \includegraphics[width=.109\textwidth]{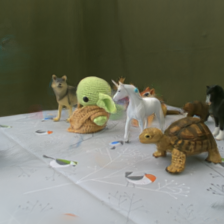} & \includegraphics[width=.109\textwidth]{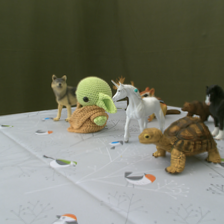}\\
\end{tabular}
\vspace{-0.6em}
\caption{\textbf{Qualitative comparison of different methods on distractor-corrupted scenes.} 
Note that all methods are pose-free except MU-GeNeRF, WildGaussians and RobustSplat, which require camera pose inputs.}
\vspace{-0.4em}
\label{fig:robust_modeling}
\end{figure*}
As shown in Tab.~\ref{tab:robust_modeling} and Fig.~\ref{fig:robust_modeling}, DF³-3DGS significantly outperforms existing baselines across three benchmark datasets, demonstrating strong distractor-free reconstruction performance.
GenWildSplat \cite{gupta2026genwildsplat} relies on YOLOv8 to filter specific categories of distractors; constrained by segmentation accuracy and category priors, it struggles to effectively handle irregularly shaped or out-of-distribution distractors.
WildRayZer \cite{chen2026wildrayzer} generates motion masks based on reconstruction residuals, yet its precision is susceptible to residual noise caused by view variations and complex textures.
MU-GeNeRF \cite{MU2026GeNeRF} suppresses distractors through uncertainty-based modulation during training, but lacks an approach to handle unreliable observations at inference, making it highly sensitive to distractor-corrupted inputs.
In contrast, DF³-3DGS leverages cross-view geometric consistency implicitly encoded in the pretrained geometry backbone for distractor awareness, thereby restricting distractor propagation in cross-view interactions and gating the opacities of their corresponding Gaussians, achieving robust distractor suppression.
Although YoNoSplat's \cite{ye2026yonosplat} pretrained geometry backbone contains cues that distinguish transient distractors from static structures, it fails to explicitly utilize them; 
direct training can cause the model to overfit distractor-corrupted supervision targets, compromising its geometric priors and resulting in worse performance than the frozen YoNoSplat.
In addition, per-scene optimization methods such as WildGaussians \cite{kulhanek2024wildgaussians} and RobustSplat \cite{fu2025robustsplat} require sufficient iterations over dense observations to progressively filter out distractors during training, thus performing poorly under sparse input settings.
\begin{figure*}[t]
\centering
\setlength{\tabcolsep}{0.5pt}
\begin{tabular}{@{}*{10}{c}@{}}
\scriptsize Baseline & \scriptsize Unfr. $\mathcal E$ & \scriptsize Op. Gate & \scriptsize Attn. & \scriptsize \shortstack{w/o diag.} & \scriptsize Attn.+Op. & \scriptsize \shortstack{Attn. Distill} & \scriptsize \shortstack{Op. Distill} & \scriptsize Ours & \scriptsize GT \\
\includegraphics[width=.098\textwidth]{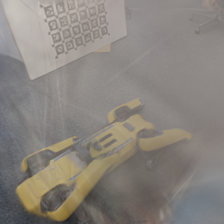} & \includegraphics[width=.098\textwidth]{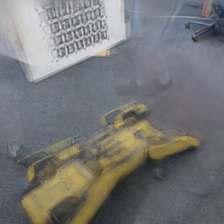} & \includegraphics[width=.098\textwidth]{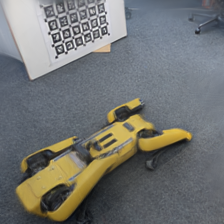} & \includegraphics[width=.098\textwidth]{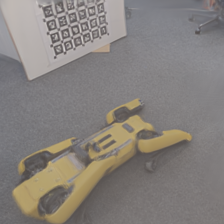} & \includegraphics[width=.098\textwidth]{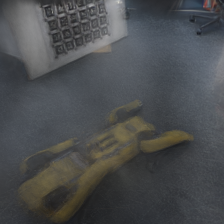} & \includegraphics[width=.098\textwidth]{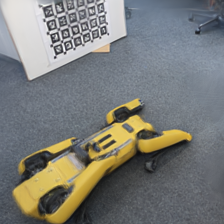} & \includegraphics[width=.098\textwidth]{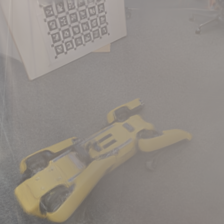} & \includegraphics[width=.098\textwidth]{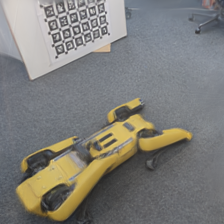} & \includegraphics[width=.098\textwidth]{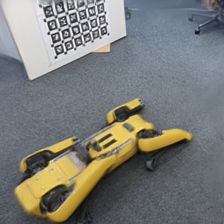} & \includegraphics[width=.098\textwidth]{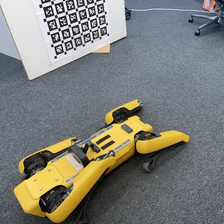}\\[-2pt]
\includegraphics[width=.098\textwidth]{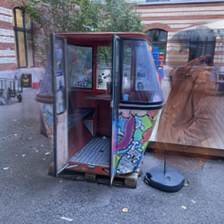} & \includegraphics[width=.098\textwidth]{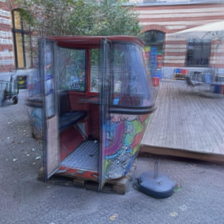} & \includegraphics[width=.098\textwidth]{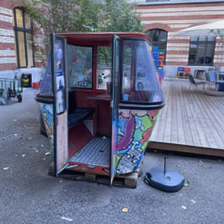} & \includegraphics[width=.098\textwidth]{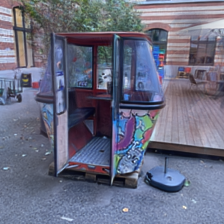} & \includegraphics[width=.098\textwidth]{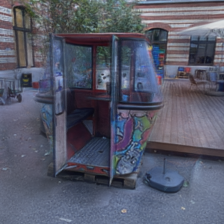} & \includegraphics[width=.098\textwidth]{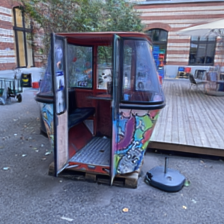} & \includegraphics[width=.098\textwidth]{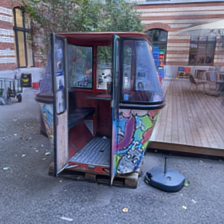} & \includegraphics[width=.098\textwidth]{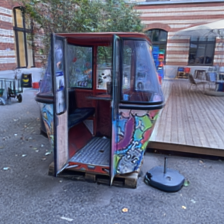} & \includegraphics[width=.098\textwidth]{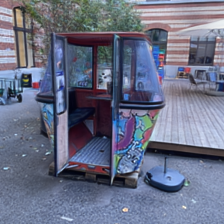} & \includegraphics[width=.098\textwidth]{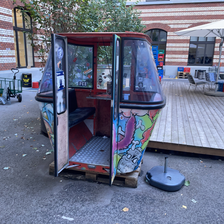}\\
\noalign{\vspace{-2pt}} 
\midrule
\noalign{\vspace{-2pt}} 
\includegraphics[width=.098\textwidth]{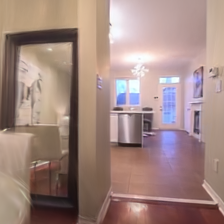} & \includegraphics[width=.098\textwidth]{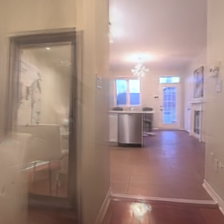} & \includegraphics[width=.098\textwidth]{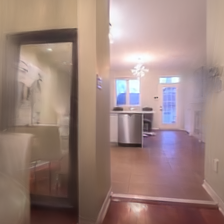} & \includegraphics[width=.098\textwidth]{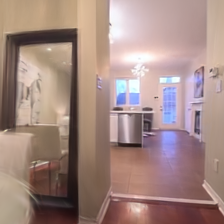} & \includegraphics[width=.098\textwidth]{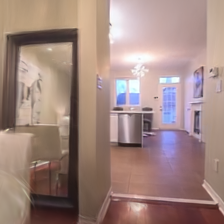} & \includegraphics[width=.098\textwidth]{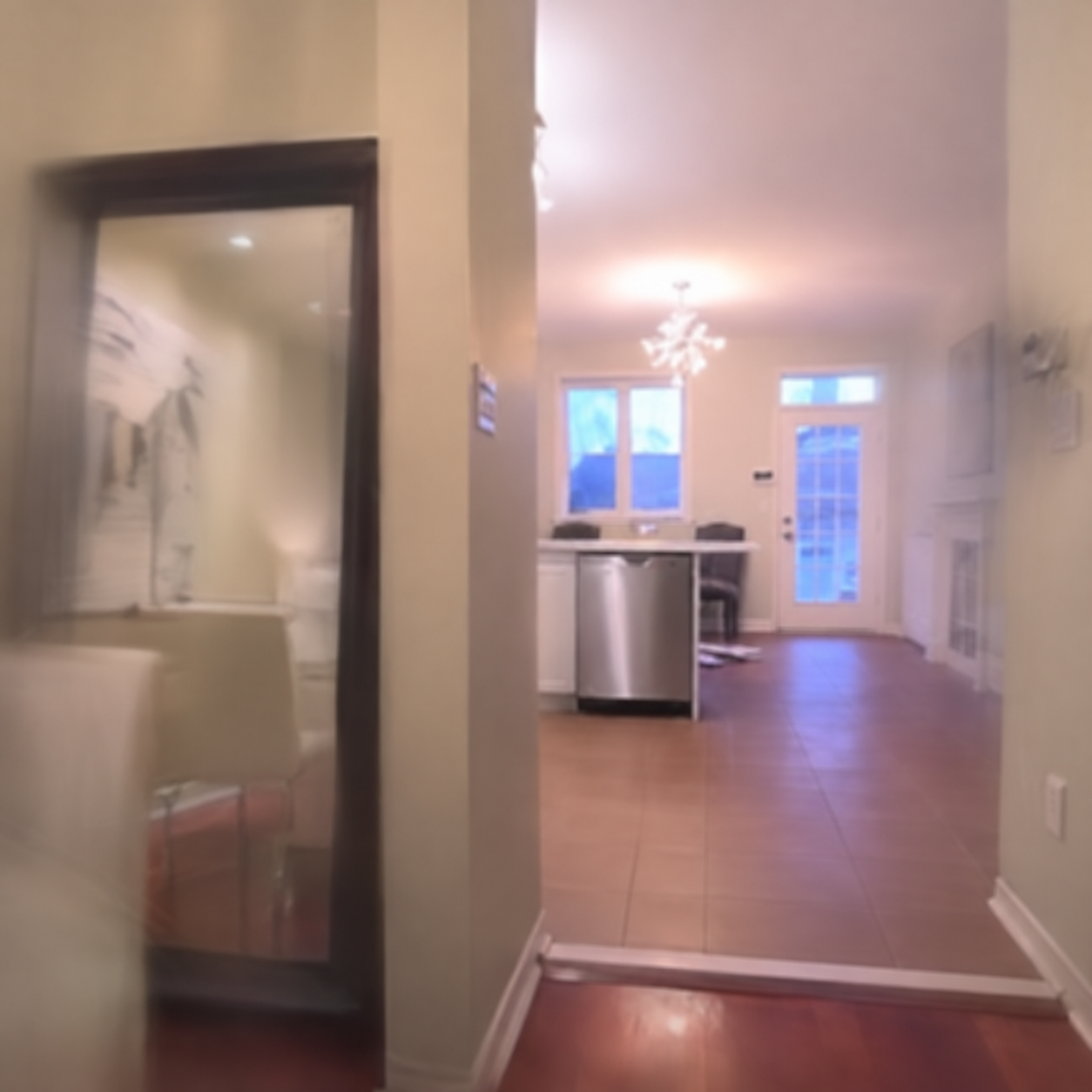} & \includegraphics[width=.098\textwidth]{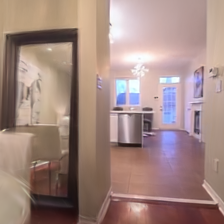} & \includegraphics[width=.098\textwidth]{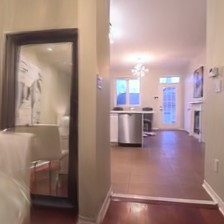} & \includegraphics[width=.098\textwidth]{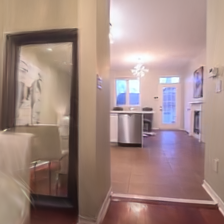} & \includegraphics[width=.098\textwidth]{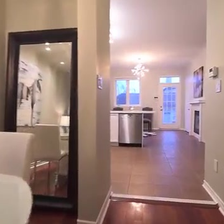}\\[-2pt]
\includegraphics[width=.098\textwidth]{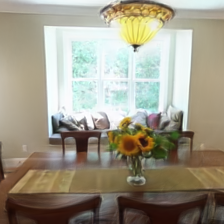} & \includegraphics[width=.098\textwidth]{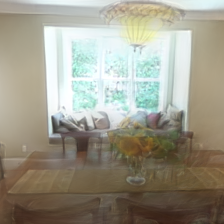} & \includegraphics[width=.098\textwidth]{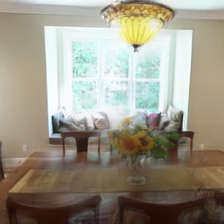} & \includegraphics[width=.098\textwidth]{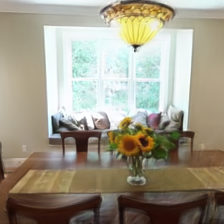} & \includegraphics[width=.098\textwidth]{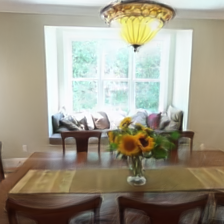} & \includegraphics[width=.098\textwidth]{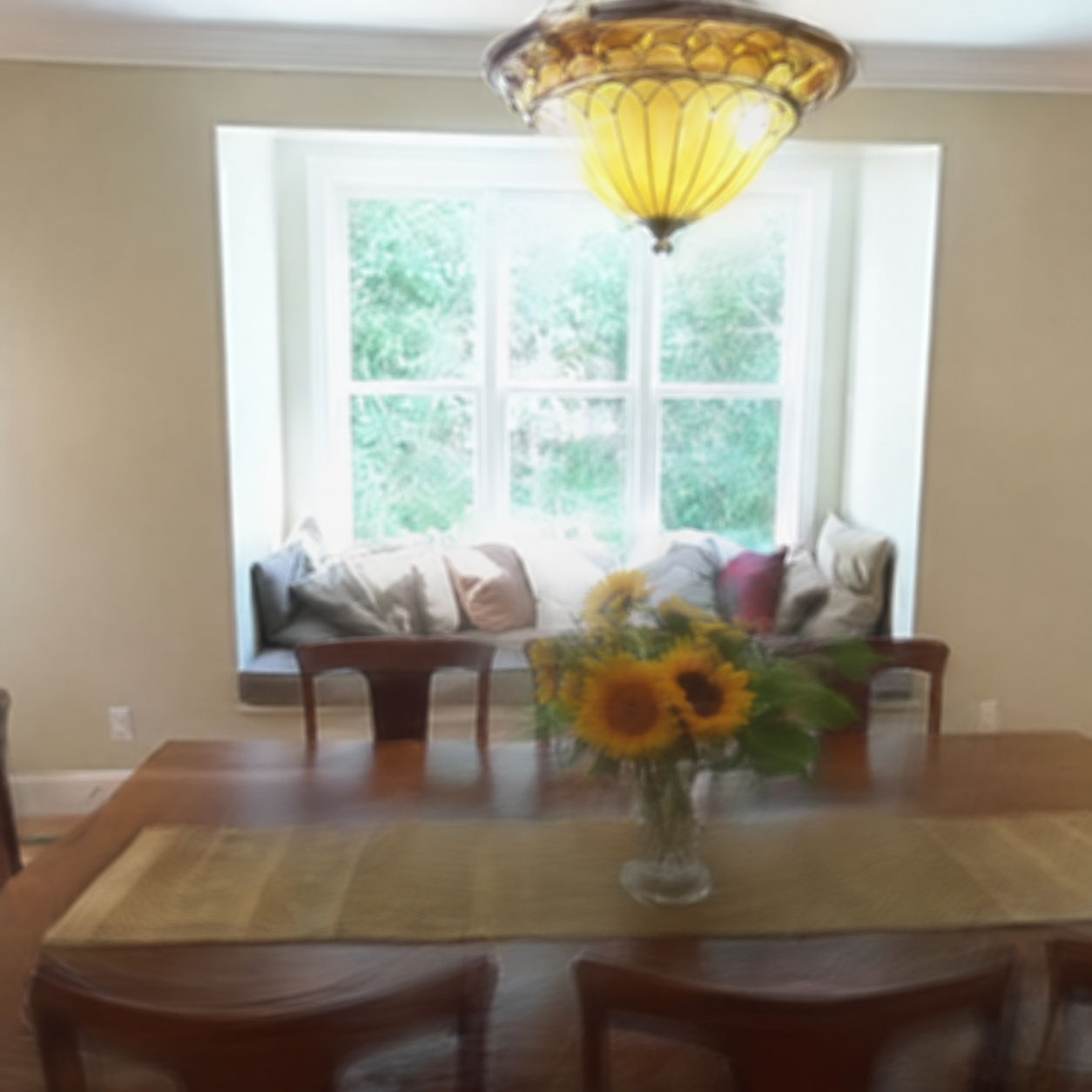} & \includegraphics[width=.098\textwidth]{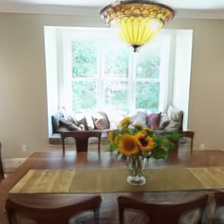} & \includegraphics[width=.098\textwidth]{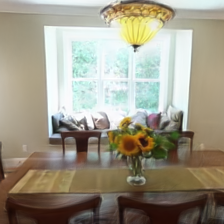} & \includegraphics[width=.098\textwidth]{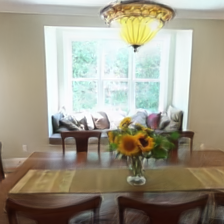} & \includegraphics[width=.098\textwidth]{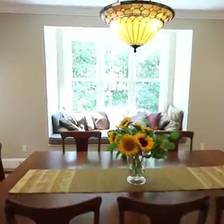}\\
\end{tabular}
\vspace{-0.6em}
\caption{\textbf{Qualitative ablation of different components.} Top two rows: distractor-corrupted scenes; bottom two rows: static scenes.}
\vspace{-0.4em}
\label{fig:ablation_qualitative}
\end{figure*}

\paragraph{Geometric Modeling Evaluation}
\begin{table}[t]
\centering
\caption{\textbf{Quantitative comparisons on static scenes.} 
$\dagger$ represents direct inference using frozen pretrained weights; whereas others are fine-tuned on the distractor-corrupted datasets.}
\vspace{-0.4em}
\label{tab:geometric_modeling}
\setlength{\tabcolsep}{1.5pt}
\scriptsize
\resizebox{\columnwidth}{!}{%
\begin{tabular}{@{}l|ccc|ccc@{}}
\toprule
\multicolumn{1}{@{}l|}{\multirow{2}{*}{Method}} & \multicolumn{3}{c|}{DL3DV-140} & \multicolumn{3}{c@{}}{RE10K} \\
\cmidrule(lr){2-4}\cmidrule(lr){5-7}
 & PSNR$\uparrow$ & SSIM$\uparrow$ & LPIPS$\downarrow$ & PSNR$\uparrow$ & SSIM$\uparrow$ & LPIPS$\downarrow$ \\
\midrule
\shortstack[l]{YoNoSplat$^{\dagger}$} & \textbf{23.50} & \textbf{0.776} & \textbf{0.156} & \textbf{24.91} & \textbf{0.862} & \textbf{0.131} \\
YoNoSplat & 18.68 & 0.517 & 0.321 & 19.56 & 0.663 & 0.246 \\
\textbf{Ours} & 23.13 & 0.757 & 0.168 & 24.62 & 0.853 & 0.136 \\
\bottomrule

\end{tabular}}
\end{table}
As shown in Tab.~\ref{tab:geometric_modeling}, DF³-3DGS achieves reconstruction performance comparable to the frozen YoNoSplat \cite{ye2026yonosplat} on both static datasets.
This is attributed to our robustness distillation strategy, which enables the model to acquire robust modeling capability while preserving its original geometric modeling capability. 
Overall, DF³-3DGS recovers reliable scene geometry without requiring prior knowledge of the scene type, demonstrating excellent scene adaptability.

\subsection{Ablation Study}
We analyze the effects of each ablated component, with results shown in Tab.~\ref{tab:ablation} and Fig.~\ref{fig:ablation_qualitative}.
\begin{table}[t]
\centering
\caption{\textbf{Quantitative ablation.}
“Baseline” denotes the frozen base feed-forward model $\mathcal{E}$ (i.e., YoNoSplat);
“Unfr. $\mathcal E$” denotes unfreezing $\mathcal{E}$ for joint training with $\mathcal{H}_{\mathrm{dis}}$ and applying Opacity Gate to suppress distractors;
“Ours” indicates the use of Attn.+Op. as $\mathcal{E}^{tea}$ for Robustness Distillation.}
\vspace{-0.4em}
\label{tab:ablation}
\setlength{\tabcolsep}{1pt}
\scriptsize
\resizebox{\columnwidth}{!}{%
\begin{tabular}{@{}l|ccc|ccc|c@{}}
\toprule
\multicolumn{1}{@{}l|}{\multirow{2}{*}{Variant}} & \multicolumn{3}{c|}{On-the-go (distractor)} & \multicolumn{3}{c|}{RE10K (static)} & \\
\cmidrule(lr){2-4}\cmidrule(lr){5-7}
& PSNR$\uparrow$ & SSIM$\uparrow$ & LPIPS$\downarrow$ & PSNR$\uparrow$ & SSIM$\uparrow$ & LPIPS$\downarrow$ & FPS$\uparrow$ \\
\midrule
Baseline & 18.52 & 0.574 & 0.288 & \textbf{24.91} & \textbf{0.862} & \textbf{0.131} & \textbf{39.97} \\
Unfr. $\mathcal E$ & 15.96 & 0.286 & 0.490 & 20.57 & 0.714 & 0.217 & 39.20 \\
Op. Gate & 20.13 & 0.603 & 0.232 & 22.42 & 0.798 & 0.166 & 39.49 \\
\midrule
 Attn. & 20.15 & 0.623 & 0.240 & 24.45 & 0.848 & 0.138 & 19.33 \\
\quad w/o diag. & 16.04 & 0.481 & 0.336 & 24.30 & 0.843 & 0.141 & 19.31 \\
\quad + Op. & \textbf{21.21} & \textbf{0.634} & \textbf{0.206} & 22.83 & 0.807 & 0.160 & 19.25 \\
\midrule
Attn. Distill
& 18.75 & 0.581 & 0.284
& 24.63 & 0.853 & 0.136
& 39.90 \\
Op. Distill
& 19.75 & 0.596 & 0.251
& 24.66 & 0.855 & 0.135
& 39.71\\
\textbf{Ours}
& 20.70 & 0.621 & 0.227
& 24.62 & 0.853 & 0.136
& 39.84 \\
\bottomrule

\end{tabular}}
\end{table}

\begin{figure*}[t]
\centering
\setlength{\tabcolsep}{.5pt}
\begin{tabular}{@{}c@{\hspace{2pt}}*{4}{c}@{\hspace{5pt}}*{4}{c}@{}}
& \multicolumn{4}{c}{\small Multi-view inconsistent object} & \multicolumn{4}{c}{\small Multi-view consistent object}\\
\rotatebox[origin=c]{90}{\small Source view} & \raisebox{-0.5\height}{\includegraphics[width=.118\textwidth]{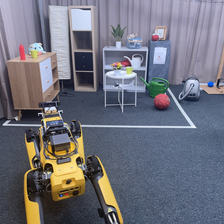}} & \raisebox{-0.5\height}{\includegraphics[width=.118\textwidth]{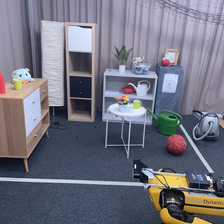}} & \raisebox{-0.5\height}{\includegraphics[width=.118\textwidth]{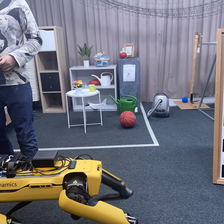}} & \raisebox{-0.5\height}{\includegraphics[width=.118\textwidth]{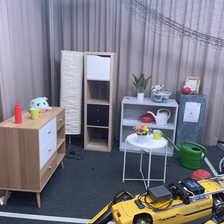}} & \raisebox{-0.5\height}{\includegraphics[width=.118\textwidth]{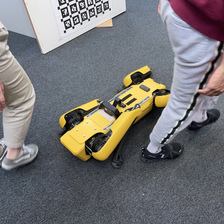}} & \raisebox{-0.5\height}{\includegraphics[width=.118\textwidth]{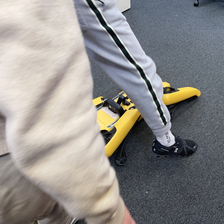}} & \raisebox{-0.5\height}{\includegraphics[width=.118\textwidth]{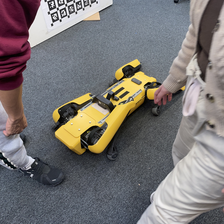}} & \raisebox{-0.5\height}{\includegraphics[width=.118\textwidth]{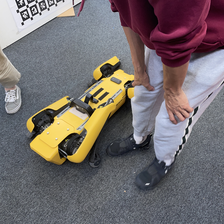}}\\[-2pt]
\rotatebox[origin=c]{90}{\small Dist. map} & \raisebox{-0.5\height}{\includegraphics[width=.118\textwidth]{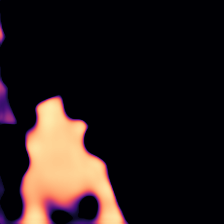}} & \raisebox{-0.5\height}{\includegraphics[width=.118\textwidth]{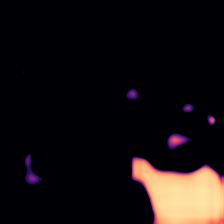}} & \raisebox{-0.5\height}{\includegraphics[width=.118\textwidth]{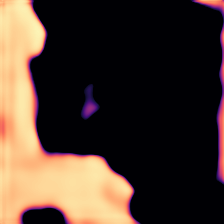}} & \raisebox{-0.5\height}{\includegraphics[width=.118\textwidth]{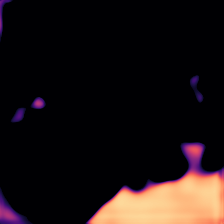}} & \raisebox{-0.5\height}{\includegraphics[width=.118\textwidth]{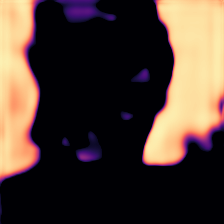}} & \raisebox{-0.5\height}{\includegraphics[width=.118\textwidth]{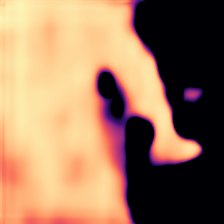}} & \raisebox{-0.5\height}{\includegraphics[width=.118\textwidth]{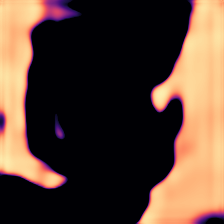}} & \raisebox{-0.5\height}{\includegraphics[width=.118\textwidth]{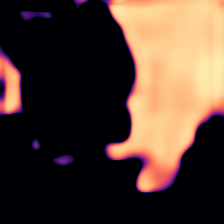}}\\
\midrule
\rotatebox[origin=c]{90}{\small Source view} & \raisebox{-0.5\height}{\includegraphics[width=.118\textwidth]{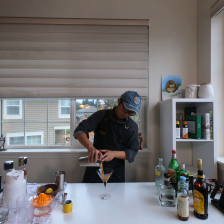}} & \raisebox{-0.5\height}{\includegraphics[width=.118\textwidth]{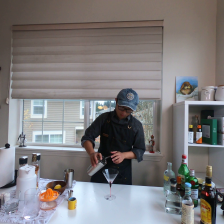}} & \raisebox{-0.5\height}{\includegraphics[width=.118\textwidth]{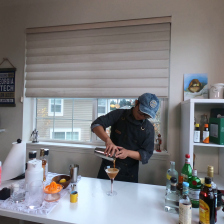}} & \raisebox{-0.5\height}{\includegraphics[width=.118\textwidth]{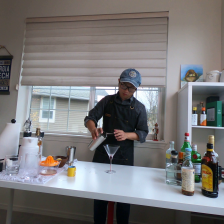}} & \raisebox{-0.5\height}{\includegraphics[width=.118\textwidth]{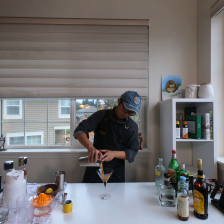}} & \raisebox{-0.5\height}{\includegraphics[width=.118\textwidth]{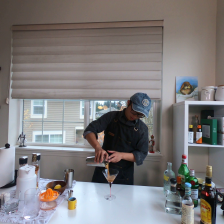}} & \raisebox{-0.5\height}{\includegraphics[width=.118\textwidth]{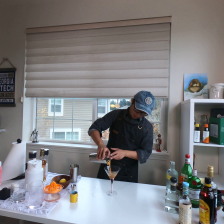}} & \raisebox{-0.5\height}{\includegraphics[width=.118\textwidth]{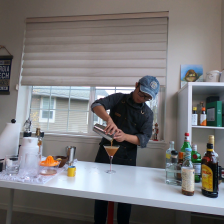}}\\[-2pt]
\rotatebox[origin=c]{90}{\small Dist. map} & \raisebox{-0.5\height}{\includegraphics[width=.118\textwidth]{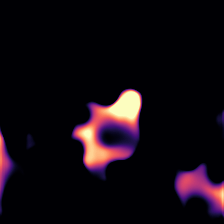}} & \raisebox{-0.5\height}{\includegraphics[width=.118\textwidth]{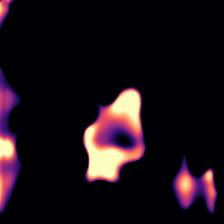}} & \raisebox{-0.5\height}{\includegraphics[width=.118\textwidth]{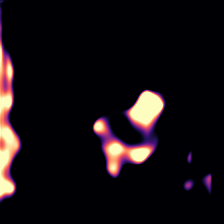}} & \raisebox{-0.5\height}{\includegraphics[width=.118\textwidth]{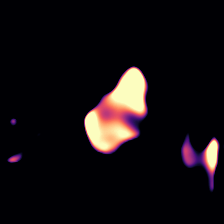}} & \raisebox{-0.5\height}{\includegraphics[width=.118\textwidth]{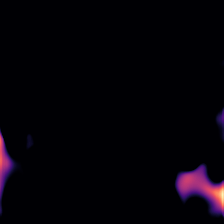}} & \raisebox{-0.5\height}{\includegraphics[width=.118\textwidth]{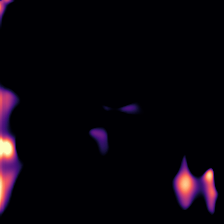}} & \raisebox{-0.5\height}{\includegraphics[width=.118\textwidth]{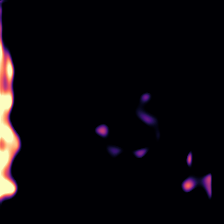}} & \raisebox{-0.5\height}{\includegraphics[width=.118\textwidth]{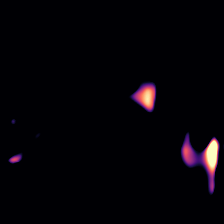}}\\
\end{tabular}
\vspace{-0.4em}
\caption{\textbf{Qualitative visualization of distractor awareness.} For objects of the same semantic category (i.e., robot dogs in the top scene and a person pouring coffee in the bottom scene), our method distinguishes transient distractors from static structures based on cross-view geometric consistency, indicating that distractor awareness is semantics-agnostic. Note that in the bottom scene, the left group shows multi-view observations captured at different timestamps, whereas the right group is captured at the same timestamp.}
\vspace{-0.4em}
\label{fig:distractor_awareness}
\end{figure*}


\textbf{Distractor head training:} unfreezing the geometry backbone of the base feed-forward model $\mathcal E$ while training the distractor head $\mathcal H_{\mathrm{dis}}$ (\textbf{Unfr. $\boldsymbol{\mathcal{E}}$}) may disrupt geometric-consistency priors in the geometry backbone, which weakens the reliability of discriminative cues and causes severe reconstruction degradation in static scenes; 
whereas freezing the geometry backbone of feed-forward model $\mathcal E$ provides stable geometric representations for the distractor head, enabling it to focus on learning distractor awareness.

\textbf{Distractor-aware interventions:} Among the variants of the teacher model $\mathcal E^{tea}$, using Opacity Gate (\textbf{Op. Gate}) or Attention Modulation (\textbf{Attn.}) individually exhibits limitations---the former cannot restrict distractor propagation in cross-view interaction, while the latter struggles to eliminate residual distractors; combining both (\textbf{Attn.+Op.}) enables more effective distractor suppression.
However, since the distractor head $\mathcal H_{\mathrm{dis}}$ is constrained by the distractor-corrupted training distribution, such explicit intervention inevitably impairs the model’s original geometric modeling capability, with the degradation caused by Opacity Gate being particularly pronounced.
Moreover, we retain the diagonal self-attention term (i.e., $q=k$) during attention modulation;
this allows tokens in distractor regions to preserve the contributions of their own Keys/Values to their updates while aggregating contextual information from other tokens.
By contrast, removing diagonal preservation (\textbf{w/o diag.}) forces them to rely excessively on other tokens, thereby introducing inconsistent context and causing feature misalignment.

\textbf{Robustness distillation:}
by distilling the robust modeling capability of the full teacher model $\mathcal E^{tea}$ to the student model $\mathcal E^{stu}$ (\textbf{Attn.+Op. Distill}, i.e., \textbf{Ours}), inference no longer relies on the distractor head $\mathcal H_{\mathrm{dis}}$, enabling distractor suppression within a single forward pass;
meanwhile, since $\mathcal E^{\mathrm{stu}}$ fits the outputs of $\mathcal E^{\mathrm{tea}}$ via LoRA exclusively on distractor-corrupted datasets and no longer requires the predictions of $\mathcal H_{\mathrm{dis}}$ for explicit intervention, it can better preserve the reconstruction performance of $\mathcal E$ in static scenes.  
Additionally, when only Attention Modulation or Opacity Gate is used as $\mathcal E^{tea}$ for robustness distillation (\textbf{Attn. Distill} or \textbf{Op. Distill}), its limited distractor suppression makes it difficult to provide reliable supervision to $\mathcal E^{stu}$.


\subsection{Analysis of Distractor Awareness}
To validate the distractor awareness of our method, we present qualitative results in Fig.~\ref{fig:distractor_awareness}.
For objects of identical semantic categories, the distractor head $\mathcal{H}_{\mathrm{dis}}$ produces distinct predictions based on their geometric consistency: objects lacking stable cross-view correspondence are identified as transient distractors, whereas the others remain static structures. 
This indicates that the model does not forcibly fit to specific semantic labels, but instead leverages discriminative cues formed through cross-view interactions within the pretrained geometry backbone to distinguish transient distractors from static structures.
Therefore, DF³-3DGS can handle transient distractors across different semantic categories and motion states without relying on external priors, demonstrating strong generalization and robustness.

\section{Conclusion and Limitations}
This paper proposes DF³-3DGS, which directly predicts static 3D Gaussians from distractor-corrupted scenes without external priors.
We observe that pretrained geometry backbones encode geometric consistency cues distinguishing transient distractors from static structures; accordingly, we learn distractor awareness and use its predictions to mitigate the impact of distractors.
Moreover, we distill this robust modeling capability into the base model, achieving reliable distractor suppression while preserving its geometric modeling capability.
However, DF³-3DGS still has certain limitations:
\textbf{1)} With sparse-view inputs, severe distractor occlusions may lead to insufficient valid observations, limiting reconstruction performance. 
\textbf{2)} Under large view disparities, the model tends to attribute reconstruction errors caused by cross-view structural inconsistencies to transient distractors, leading to erroneous suppression of static structures.
Future work will explore geometric consistency modeling and observation compensation mechanisms to enhance the model's robustness under extreme conditions.


{
    \small
    \bibliographystyle{ieeenat_fullname}
    \bibliography{main}

\begin{thebibliography}{69}
\providecommand{\natexlab}[1]{#1}
\providecommand{\url}[1]{\texttt{#1}}
\expandafter\ifx\csname urlstyle\endcsname\relax
  \providecommand{\doi}[1]{doi: #1}\else
  \providecommand{\doi}{doi: \begingroup \urlstyle{rm}\Url}\fi

\bibitem[Bao et~al.(2025)Bao, Ding, Huo, Liu, Li, Li, Gao, and Luo]{bao20253d}
Yanqi Bao, Tianyu Ding, Jing Huo, Yaoli Liu, Yuxin Li, Wenbin Li, Yang Gao, and Jiebo Luo.
\newblock {3D} gaussian splatting: Survey, technologies, challenges, and opportunities.
\newblock \emph{IEEE Transactions on Circuits and Systems for Video Technology}, 35\penalty0 (7):\penalty0 6832--6852, 2025.

\bibitem[Bao et~al.(2026)Bao, Liao, Huo, and Gao]{bao2026distractorfree}
Yanqi Bao, Jing Liao, Jing Huo, and Yang Gao.
\newblock {Distractor-free Generalizable 3D Gaussian Splatting}.
\newblock In \emph{International Conference on Learning Representations}, pages 33344--33365, 2026.

\bibitem[Charatan et~al.(2024)Charatan, Li, Tagliasacchi, and Sitzmann]{charatan2024pixelsplat}
David Charatan, Sizhe~Lester Li, Andrea Tagliasacchi, and Vincent Sitzmann.
\newblock pixelsplat: {3D} gaussian splats from image pairs for scalable generalizable {3D} reconstruction.
\newblock In \emph{2024 IEEE/CVF Conference on Computer Vision and Pattern Recognition (CVPR)}, pages 19457--19467. IEEE, 2024.

\bibitem[Chen et~al.(2024{\natexlab{a}})Chen, Xu, Esposito, Tang, and Geiger]{chen2024lara}
Anpei Chen, Haofei Xu, Stefano Esposito, Siyu Tang, and Andreas Geiger.
\newblock Lara: Efficient large-baseline radiance fields.
\newblock In \emph{European conference on computer vision}, pages 338--355. Springer, 2024{\natexlab{a}}.

\bibitem[Chen et~al.(2024{\natexlab{b}})Chen, Qin, Liu, Lu, and Li]{chen2024nerf}
Jiahao Chen, Yipeng Qin, Lingjie Liu, Jiangbo Lu, and Guanbin Li.
\newblock {NeRF-HuGS: Improved Neural Radiance Fields in Non-static Scenes Using Heuristics-Guided Segmentation}.
\newblock In \emph{Proceedings of the IEEE/CVF Conference on Computer Vision and Pattern Recognition (CVPR)}, pages 19436--19446, 2024{\natexlab{b}}.

\bibitem[Chen et~al.(2026{\natexlab{a}})Chen, Qin, Zhao, Li, Wang, and Li]{chen2026dgshpc}
Jiahao Chen, Yipeng Qin, Ganlong Zhao, Xin Li, Wenping Wang, and Guanbin Li.
\newblock 3{DGS}-{HPC}: Distractor-free {3D} gaussian splatting with hybrid patch-wise classification.
\newblock In \emph{Forty-third International Conference on Machine Learning}, 2026{\natexlab{a}}.

\bibitem[Chen et~al.(2022)Chen, Zhang, Li, Chen, Feng, Wang, and Wang]{chen2022hallucinated}
Xingyu Chen, Qi Zhang, Xiaoyu Li, Yue Chen, Ying Feng, Xuan Wang, and Jue Wang.
\newblock {Hallucinated Neural Radiance Fields in the Wild}.
\newblock In \emph{Proceedings of the IEEE/CVF Conference on Computer Vision and Pattern Recognition (CVPR)}, pages 12943--12952, 2022.

\bibitem[Chen et~al.(2025{\natexlab{a}})Chen, Chen, Xiu, Geiger, and Chen]{chen2025easi3r}
Xingyu Chen, Yue Chen, Yuliang Xiu, Andreas Geiger, and Anpei Chen.
\newblock {Easi3R: Estimating Disentangled Motion from DUSt3R Without Training}.
\newblock In \emph{2025 IEEE/CVF International Conference on Computer Vision (ICCV)}, pages 9158--9168. IEEE, 2025{\natexlab{a}}.

\bibitem[Chen et~al.(2026{\natexlab{b}})Chen, Zhou, and Cheng]{chen2026wildrayzer}
Xuweiyi Chen, Wentao Zhou, and Zezhou Cheng.
\newblock {WildRayZer: Self-supervised Large View Synthesis in Dynamic Environments}.
\newblock In \emph{Proceedings of the IEEE/CVF Conference on Computer Vision and Pattern Recognition (CVPR)}, pages 1252--1264, 2026{\natexlab{b}}.

\bibitem[Chen et~al.(2024{\natexlab{c}})Chen, Xu, Zheng, Zhuang, Pollefeys, Geiger, Cham, and Cai]{chen2024mvsplat}
Yuedong Chen, Haofei Xu, Chuanxia Zheng, Bohan Zhuang, Marc Pollefeys, Andreas Geiger, Tat-Jen Cham, and Jianfei Cai.
\newblock {MVSplat: Efficient 3D Gaussian Splatting from Sparse Multi-view Images}.
\newblock In \emph{European Conference on Computer Vision}, pages 370--386. Springer, 2024{\natexlab{c}}.

\bibitem[Chen et~al.(2025{\natexlab{b}})Chen, Xu, Wu, Zheng, Cham, and Cai]{chen2025explicit}
Yuedong Chen, Haofei Xu, Qianyi Wu, Chuanxia Zheng, Tat-Jen Cham, and Jianfei Cai.
\newblock Explicit correspondence matching for generalizable neural radiance fields.
\newblock \emph{IEEE Transactions on Pattern Analysis and Machine Intelligence}, 2025{\natexlab{b}}.

\bibitem[Dahmani et~al.(2024)Dahmani, Bennehar, Piasco, Rold{\~a}o, and Tsishkou]{dahmani2024swag}
Hiba Dahmani, Moussab Bennehar, Nathan Piasco, Luis Rold{\~a}o, and Dzmitry Tsishkou.
\newblock {SWAG: Splatting in the Wild Images with Appearance-Conditioned Gaussians}.
\newblock In \emph{European Conference on Computer Vision}, pages 325--340. Springer, 2024.

\bibitem[Fang et~al.(2025)Fang, Zhu, Chen, Hu, Ye, and Ma]{fang2025depth}
Li Fang, Hao Zhu, Longlong Chen, Fei Hu, Long Ye, and Zhan Ma.
\newblock Depth-guided bundle sampling for efficient generalizable neural radiance field reconstruction.
\newblock In \emph{2025 IEEE/CVF Conference on Computer Vision and Pattern Recognition (CVPR)}, pages 11217--11226. IEEE, 2025.

\bibitem[Fu et~al.(2025)Fu, Zhang, Yao, Chen, Xiong, Huang, Cui, and Cao]{fu2025robustsplat}
Chuanyu Fu, Yuqi Zhang, Kunbin Yao, Guanying Chen, Yuan Xiong, Chuan Huang, Shuguang Cui, and Xiaochun Cao.
\newblock {RobustSplat: Decoupling Densification and Dynamics for Transient-Free 3DGS}.
\newblock In \emph{Proceedings of the IEEE/CVF International Conference on Computer Vision (ICCV)}, pages 27126--27136. IEEE, 2025.

\bibitem[Gupta et~al.(2026)Gupta, Lin, Wang, Bhattad, and Huang]{gupta2026genwildsplat}
Vinayak Gupta, Chih-Hao Lin, Shenlong Wang, Anand Bhattad, and Jia-Bin Huang.
\newblock {Generalizable Sparse-View 3D Reconstruction from Unconstrained Images}.
\newblock In \emph{Proceedings of the IEEE/CVF Conference on Computer Vision and Pattern Recognition (CVPR)}, pages 33217--33226, 2026.

\bibitem[Han et~al.(2026)Han, Hong, Jung, Jang, An, Wang, Kim, and Feng]{han2026emergent}
Jisang Han, Sunghwan Hong, Jaewoo Jung, Wooseok Jang, Honggyu An, Qianqian Wang, Seungryong Kim, and Chen Feng.
\newblock {Emergent Outlier View Rejection in Visual Geometry Grounded Transformers}.
\newblock In \emph{Proceedings of the IEEE/CVF Conference on Computer Vision and Pattern Recognition (CVPR)}, pages 427--437, 2026.

\bibitem[Hong et~al.(2024)Hong, Jung, Shin, Yang, Kim, and Luo]{hong2024unifying}
Sunghwan Hong, Jaewoo Jung, Heeseong Shin, Jiaolong Yang, Seungryong Kim, and Chong Luo.
\newblock Unifying correspondence, pose and nerf for generalized pose-free novel view synthesis.
\newblock In \emph{2024 IEEE/CVF Conference on Computer Vision and Pattern Recognition (CVPR)}, pages 20196--20206. IEEE, 2024.

\bibitem[Hong et~al.(2025)Hong, Jung, Shin, Han, Yang, Luo, and Kim]{hong2025pf3plat}
Sunghwan Hong, Jaewoo Jung, Heeseong Shin, Jisang Han, Jiaolong Yang, Chong Luo, and Seungryong Kim.
\newblock Pf3plat: Pose-free feed-forward {3D} gaussian splatting for novel view synthesis.
\newblock In \emph{Forty-second International Conference on Machine Learning}, 2025.

\bibitem[Hu et~al.(2022)Hu, yelong shen, Wallis, Allen-Zhu, Li, Wang, Wang, and Chen]{hu2022lora}
Edward~J Hu, yelong shen, Phillip Wallis, Zeyuan Allen-Zhu, Yuanzhi Li, Shean Wang, Lu Wang, and Weizhu Chen.
\newblock Lo{RA}: Low-rank adaptation of large language models.
\newblock In \emph{International Conference on Learning Representations}, 2022.

\bibitem[Huang and Mikolajczyk(2025)]{huang2025no}
Ranran Huang and Krystian Mikolajczyk.
\newblock {No Pose at All: Self-Supervised Pose-Free 3D Gaussian Splatting from Sparse Views}.
\newblock In \emph{Proceedings of the IEEE/CVF International Conference on Computer Vision (ICCV)}, pages 27947--27957, 2025.

\bibitem[Jia et~al.(2025)Jia, Zhu, and Zhao]{jia2025h3r}
Heng Jia, Linchao Zhu, and Na Zhao.
\newblock {H3R: Hybrid Multi-view Correspondence for Generalizable 3D Reconstruction}.
\newblock In \emph{Proceedings of the IEEE/CVF International Conference on Computer Vision (ICCV)}, pages 7655--7665, 2025.

\bibitem[Jiang et~al.(2025)Jiang, Mao, Xu, Lu, Ren, Jin, Xu, Yu, Pang, Zhao, et~al.]{jiang2025anysplat}
Lihan Jiang, Yucheng Mao, Linning Xu, Tao Lu, Kerui Ren, Yichen Jin, Xudong Xu, Mulin Yu, Jiangmiao Pang, Feng Zhao, et~al.
\newblock Anysplat: Feed-forward {3D} gaussian splatting from unconstrained views.
\newblock \emph{ACM Transactions on Graphics (TOG)}, 44\penalty0 (6):\penalty0 1--16, 2025.

\bibitem[Kang et~al.(2025)Kang, Yoo, Park, Nam, Im, Shin, Kim, and Park]{kang2025selfsplat}
Gyeongjin Kang, Jisang Yoo, Jihyeon Park, Seungtae Nam, Hyeonsoo Im, Sangheon Shin, Sangpil Kim, and Eunbyung Park.
\newblock {SelfSplat: Pose-Free and 3D Prior-Free Generalizable 3D Gaussian Splatting}.
\newblock In \emph{Proceedings of the IEEE/CVF Conference on Computer Vision and Pattern Recognition (CVPR)}, pages 22012--22022, 2025.

\bibitem[Kerbl et~al.(2023)Kerbl, Kopanas, Leimk{\"u}hler, and Drettakis]{kerbl20233d}
Bernhard Kerbl, Georgios Kopanas, Thomas Leimk{\"u}hler, and George Drettakis.
\newblock {3D Gaussian Splatting for Real-Time Radiance Field Rendering}.
\newblock \emph{ACM Transactions on Graphics}, 42\penalty0 (4):\penalty0 1--14, 2023.

\bibitem[Kim et~al.(2023)Kim, Choi, and Kim]{kim2023up}
Injae Kim, Minhyuk Choi, and Hyunwoo~J Kim.
\newblock {UP-NeRF: Unconstrained Pose Prior-Free Neural Radiance Field}.
\newblock In \emph{Advances in Neural Information Processing Systems}, pages 68184--68196, 2023.

\bibitem[Kulhanek et~al.(2024)Kulhanek, Peng, Kukelova, Pollefeys, and Sattler]{kulhanek2024wildgaussians}
Jonas Kulhanek, Songyou Peng, Zuzana Kukelova, Marc Pollefeys, and Torsten Sattler.
\newblock {WildGaussians: 3D Gaussian Splatting In the Wild}.
\newblock In \emph{Advances in Neural Information Processing Systems}, pages 21271--21288, 2024.

\bibitem[Leroy et~al.(2024)Leroy, Cabon, and Revaud]{leroy2024grounding}
Vincent Leroy, Yohann Cabon, and J{\'e}r{\^o}me Revaud.
\newblock {Grounding Image Matching in 3D with MASt3R}.
\newblock In \emph{European Conference on Computer Vision}, pages 71--91. Springer, 2024.

\bibitem[Li et~al.(2025)Li, Shi, Lu, He, and Xu]{li2026robust}
Chengqi Li, Zhihao Shi, Yangdi Lu, Wenbo He, and Xiangyu Xu.
\newblock {Robust Neural Rendering in the Wild with Asymmetric Dual 3D Gaussian Splatting}.
\newblock In \emph{Advances in Neural Information Processing Systems}, pages 50166--50191, 2025.

\bibitem[Li and Cheung(2025)]{li2025modeling}
Ruiqi Li and Yiu-ming Cheung.
\newblock {Modeling and Identifying Distractors with Curriculum for Robust 3D Gaussian Splatting}.
\newblock In \emph{Proceedings of the 33rd ACM International Conference on Multimedia}, pages 10122--10131, 2025.

\bibitem[Lin et~al.(2026)Lin, Chen, Liew, Chen, Li, Zhao, Peng, Guo, Zhou, Shi, Feng, and Kang]{lin2026depth}
Haotong Lin, Sili Chen, Jun~Hao Liew, Donny~Y. Chen, Zhenyu Li, Yang Zhao, Sida Peng, Hengkai Guo, Xiaowei Zhou, Guang Shi, Jiashi Feng, and Bingyi Kang.
\newblock Depth anything 3: Recovering the visual space from any views.
\newblock In \emph{The Fourteenth International Conference on Learning Representations}, 2026.

\bibitem[Lin et~al.(2025)Lin, Gu, Fan, Wu, Lou, Chen, Liu, and Ye]{lin2025hybridgs}
Jingyu Lin, Jiaqi Gu, Lubin Fan, Bojian Wu, Yujing Lou, Renjie Chen, Ligang Liu, and Jieping Ye.
\newblock {HybridGS: Decoupling Transients and Statics with 2D and 3D Gaussian Splatting}.
\newblock In \emph{Proceedings of the IEEE/CVF Conference on Computer Vision and Pattern Recognition (CVPR)}, pages 788--797. IEEE, 2025.

\bibitem[Ling et~al.(2024)Ling, Sheng, Tu, Zhao, Xin, Wan, Yu, Guo, Yu, Lu, Li, Sun, Ashok, Mukherjee, Kang, Kong, Hua, Zhang, Benes, and Bera]{ling2024dl3dv}
Lu Ling, Yichen Sheng, Zhi Tu, Wentian Zhao, Cheng Xin, Kun Wan, Lantao Yu, Qianyu Guo, Zixun Yu, Yawen Lu, Xuanmao Li, Xingpeng Sun, Rohan Ashok, Aniruddha Mukherjee, Hao Kang, Xiangrui Kong, Gang Hua, Tianyi Zhang, Bedrich Benes, and Aniket Bera.
\newblock {DL3DV-10K: A Large-Scale Scene Dataset for Deep Learning-based 3D Vision}.
\newblock In \emph{Proceedings of the IEEE/CVF Conference on Computer Vision and Pattern Recognition (CVPR)}, pages 22160--22169, 2024.

\bibitem[Liu et~al.(2024)Liu, Wang, Hu, Shen, Ye, Zang, Cao, Li, and Liu]{liu2024mvsgaussian}
Tianqi Liu, Guangcong Wang, Shoukang Hu, Liao Shen, Xinyi Ye, Yuhang Zang, Zhiguo Cao, Wei Li, and Ziwei Liu.
\newblock Mvsgaussian: Fast generalizable gaussian splatting reconstruction from multi-view stereo.
\newblock In \emph{European conference on computer vision}, pages 37--53. Springer, 2024.

\bibitem[Liu et~al.(2025)Liu, Fan, Yu, Li, Lu, and Yuan]{liu2025monosplat}
Yifan Liu, Keyu Fan, Weihao Yu, Chenxin Li, Hao Lu, and Yixuan Yuan.
\newblock Monosplat: Generalizable {3D} gaussian splatting from monocular depth foundation models.
\newblock In \emph{2025 IEEE/CVF Conference on Computer Vision and Pattern Recognition (CVPR)}, pages 21570--21579. IEEE, 2025.

\bibitem[Lou et~al.(2025)Lou, Shen, Liu, Li, Huang, Sun, and Cao]{lou2025mugs}
Yaopeng Lou, Liao Shen, Tianqi Liu, Jiaqi Li, Zihao Huang, Huiqiang Sun, and Zhiguo Cao.
\newblock Mugs: Multi-baseline generalizable gaussian splatting reconstruction.
\newblock In \emph{2025 IEEE/CVF International Conference on Computer Vision (ICCV)}, pages 25583--25593. IEEE, 2025.

\bibitem[Lu et~al.(2026)Lu, Hung, Chi, Wang, Tsai, Chang, Liu, Do, and Lin]{lu2026df3dv}
Cheng-You Lu, Yi-Shan Hung, Wei-Ling Chi, Hao-Ping Wang, Charlie Li-Ting Tsai, Yu-Cheng Chang, Yu-Lun Liu, Thomas Do, and Chin-Teng Lin.
\newblock {DF3DV-1K: A Large-Scale Dataset and Benchmark for Distractor-Free Novel View Synthesis}.
\newblock In \emph{European Conference on Computer Vision}, pages 185--206. Springer, 2026.

\bibitem[Martin-Brualla et~al.(2021)Martin-Brualla, Radwan, Sajjadi, Barron, Dosovitskiy, and Duckworth]{martin2021nerf}
Ricardo Martin-Brualla, Noha Radwan, Mehdi S.~M. Sajjadi, Jonathan~T. Barron, Alexey Dosovitskiy, and Daniel Duckworth.
\newblock {NeRF in the Wild: Neural Radiance Fields for Unconstrained Photo Collections}.
\newblock In \emph{Proceedings of the IEEE/CVF Conference on Computer Vision and Pattern Recognition (CVPR)}, pages 7210--7219. IEEE, 2021.

\bibitem[Miao et~al.(2025)Miao, Huang, Bai, Yan, Zhou, Wang, Liu, Geiger, and Liao]{miao2025evolsplat}
Sheng Miao, Jiaxin Huang, Dongfeng Bai, Xu Yan, Hongyu Zhou, Yue Wang, Bingbing Liu, Andreas Geiger, and Yiyi Liao.
\newblock {EVolSplat: Efficient Volume-based Gaussian Splatting for Urban View Synthesis}.
\newblock In \emph{Proceedings of the IEEE/CVF Conference on Computer Vision and Pattern Recognition (CVPR)}, pages 11286--11296, 2025.

\bibitem[Mildenhall et~al.(2021)Mildenhall, Srinivasan, Tancik, Barron, Ramamoorthi, and Ng]{mildenhall2021nerf}
Ben Mildenhall, Pratul~P Srinivasan, Matthew Tancik, Jonathan~T Barron, Ravi Ramamoorthi, and Ren Ng.
\newblock Nerf: Representing scenes as neural radiance fields for view synthesis.
\newblock \emph{Communications of the ACM}, 65\penalty0 (1):\penalty0 99--106, 2021.

\bibitem[Min et~al.(2024)Min, Luo, Sun, and Yang]{min2024epipolar}
Zhiyuan Min, Yawei Luo, Jianwen Sun, and Yi Yang.
\newblock Epipolar-free {3D} gaussian splatting for generalizable novel view synthesis.
\newblock \emph{Advances in Neural Information Processing Systems}, 37:\penalty0 39573--39596, 2024.

\bibitem[Mu et~al.(2026)Mu, Li, Su, Shen, Liu, Lu, Mo, Zhao, Feng, Ye, and Chen]{MU2026GeNeRF}
Wenjie Mu, Zhan Li, Chuanzhou Su, Xuanyi Shen, Ziniu Liu, Fan Lu, Yujian Mo, Junqiao Zhao, Tiantian Feng, Chen Ye, and Guang Chen.
\newblock {MU-GeNeRF: Multi-view Uncertainty-guided Generalizable Neural Radiance Fields for Distractor-aware Scene}.
\newblock In \emph{Proceedings of the IEEE/CVF Conference on Computer Vision and Pattern Recognition (CVPR)}, pages 38049--38059, 2026.

\bibitem[Oquab et~al.(2024)Oquab, Darcet, Moutakanni, Vo, Szafraniec, Khalidov, Fernandez, HAZIZA, Massa, El-Nouby, Assran, Ballas, Galuba, Howes, Huang, Li, Misra, Rabbat, Sharma, Synnaeve, Xu, Jegou, Mairal, Labatut, Joulin, and Bojanowski]{oquab2024dinov}
Maxime Oquab, Timoth{\'e}e Darcet, Th{\'e}o Moutakanni, Huy~V. Vo, Marc Szafraniec, Vasil Khalidov, Pierre Fernandez, Daniel HAZIZA, Francisco Massa, Alaaeldin El-Nouby, Mido Assran, Nicolas Ballas, Wojciech Galuba, Russell Howes, Po-Yao Huang, Shang-Wen Li, Ishan Misra, Michael Rabbat, Vasu Sharma, Gabriel Synnaeve, Hu Xu, Herve Jegou, Julien Mairal, Patrick Labatut, Armand Joulin, and Piotr Bojanowski.
\newblock {DINO}v2: Learning robust visual features without supervision.
\newblock \emph{Transactions on Machine Learning Research}, 2024.

\bibitem[Pont-Tuset et~al.(2017)Pont-Tuset, Perazzi, Caelles, Arbel{\'a}ez, Sorkine-Hornung, and Van~Gool]{pont20172017}
Jordi Pont-Tuset, Federico Perazzi, Sergi Caelles, Pablo Arbel{\'a}ez, Alex Sorkine-Hornung, and Luc Van~Gool.
\newblock The 2017 davis challenge on video object segmentation.
\newblock \emph{arXiv preprint arXiv:1704.00675}, 2017.

\bibitem[Ren et~al.(2024)Ren, Zhu, Sun, Chen, Pollefeys, and Peng]{ren2024nerf}
Weining Ren, Zihan Zhu, Boyang Sun, Jiaqi Chen, Marc Pollefeys, and Songyou Peng.
\newblock {NeRF On-the-go: Exploiting Uncertainty for Distractor-free NeRFs in the Wild}.
\newblock In \emph{Proceedings of the IEEE/CVF Conference on Computer Vision and Pattern Recognition (CVPR)}, pages 8931--8940, 2024.

\bibitem[Sabour et~al.(2023)Sabour, Vora, Duckworth, Krasin, Fleet, and Tagliasacchi]{sabour2023robustnerf}
Sara Sabour, Suhani Vora, Daniel Duckworth, Ivan Krasin, David~J. Fleet, and Andrea Tagliasacchi.
\newblock {RobustNeRF: Ignoring Distractors With Robust Losses}.
\newblock In \emph{Proceedings of the IEEE/CVF Conference on Computer Vision and Pattern Recognition (CVPR)}, pages 20626--20636, 2023.

\bibitem[Sabour et~al.(2025)Sabour, Goli, Kopanas, Matthews, Lagun, Guibas, Jacobson, Fleet, and Tagliasacchi]{sabour2025spotlesssplats}
Sara Sabour, Lily Goli, George Kopanas, Mark Matthews, Dmitry Lagun, Leonidas Guibas, Alec Jacobson, David Fleet, and Andrea Tagliasacchi.
\newblock {SpotLessSplats: Ignoring Distractors in 3D Gaussian Splatting}.
\newblock \emph{ACM Transactions on Graphics}, 44\penalty0 (2):\penalty0 1--11, 2025.

\bibitem[Sun et~al.(2026)Sun, Zhu, Lou, Yang, Tang, Zhang, Wang, and Zhang]{sun2026avggt}
Xianbing Sun, Zhikai Zhu, Zhengyu Lou, Bo Yang, Jinyang Tang, Liqing Zhang, He Wang, and Jianfu Zhang.
\newblock Avggt: Rethinking global attention for accelerating vggt.
\newblock In \emph{Proceedings of the IEEE/CVF Conference on Computer Vision and Pattern Recognition}, pages 251--260, 2026.

\bibitem[Tanay and Maggioni(2024)]{tanay2024global}
Thomas Tanay and Matteo Maggioni.
\newblock Global latent neural rendering.
\newblock In \emph{2024 IEEE/CVF Conference on Computer Vision and Pattern Recognition (CVPR)}, pages 19723--19733. IEEE, 2024.

\bibitem[Tang et~al.(2026)Tang, Gao, Yang, Yu, Jiang, Fu, Yue, and Yang]{tang2026dronesplat+}
Jiadong Tang, Yu Gao, Dianyi Yang, Haolin Yu, Tianji Jiang, Mengyin Fu, Yufeng Yue, and Yi Yang.
\newblock {DroneSplat+: Semantics-Enhanced 3D Gaussian Splatting for Robust 3D Reconstruction From In-the-Wild Drone Imagery}.
\newblock \emph{IEEE Transactions on Pattern Analysis and Machine Intelligence}, 48\penalty0 (10):\penalty0 12863--12879, 2026.

\bibitem[Tang et~al.(2025)Tang, Ye, Ye, Lin, Zhou, Chen, and Ouyang]{tang2025hisplat}
Shengji Tang, Weicai Ye, Peng Ye, Weihao Lin, Yang Zhou, Tao Chen, and Wanli Ouyang.
\newblock Hisplat: Hierarchical {3D} gaussian splatting for generalizable sparse-view reconstruction.
\newblock In \emph{International Conference on Learning Representations}, pages 48436--48449, 2025.

\bibitem[Wang et~al.(2026{\natexlab{a}})Wang, Schmidt, Piekenbrinck, and Leibe]{wang2026block}
Chung-Shien~Brian Wang, Christian Schmidt, Jens Piekenbrinck, and Bastian Leibe.
\newblock Block-sparse global attention for efficient multi-view geometry transformers.
\newblock In \emph{Proceedings of the IEEE/CVF Conference on Computer Vision and Pattern Recognition}, pages 14546--14555, 2026{\natexlab{a}}.

\bibitem[Wang et~al.(2025{\natexlab{a}})Wang, Chen, Karaev, Vedaldi, Rupprecht, and Novotny]{wang2025vggt}
Jianyuan Wang, Minghao Chen, Nikita Karaev, Andrea Vedaldi, Christian Rupprecht, and David Novotny.
\newblock {VGGT: Visual Geometry Grounded Transformer}.
\newblock In \emph{Proceedings of the IEEE/CVF Conference on Computer Vision and Pattern Recognition (CVPR)}, pages 5294--5306, 2025{\natexlab{a}}.

\bibitem[Wang et~al.(2026{\natexlab{b}})Wang, Chen, Zhang, Karaev, Sch{\"o}nberger, Labatut, Bojanowski, Novotny, Vedaldi, and Rupprecht]{wang2026vggt}
Jianyuan Wang, Minghao Chen, Shangzhan Zhang, Nikita Karaev, Johannes Sch{\"o}nberger, Patrick Labatut, Piotr Bojanowski, David Novotny, Andrea Vedaldi, and Christian Rupprecht.
\newblock {VGGT-$\Omega$}.
\newblock In \emph{Proceedings of the IEEE/CVF Conference on Computer Vision and Pattern Recognition}, 2026{\natexlab{b}}.

\bibitem[Wang et~al.(2025{\natexlab{b}})Wang, Lohmeyer, Meboldt, and Tang]{wang2025degauss}
Rui Wang, Quentin Lohmeyer, Mirko Meboldt, and Siyu Tang.
\newblock {DeGauss: Dynamic-Static Decomposition with Gaussian Splatting for Distractor-free 3D Reconstruction}.
\newblock In \emph{Proceedings of the IEEE/CVF International Conference on Computer Vision (ICCV)}, pages 6294--6303. IEEE, 2025{\natexlab{b}}.

\bibitem[Wang et~al.(2024)Wang, Leroy, Cabon, Chidlovskii, and Revaud]{wang2024dust3r}
Shuzhe Wang, Vincent Leroy, Yohann Cabon, Boris Chidlovskii, and Jerome Revaud.
\newblock {DUSt3R: Geometric 3D Vision Made Easy}.
\newblock In \emph{Proceedings of the IEEE/CVF Conference on Computer Vision and Pattern Recognition (CVPR)}, pages 20697--20709, 2024.

\bibitem[Wang et~al.(2025{\natexlab{c}})Wang, Klasson, Turkulainen, Wang, Kannala, and Solin]{wang2025desplat}
Yihao Wang, Marcus Klasson, Matias Turkulainen, Shuzhe Wang, Juho Kannala, and Arno Solin.
\newblock {DeSplat: Decomposed Gaussian Splatting for Distractor-Free Rendering}.
\newblock In \emph{Proceedings of the IEEE/CVF Conference on Computer Vision and Pattern Recognition (CVPR)}, pages 722--732. IEEE, 2025{\natexlab{c}}.

\bibitem[Wang et~al.(2026{\natexlab{c}})Wang, Zhou, Zhu, Chang, Zhou, Li, Chen, Pang, Shen, and He]{wang2026pi}
Yifan Wang, Jianjun Zhou, Haoyi Zhu, Wenzheng Chang, Yang Zhou, Zizun Li, Junyi Chen, Jiangmiao Pang, Chunhua Shen, and Tong He.
\newblock $\pi^3$: Permutation-equivariant visual geometry learning.
\newblock In \emph{International Conference on Learning Representations}, pages 10481--10497, 2026{\natexlab{c}}.

\bibitem[Xiao et~al.(2026)Xiao, Chierchia, Santa~Cruz, Li, Ahmedt~Aristizabal, Salvado, Fookes, and Lebrat]{xiao2026neural}
Wenhui Xiao, Remi Chierchia, Rodrigo Santa~Cruz, Xuesong Li, David Ahmedt~Aristizabal, Olivier Salvado, Clinton Fookes, and Leo Lebrat.
\newblock Neural radiance fields for the real world: A survey.
\newblock \emph{ACM Computing Surveys}, 58\penalty0 (15):\penalty0 1--36, 2026.

\bibitem[Xu et~al.(2024{\natexlab{a}})Xu, Chen, Chen, Sakaridis, Zhang, Pollefeys, Geiger, and Yu]{xu2024murf}
Haofei Xu, Anpei Chen, Yuedong Chen, Christos Sakaridis, Yulun Zhang, Marc Pollefeys, Andreas Geiger, and Fisher Yu.
\newblock Murf: Multi-baseline radiance fields.
\newblock In \emph{Proceedings of the IEEE/CVF Conference on Computer Vision and Pattern Recognition}, pages 20041--20050, 2024{\natexlab{a}}.

\bibitem[Xu et~al.(2025)Xu, Peng, Wang, Blum, Barath, Geiger, and Pollefeys]{xu2025depthsplat}
Haofei Xu, Songyou Peng, Fangjinhua Wang, Hermann Blum, Daniel Barath, Andreas Geiger, and Marc Pollefeys.
\newblock Depthsplat: Connecting gaussian splatting and depth.
\newblock In \emph{2025 IEEE/CVF Conference on Computer Vision and Pattern Recognition (CVPR)}, pages 16453--16463. IEEE, 2025.

\bibitem[Xu et~al.(2024{\natexlab{b}})Xu, Mei, and Patel]{xu2024wild}
Jiacong Xu, Yiqun Mei, and Vishal~M Patel.
\newblock {Wild-GS: Real-Time Novel View Synthesis from Unconstrained Photo Collections}.
\newblock In \emph{Advances in Neural Information Processing Systems}, pages 103334--103355, 2024{\natexlab{b}}.

\bibitem[Yang et~al.(2023)Yang, Zhang, Huang, Zhang, and Tan]{yang2023cross}
Yifan Yang, Shuhai Zhang, Zixiong Huang, Yubing Zhang, and Mingkui Tan.
\newblock {Cross-Ray Neural Radiance Fields for Novel-View Synthesis from Unconstrained Image Collections}.
\newblock In \emph{Proceedings of the IEEE/CVF International Conference on Computer Vision (ICCV)}, pages 15901--15911, 2023.

\bibitem[Ye et~al.(2025)Ye, Liu, Xu, Li, Pollefeys, Yang, and Peng]{ye2025no}
Botao Ye, Sifei Liu, Haofei Xu, Xueting Li, Marc Pollefeys, Ming-Hsuan Yang, and Songyou Peng.
\newblock {No Pose, No Problem: Surprisingly Simple 3D Gaussian Splats from Sparse Unposed Images}.
\newblock In \emph{International Conference on Learning Representations}, pages 54009--54033, 2025.

\bibitem[Ye et~al.(2026)Ye, Chen, Xu, Barath, and Pollefeys]{ye2026yonosplat}
Botao Ye, Boqi Chen, Haofei Xu, Daniel Barath, and Marc Pollefeys.
\newblock {YoNoSplat: You Only Need One Model for Feedforward {3D} Gaussian Splatting}.
\newblock In \emph{International Conference on Learning Representations}, pages 39852--39871, 2026.

\bibitem[Zhang et~al.(2025{\natexlab{a}})Zhang, Zou, Li, Yi, and Wang]{zhang2025transplat}
Chuanrui Zhang, Yingshuang Zou, Zhuoling Li, Minmin Yi, and Haoqian Wang.
\newblock {TranSplat: Generalizable 3D Gaussian Splatting from Sparse Multi-View Images with Transformers}.
\newblock \emph{Proceedings of the AAAI Conference on Artificial Intelligence}, 39\penalty0 (9):\penalty0 9869--9877, 2025{\natexlab{a}}.

\bibitem[Zhang et~al.(2024)Zhang, Wang, Wang, Li, Qin, and Wang]{zhang2024gaussian}
Dongbin Zhang, Chuming Wang, Weitao Wang, Peihao Li, Minghan Qin, and Haoqian Wang.
\newblock {Gaussian in the Wild: 3D Gaussian Splatting for Unconstrained Image Collections}.
\newblock In \emph{European Conference on Computer Vision}, pages 341--359. Springer, 2024.

\bibitem[Zhang et~al.(2025{\natexlab{b}})Zhang, Huang, Zhang, Li, and Feng]{zhang2025rgs}
Qi Zhang, Chi Huang, Qian Zhang, Nan Li, and Wei Feng.
\newblock {SU-RGS: Relightable 3D Gaussian Splatting from Sparse Views under Unconstrained Illuminations}.
\newblock In \emph{Proceedings of the IEEE/CVF International Conference on Computer Vision (ICCV)}, pages 26859--26868. IEEE, 2025{\natexlab{b}}.

\bibitem[Zhao et~al.(2025)Zhao, Huang, Yang, Wang, and Wang]{zhao2025generalizable}
Chuyue Zhao, Xin Huang, Kun Yang, Xue Wang, and Qing Wang.
\newblock Generalizable {3D} gaussian splatting for novel view synthesis.
\newblock \emph{Pattern Recognition}, 161:\penalty0 111271, 2025.

\bibitem[Zhou et~al.(2018)Zhou, Tucker, Flynn, Fyffe, and Snavely]{zhou2018stereo}
Tinghui Zhou, Richard Tucker, John Flynn, Graham Fyffe, and Noah Snavely.
\newblock {Stereo Magnification: Learning View Synthesis using Multiplane Images}.
\newblock In \emph{SIGGRAPH}, 2018.

\end{thebibliography}
}

\clearpage
\setcounter{page}{1}
\maketitlesupplementary
\section{More Experimental Settings}
\subsection{Distractor Head Architecture}
The distractor head $\mathcal{H}_{\mathrm{dis}}$ is a lightweight convolutional decoder attached to the output of the YoNoSplat \cite{ye2026yonosplat} geometry backbone. 
Specifically, we first discard the register tokens, apply LayerNorm to the 1024-dimensional token corresponding to each image patch, and reshape them into a 2D spatial feature map. 
Next, two $3\times3$ convolutions with GELU activations produce 256-channel features.
These features are bilinearly upsampled to one-quarter, one-half, and full image resolution, with two $3\times3$ convolutions refining the features at each scale and reducing the channels to 128, 64, and 32, respectively.
Finally, a $1\times1$ convolution predicts pixel-level logits, followed by a Sigmoid activation to obtain the distractor map $D_i$.
The output layer weights are initialized with $\mathcal{N}(0, 0.01^2)$ and the bias is set to $-4$, enabling the distractor head to stably learn distractor awareness with minimal initial perturbation. 
During training, the parameters of YoNoSplat \cite{ye2026yonosplat} remain frozen, and only the distractor head $\mathcal{H}_{\mathrm{dis}}$ is optimized.

\subsection{Additional Implementation Details}
For the DF3DV dataset \cite{lu2026df3dv}, we adopt DF3DV-1K for training and DF3DV-41 for in-domain evaluation. 
For the On-the-go dataset \cite{ren2024nerf}, we perform in-domain evaluation on both indoor and outdoor scenes, including Corner, Spot, Patio and Patio-High, while the remaining scenes are used for training. 
For the RobustNeRF dataset \cite{sabour2023robustnerf}, we conduct out-of-domain evaluation on the Android, Crab1, Crab2 and Statue scenes.
Note that, since RobustNeRF does not provide pixel-level distractor annotations, we construct proxy masks from paired clean and distractor-corrupted images and use them as ground-truth supervision for training the linear probe on RobustNeRF in Sec. \ref{sec:obser}.

Considering the wide baselines in the above datasets, we adopt different view selection strategies at different stages.
First, during self-supervised training of the distractor head $\mathcal H_{\mathrm{dis}}$, we select from the $N=6$ source views the one that is sufficiently covered by the remaining source views as the target view. 
This provides reliable cross-view support, ensuring that rendering residuals primarily reflect transient distractors rather than structural ambiguities, thereby enabling the distractor head $\mathcal H_{\mathrm{dis}}$ to learn distractor localization more reliably.
Next, during robustness distillation, we alternately set each of the $N=6$ source views as the target view to fully exploit cross-view supervision signals.
Finally, during inference, both our method and the feed-forward baselines follow the view selection protocol of prior work \cite{MU2026GeNeRF}, selecting $N=6$ images spatially closest to the target view as source views based on camera rotation and translation distances.
For per-scene optimization methods, since they fit each scene individually, applying the above pose-based selection strategy may not ensure full scene coverage. 
Therefore, we adopt Farthest Point Sampling to select 10\% of each scene's training set as sparse inputs;
if this yields fewer than 6 images, at least 6 images are selected.

The analysis in Sec. \ref{sec:obser} shows that discriminative cues related to geometric consistency primarily emerge in the middle and later attention layers.
Accordingly, we insert LoRA adapters with a rank of 8 and a scaling factor of 16 into the attention projection and output projection layers within the odd-indexed layers from 9 to 29;  
this range aligns with the layers where the teacher model $\mathcal E^{tea}$ performs attention modulation, enabling the student model $\mathcal E^{stu}$ to learn robust modeling capabilities through the corresponding cross-view interactions.
The student model $\mathcal E^{\mathrm{stu}}$ is initialized from YoNoSplat \cite{ye2026yonosplat}.
During distillation training, all remaining parameters are frozen, optimizing only the LoRA parameters.
Notably, this distillation is conducted exclusively on the DF3DV-1K and On-the-go datasets, without introducing any static-scene dataset.
After distillation, the learned LoRA updates are merged into the corresponding student model weights.

The rendered results of the student and teacher models ($\hat{I}_t^{\mathrm{stu}}$ and $\hat{I}_t^{\mathrm{tea}}$) are generated according to Eq. \ref{eq:eq3}, by utilizing the Gaussian sets (${G}_i^{\mathrm{stu}}$ and $\tilde{G}_i^{\mathrm{tea}}$) from all source views except the target view, 
while both adopt the camera parameters $C_t^{\mathrm{tea}}$ predicted by the teacher model to avoid introducing additional camera estimation errors, allowing the rendering loss $\mathcal{L}_{\mathrm{render}}$ to focus on the alignment of the Gaussian representations.

\subsection{Testing Protocol}
To evaluate novel view rendering quality, we use $N$ distractor-corrupted source views as inputs and select uncorrupted images from the validation set of the corresponding scenes as target views.
PSNR, SSIM and LPIPS are computed on the clean target images to verify the model's distractor-free performance.
Furthermore, following the evaluation protocols of NoPoSplat \cite{ye2025no} and YoNoSplat \cite{ye2026yonosplat}:
while keeping the predicted Gaussian representation fixed, we iteratively optimize the target camera pose for 100 steps using the target image as a reference, thereby aligning the coordinate system and completing the rendering.

\begin{table}[H]
\centering
\caption{\textbf{Ablation study on Distillation Losses.}
“Baseline” denotes the frozen base feed-forward model $\mathcal{E}$ (i.e., YoNoSplat); “Ours” denotes using all distillation loss terms.}
\vspace{-0.4em}
\label{tab:distillation_loss}
\setlength{\tabcolsep}{3pt}
\small
\begin{tabular}{@{}l|ccc|ccc@{}}
\toprule
\multicolumn{1}{@{}l|}{\multirow{2}{*}{Variant}} & \multicolumn{3}{c|}{On-the-go (distractor)} & \multicolumn{3}{c@{}}{RE10K (static)} \\
\cmidrule(lr){2-4}\cmidrule(lr){5-7}
& PSNR$\uparrow$ & SSIM$\uparrow$ & LPIPS$\downarrow$ & PSNR$\uparrow$ & SSIM$\uparrow$ & LPIPS$\downarrow$ \\
\midrule
Baseline & 18.52 & 0.574 & 0.288 & \textbf{24.91} & \textbf{0.862} & \textbf{0.131} \\
w/o $\mathcal L_{\mathrm{render}}$ & 19.32 & 0.590 & 0.270 & 24.62 & 0.853 & 0.135 \\
w/o $\mathcal L_{\mathrm{feat}}$ & 20.05 & 0.600 & 0.252 & 24.58 & 0.852 & 0.136 \\
w/o $\mathcal L_{\mathrm{pose}}$ & 20.51 & 0.616 & 0.236 & 24.61 & 0.853 & 0.136 \\
\textbf{Ours} & \textbf{20.70} & \textbf{0.621} & \textbf{0.227} & 24.62 & 0.853 & 0.136 \\
\bottomrule
\end{tabular}
\vspace{-0.6em}
\end{table}

\section{More Experimental Results}
\subsection{Distillation Loss Ablation}
As shown in Tab.~\ref{tab:distillation_loss}, we ablate the three loss terms in the distillation objective, among which the feature loss $\mathcal L_{\mathrm{feat}}$ and rendering loss $\mathcal L_{\mathrm{render}}$ are particularly significant.
The feature loss $\mathcal L_{\mathrm{feat}}$ enforces feature alignment to learn the distractor-discriminative representations from the teacher model $\mathcal E^{\mathrm{tea}}$ (\textbf{Attn.+Op.}); 
the rendering loss $\mathcal L_{\mathrm{render}}$ constrains the rendering results of the teacher and student models, encouraging the student model $\mathcal E^{\mathrm{stu}}$ to learn the distractor suppression patterns of the teacher model $\mathcal E^{\mathrm{tea}}$, thereby recovering reliable scene geometry.

\begin{table}[H]
\centering
\caption{\textbf{Quantitative comparison of layer-wise modulation.}
The notation ``$a{:}b{:}c$'' denotes the starting layer, step size, and ending layer of the attention modulation, respectively.}
\vspace{-0.4em}
\label{tab:layerwise_modulation}
\setlength{\tabcolsep}{3pt}
\scriptsize
\resizebox{\columnwidth}{!}{%
\begin{tabular}{@{}lrrrrrrr@{}}
\toprule
& & \multicolumn{3}{c}{On-the-go (distractor)} & \multicolumn{3}{c}{RE10K (static)} \\
\cmidrule(lr){3-5}\cmidrule(lr){6-8}
Layers & Count & PSNR$\uparrow$ & SSIM$\uparrow$ & LPIPS$\downarrow$ & PSNR$\uparrow$ & SSIM$\uparrow$ & LPIPS$\downarrow$ \\
\midrule
\multicolumn{8}{@{}l}{\textit{Fixed count (7 layers)}} \\
$1{:}2{:}13$ & 7 & 18.47 & 0.563 & 0.291 & 24.08 & 0.832 & 0.145\\
$9{:}2{:}21$ & 7 & 18.62 & 0.574 & 0.287 & 24.34 & 0.844 & 0.141 \\
$\mathbf{17{:}2{:}29}$ & 7 & 20.09 & 0.624 & 0.243 & 24.37 & 0.846 & 0.141 \\
$21{:}2{:}33$ & 7 & 20.08 & 0.610 & 0.248 & 24.19 & 0.837 & 0.143 \\
$23{:}2{:}35$ & 7 & 20.04 & 0.614 & 0.243 & 24.22 & 0.839 & 0.143 \\ 	
\midrule
\multicolumn{8}{@{}l}{\textit{Fixed endpoint (layer 29)}} \\
$\{29\}$ & 1 & 18.74 & 0.579 & 0.291 & 24.33 & 0.843 & 0.142 \\
$25{:}2{:}29$ & 3 & 19.67 & 0.615 & 0.257 & 24.37 & 0.845 & 0.141 \\
$21{:}2{:}29$ & 5 & 20.12 & 0.626 & 0.245 & 24.38 & 0.847 & 0.141  \\  	
$17{:}2{:}29$ & 7 & 20.09 & 0.624 & 0.243 & 24.37 & 0.846 & 0.141 \\ 	
$13{:}2{:}29$ & 9 & 20.14 & 0.624 & 0.242 & 24.41 & 0.846 & 0.140 \\
$\mathbf{9{:}2{:}29}$ & 11 & 20.15 & 0.623 & 0.240 & 24.45 & 0.848 & 0.138 \\
$5{:}2{:}29$ & 13 & 20.00 & 0.610 & 0.244 & 24.43 & 0.847 &  0.137 \\
$1{:}2{:}29$ & 15 & 20.04 & 0.612 & 0.243 & 24.43 & 0.846 & 0.137 \\
\bottomrule
\end{tabular}%
}
\vspace{-0.6em}
\end{table}

\subsection{Layer-wise Modulation Analysis}
As shown in Tab.~\ref{tab:layerwise_modulation}, we analyze the effectiveness of attention modulation from two aspects: modulation position and modulation range.
On the one hand, when setting the number of modulated layers to 7, modulation in the deeper layers significantly outperforms that in the shallow layers.
This phenomenon is consistent with the observation in Sec. \ref{sec:obser}: 
shallow features capture limited cross-view correspondence, whereas deep features leverage inter-view interactions to gradually form discriminative cues driven by geometric consistency.
Therefore, modulating the attention computation in the deeper layers can more effectively restrict the propagation of transient distractors within the geometry backbone.
On the other hand, we fix the modulation endpoint at the 29th layer and gradually expand the modulation range. 
The results show that increasing the number of modulated layers generally improves the reconstruction quality in distractor-corrupted scenes, indicating that appropriately modulating the layers executing cross-view interactions is effective in suppressing transient distractors.

\begin{table*}[t]
\centering
\caption{\textbf{Quantitative comparison with publicly released pretrained baselines on distractor-corrupted scenes.} }
\vspace{-0.4em}
\label{tab:frozen_pretrained_baselines}
\setlength{\tabcolsep}{6pt}
\begin{tabular}{l|ccc|ccc|ccc}
\toprule
\multicolumn{1}{c|}{\multirow{2}{*}{Method}} & \multicolumn{3}{c|}{DF3DV-41} & \multicolumn{3}{c|}{On-the-go} & \multicolumn{3}{c}{RobustNeRF} \\
\cmidrule(lr){2-4}\cmidrule(lr){5-7}\cmidrule(lr){8-10}
 & PSNR$\uparrow$ & SSIM$\uparrow$ & LPIPS$\downarrow$ & PSNR$\uparrow$ & SSIM$\uparrow$ & LPIPS$\downarrow$ & PSNR$\uparrow$ & SSIM$\uparrow$ & LPIPS$\downarrow$ \\
\midrule
GenWildSplat$^{\dagger}$ & 13.12 & 0.301 & 0.588 & 12.42 & 0.216 & 0.621 & 13.36 & 0.354 & 0.593 \\
MU-GeNeRF$^{\dagger}$ & 14.60 & 0.350 & 0.593 & 14.60 & 0.218 & 0.619 & 14.73 & 0.394 & 0.614 \\
WildRayZer$^{\dagger}$ & 13.92 & 0.299 & 0.728 & 13.50 & 0.174 & 0.773 & 14.57 & 0.476 & 0.676 \\
\textbf{DF³-3DGS (Ours)} & \textbf{20.95} & \textbf{0.676} & \textbf{0.244} & \textbf{20.70} & \textbf{0.621} & \textbf{0.227} & \textbf{23.14} & \textbf{0.788} & \textbf{0.198} \\
\bottomrule
\end{tabular}
\vspace{-0.4em}
\end{table*}

\subsection{Additional Comparisons with Baselines}
To further validate the fairness of our comparative experiments, we conduct inference evaluations directly using the officially released pretrained weights of GenWildSplat \cite{gupta2026genwildsplat}, MU-GeNeRF \cite{MU2026GeNeRF} and WildRayZer \cite{chen2026wildrayzer}, thereby dispelling concerns that improper “retraining recipes” might lead to baseline performance degradation.
Specifically, the training and evaluation settings for the public weights of MU-GeNeRF \cite{MU2026GeNeRF} are consistent with ours; however, due to its lack of an explicit mechanism to handle unreliable observations during inference, its original paper reports results using clean, distractor-free source views for novel view rendering, whereas we use distractor-corrupted source views as inputs, resulting in different evaluation results on the same datasets.
For WildRayZer \cite{chen2026wildrayzer}, since the officially released weights are designed for two-view inputs, we select the $N=2$ source views spatially closest to the target view as inputs, whereas the results reported in the main text are obtained by retraining with $N=6$ source views.
As shown in Tab.~\ref{tab:frozen_pretrained_baselines}, GenWildSplat \cite{gupta2026genwildsplat} and WildRayZer \cite{chen2026wildrayzer} perform poorly when directly using their pretrained weights, with metrics even slightly lower than the retrained results on distractor-corrupted datasets reported in the main paper.
This indicates that the distractor suppression strategies of existing baselines have certain limitations when handling complex distractor-corrupted scenes.

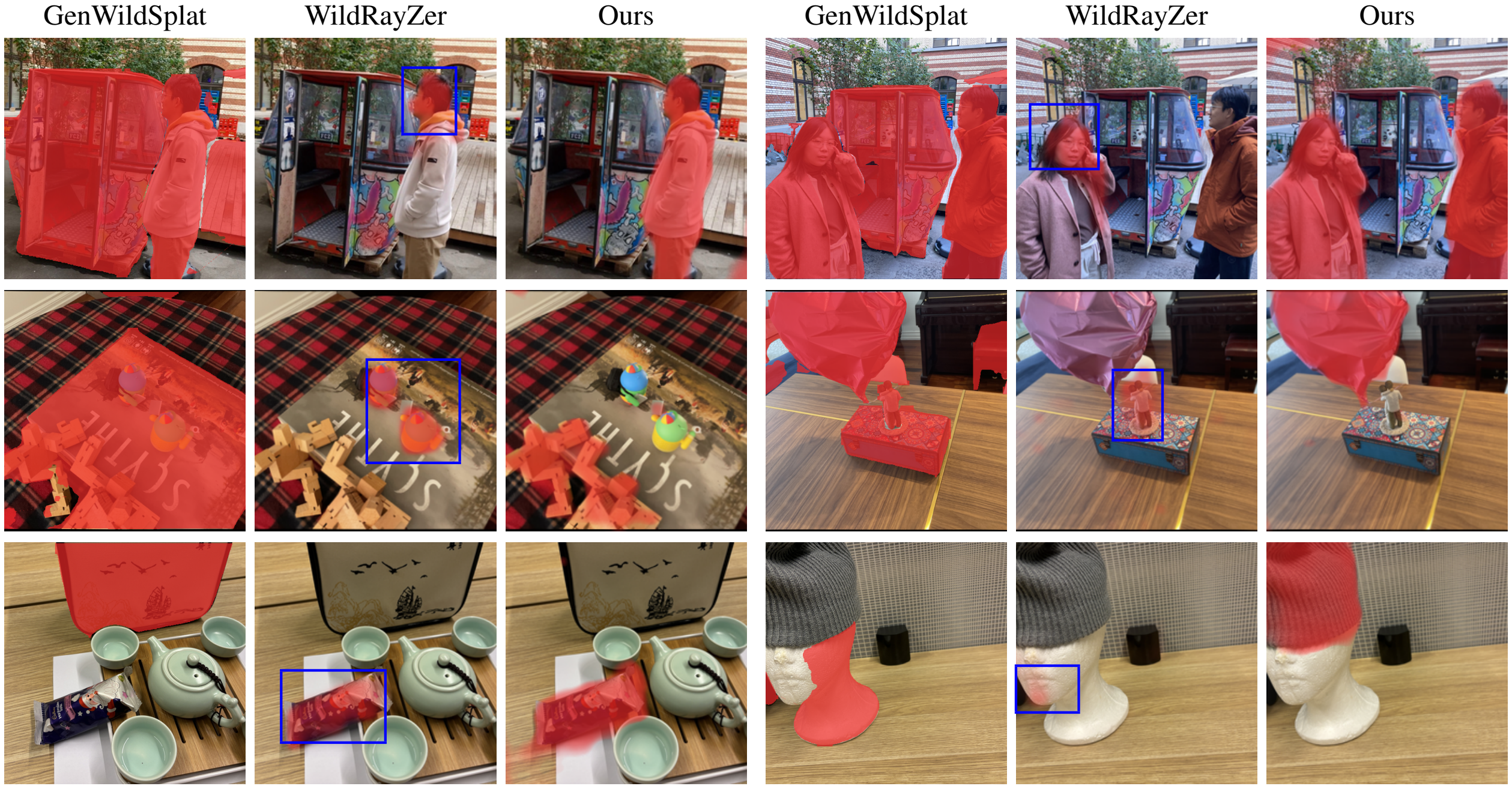
\begin{figure*}[!t]
\centering
\setlength{\tabcolsep}{.2pt}
\newcommand{\awarenessoverlay}[2]{%
  \begingroup
  \setlength{\unitlength}{.152\textwidth}%
  \begin{picture}(1,1)
    \put(0,0){\includegraphics[width=.152\textwidth]{#1}}%
    \put(0,0){\includegraphics[width=.152\textwidth]{#2}}%
  \end{picture}%
  \endgroup
}
\newcommand{\wildrayzerbox}[4]{\put(#1,#2){\color{blue}\framebox(#3,#4){}}}
\newcommand{\wildrayzerboxed}[2]{%
  \begingroup
  \setlength{\unitlength}{\dimexpr .152\textwidth/256\relax}%
  \linethickness{.8pt}%
  \begin{picture}(256,256)
    #1#2%
  \end{picture}%
  \endgroup
}
\newcommand{\wildrayzerboxedimage}[2]{%
  \wildrayzerboxed{\put(0,0){\includegraphics[width=.152\textwidth]{#1}}}{#2}%
}
\begin{tabular}{@{}c@{\hspace{3pt}}c@{\hspace{3pt}}c@{\hspace{6pt}}c@{\hspace{3pt}}c@{\hspace{3pt}}c@{}}
\small GenWildSplat & \small WildRayZer & \small Ours & \small GenWildSplat & \small WildRayZer & \small Ours\\[0.5pt]
\includegraphics[width=.152\textwidth]{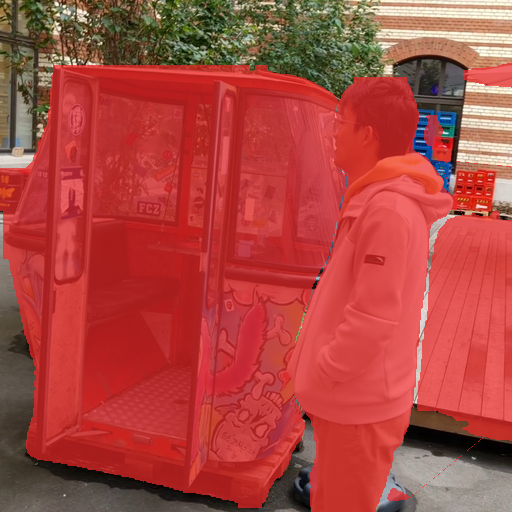} & \wildrayzerboxedimage{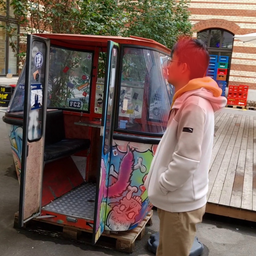}{\wildrayzerbox{158}{155}{54}{68}} & \includegraphics[width=.152\textwidth]{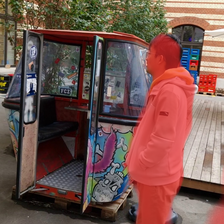} & \includegraphics[width=.152\textwidth]{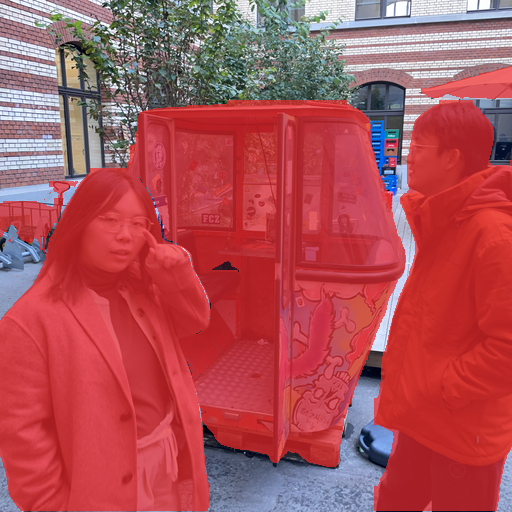} & \wildrayzerboxedimage{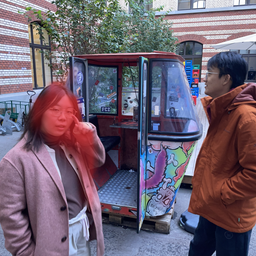}{\wildrayzerbox{16}{118}{70}{66}} & \includegraphics[width=.152\textwidth]{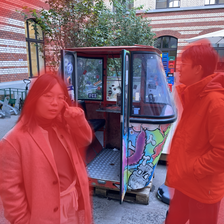}\\[0pt]
\awarenessoverlay{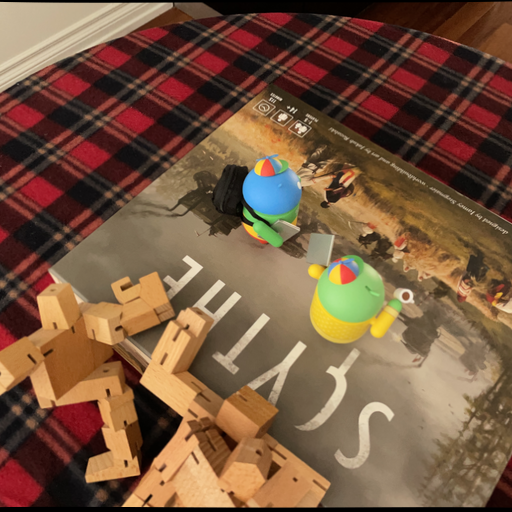}{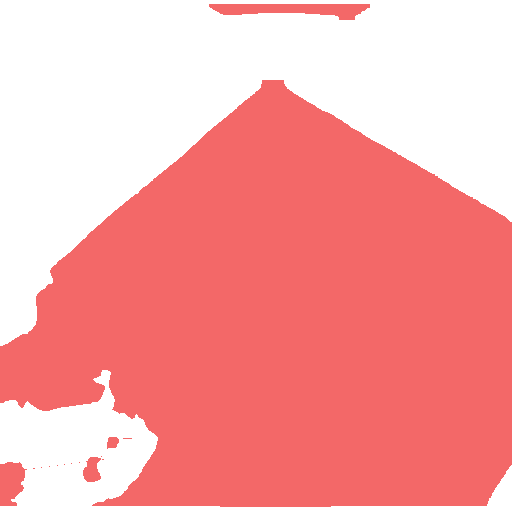} & \wildrayzerboxed{\put(0,0){\awarenessoverlay{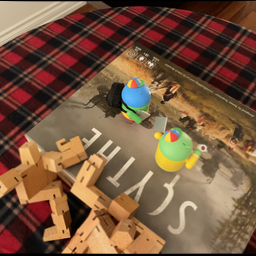}{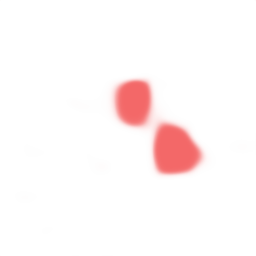}}}{\wildrayzerbox{120}{74}{96}{107}} & \awarenessoverlay{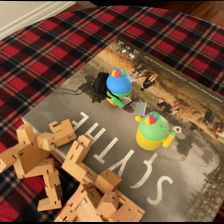}{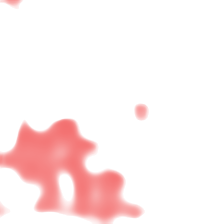} & \includegraphics[width=.152\textwidth]{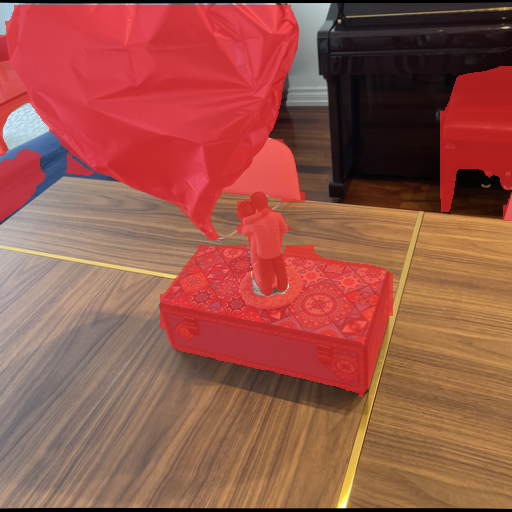} & \wildrayzerboxedimage{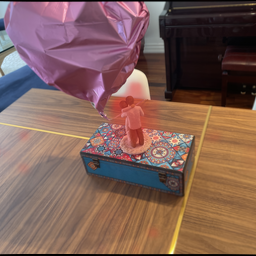}{\wildrayzerbox{104}{98}{50}{72}} & \includegraphics[width=.152\textwidth]{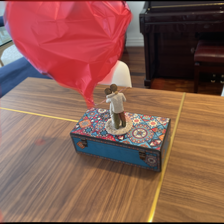}\\[0pt]
\includegraphics[width=.152\textwidth]{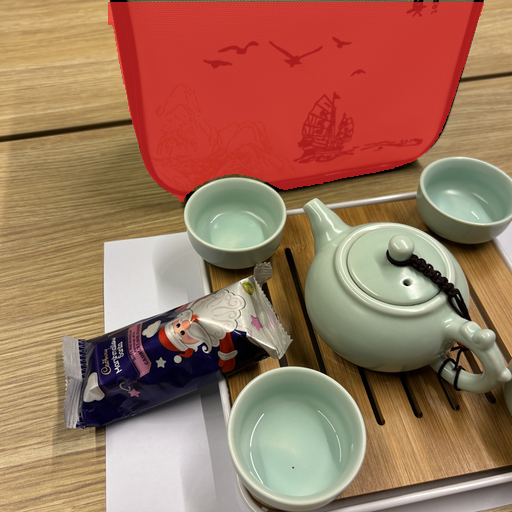} & \wildrayzerboxedimage{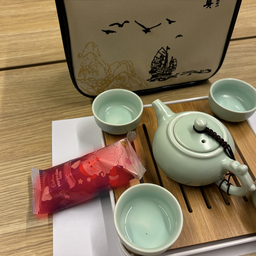}{\wildrayzerbox{29}{45}{108}{74}} & \includegraphics[width=.152\textwidth]{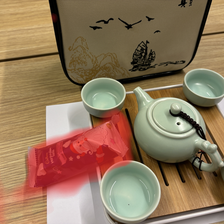} & \includegraphics[width=.152\textwidth]{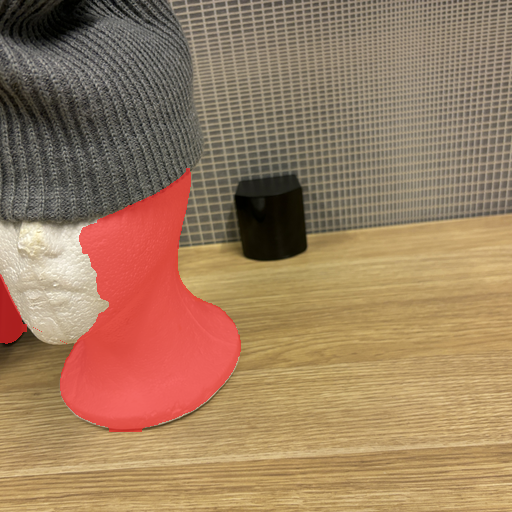} & \wildrayzerboxedimage{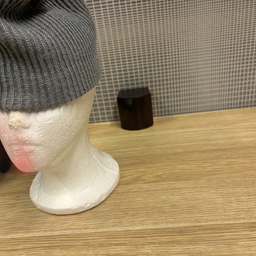}{\wildrayzerbox{1}{77}{64}{47}} & \includegraphics[width=.152\textwidth]{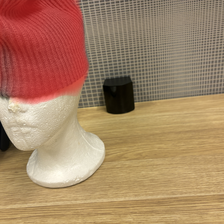}\\
\end{tabular}
\vspace{-0.4em}
\caption{\textbf{Distractor awareness comparison across different methods.}
DF³-3DGS achieves accurate, semantics-agnostic localization based on geometric consistency, whereas GenWildSplat \cite{gupta2026genwildsplat} and WildRayZer \cite{chen2026wildrayzer} are constrained by semantic priors and residual noise, respectively, limiting their effectiveness in complex scenes. Red overlays indicate predicted distractor regions.}
\vspace{-0.6em}
\label{fig:distractor_awareness_comparison}
\end{figure*}

\subsection{Distractor Awareness Comparison}
We further visualize the distractor awareness results of different methods.
As shown in Fig.~\ref{fig:distractor_awareness_comparison}, DF³-3DGS leverages geometric consistency encoded in the pretrained geometry backbone for distractor awareness, and is therefore insensitive to the semantic categories and appearance of distractors, enabling more accurate localization.
In contrast, GenWildSplat \cite{gupta2026genwildsplat} is constrained by external semantic segmentation priors (YOLOv8) and cannot effectively handle out-of-distribution or irregularly shaped distractors;
WildRayZer \cite{chen2026wildrayzer} generates motion masks based on rendering residuals, making it susceptible to residual noise induced by view variations and intricate textures, which results in poor robustness in complex scenes.

\begin{figure*}[t]
\centering
\setlength{\tabcolsep}{.5pt}
\renewcommand{\arraystretch}{1.5}

\begin{tabular}{@{}c@{\hspace{2pt}}*{4}{c}@{\hspace{5pt}}*{4}{c}@{}}

\rotatebox[origin=c]{90}{\small Source view} &
\raisebox{-0.5\height}{\includegraphics[width=.119\textwidth]{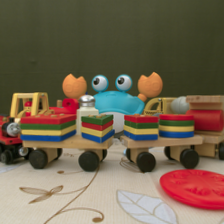}} &
\raisebox{-0.5\height}{\includegraphics[width=.119\textwidth]{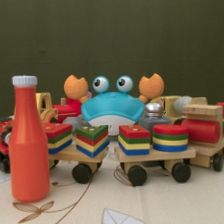}} &
\raisebox{-0.5\height}{\includegraphics[width=.119\textwidth]{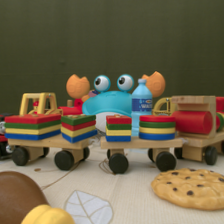}} &
\raisebox{-0.5\height}{\includegraphics[width=.119\textwidth]{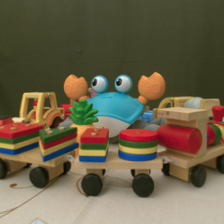}} &
\raisebox{-0.5\height}{\includegraphics[width=.119\textwidth]{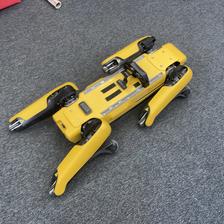}} &
\raisebox{-0.5\height}{\includegraphics[width=.119\textwidth]{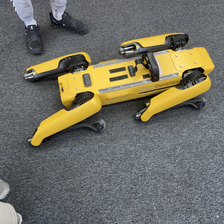}} &
\raisebox{-0.5\height}{\includegraphics[width=.119\textwidth]{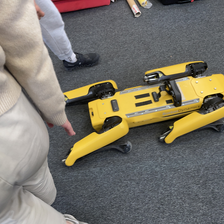}} &
\raisebox{-0.5\height}{\includegraphics[width=.119\textwidth]{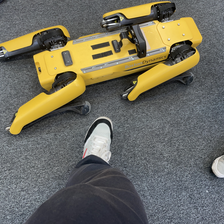}} \\[4pt]

\rotatebox[origin=c]{90}{\small DINO} &
\raisebox{-0.5\height}{\includegraphics[width=.119\textwidth]{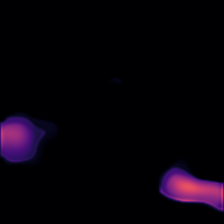}} &
\raisebox{-0.5\height}{\includegraphics[width=.119\textwidth]{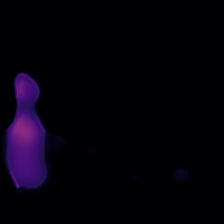}} &
\raisebox{-0.5\height}{\includegraphics[width=.119\textwidth]{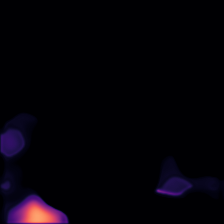}} &
\raisebox{-0.5\height}{\includegraphics[width=.119\textwidth]{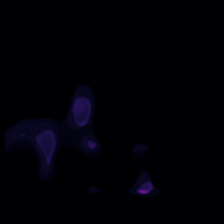}} &
\raisebox{-0.5\height}{\includegraphics[width=.119\textwidth]{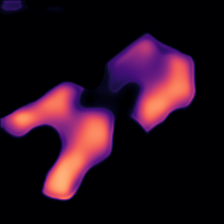}} &
\raisebox{-0.5\height}{\includegraphics[width=.119\textwidth]{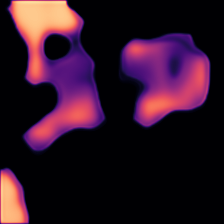}} &
\raisebox{-0.5\height}{\includegraphics[width=.119\textwidth]{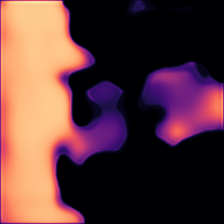}} &
\raisebox{-0.5\height}{\includegraphics[width=.119\textwidth]{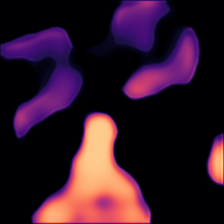}} \\[4pt]

\rotatebox[origin=c]{90}{\small Ours} &
\raisebox{-0.5\height}{\includegraphics[width=.119\textwidth]{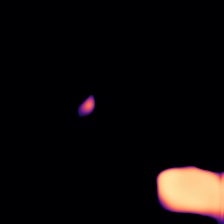}} &
\raisebox{-0.5\height}{\includegraphics[width=.119\textwidth]{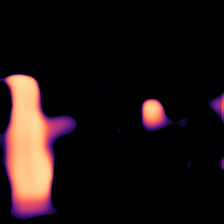}} &
\raisebox{-0.5\height}{\includegraphics[width=.119\textwidth]{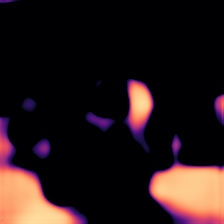}} &
\raisebox{-0.5\height}{\includegraphics[width=.119\textwidth]{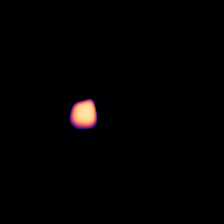}} &
\raisebox{-0.5\height}{\includegraphics[width=.119\textwidth]{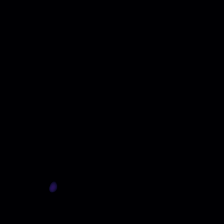}} &
\raisebox{-0.5\height}{\includegraphics[width=.119\textwidth]{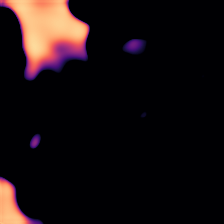}} &
\raisebox{-0.5\height}{\includegraphics[width=.119\textwidth]{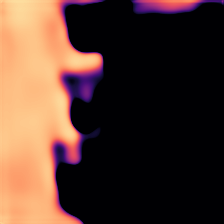}} &
\raisebox{-0.5\height}{\includegraphics[width=.119\textwidth]{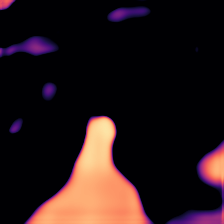}} \\
\midrule 

\rotatebox[origin=c]{90}{\small Source view} &
\raisebox{-0.5\height}{\includegraphics[width=.119\textwidth]{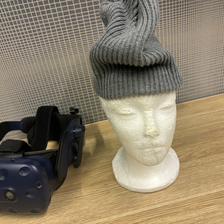}} &
\raisebox{-0.5\height}{\includegraphics[width=.119\textwidth]{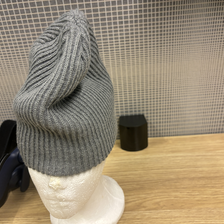}} &
\raisebox{-0.5\height}{\includegraphics[width=.119\textwidth]{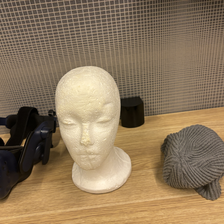}} &
\raisebox{-0.5\height}{\includegraphics[width=.119\textwidth]{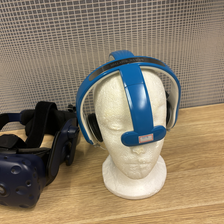}} &
\raisebox{-0.5\height}{\includegraphics[width=.119\textwidth]{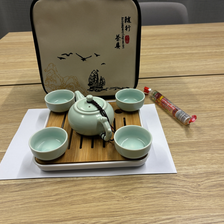}} &
\raisebox{-0.5\height}{\includegraphics[width=.119\textwidth]{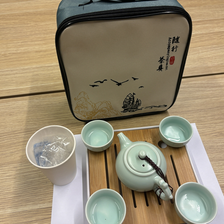}} &
\raisebox{-0.5\height}{\includegraphics[width=.119\textwidth]{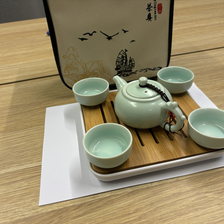}} &
\raisebox{-0.5\height}{\includegraphics[width=.119\textwidth]{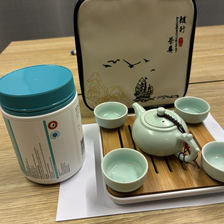}} \\[4pt]

\rotatebox[origin=c]{90}{\small DINO} &
\raisebox{-0.5\height}{\includegraphics[width=.119\textwidth]{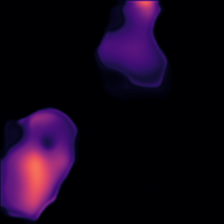}} &
\raisebox{-0.5\height}{\includegraphics[width=.119\textwidth]{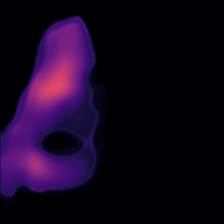}} &
\raisebox{-0.5\height}{\includegraphics[width=.119\textwidth]{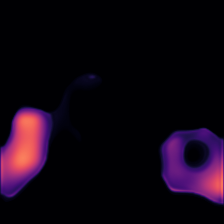}} &
\raisebox{-0.5\height}{\includegraphics[width=.119\textwidth]{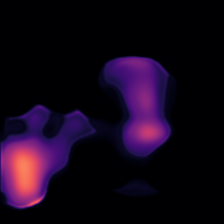}} &
\raisebox{-0.5\height}{\includegraphics[width=.119\textwidth]{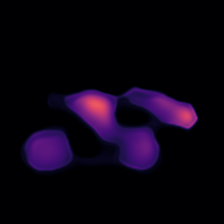}} &
\raisebox{-0.5\height}{\includegraphics[width=.119\textwidth]{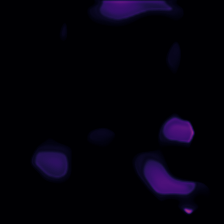}} &
\raisebox{-0.5\height}{\includegraphics[width=.119\textwidth]{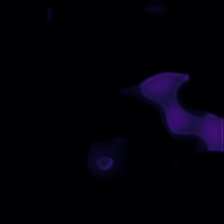}} &
\raisebox{-0.5\height}{\includegraphics[width=.119\textwidth]{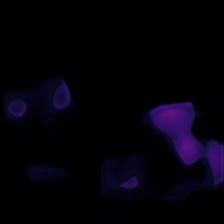}} \\[4pt]

\rotatebox[origin=c]{90}{\small Ours} &
\raisebox{-0.5\height}{\includegraphics[width=.119\textwidth]{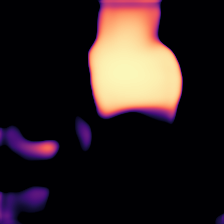}} &
\raisebox{-0.5\height}{\includegraphics[width=.119\textwidth]{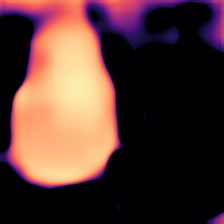}} &
\raisebox{-0.5\height}{\includegraphics[width=.119\textwidth]{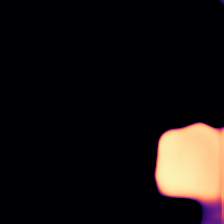}} &
\raisebox{-0.5\height}{\includegraphics[width=.119\textwidth]{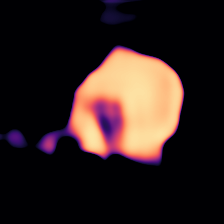}} &
\raisebox{-0.5\height}{\includegraphics[width=.119\textwidth]{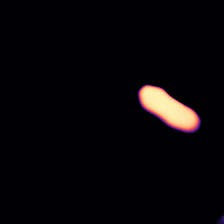}} &
\raisebox{-0.5\height}{\includegraphics[width=.119\textwidth]{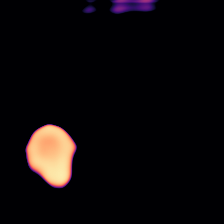}} &
\raisebox{-0.5\height}{\includegraphics[width=.119\textwidth]{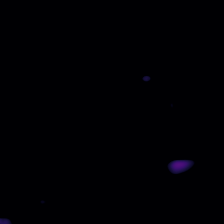}} &
\raisebox{-0.5\height}{\includegraphics[width=.119\textwidth]{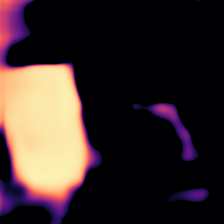}} \\

\end{tabular}
\vspace{-0.4em}
\caption{\textbf{Distractor map localization comparison.} “DINO” and “Ours” denote the distractor maps predicted by the distractor head $\mathcal H_{\mathrm{dis}}$ using DINO features $S_i$ and the geometry backbone outputs $F_i$ as inputs, respectively.}
\vspace{-0.4em}
\label{fig:dino_head_comparison}
\end{figure*}
\begin{table}[t]
\centering
\caption{\textbf{Comparison of distractor-free reconstruction performance.} “Raw Weights” and “Ours” denote applying Attention Modulation and Opacity Gate using the final-layer attention weights and the distractor maps $D_i$ predicted by $\mathcal{H}_{\text{dis}}$, respectively.}
\vspace{-0.5em}
\label{tab:raw_attn}
\setlength{\tabcolsep}{3pt}
\small
\resizebox{\columnwidth}{!}{%
\begin{tabular}{@{}l|ccc|ccc@{}}
\toprule
\multicolumn{1}{@{}l|}{\multirow{2}{*}{Variant}} & \multicolumn{3}{c|}{On-the-go} & \multicolumn{3}{c@{}}{RobustNeRF} \\
\cmidrule(lr){2-4}\cmidrule(lr){5-7}
& PSNR$\uparrow$ & SSIM$\uparrow$ & LPIPS$\downarrow$ & PSNR$\uparrow$ & SSIM$\uparrow$ & LPIPS$\downarrow$ \\
\midrule
Raw Weights &18.06  & 0.526 & 0.307 & 20.10 & 0.689 & 0.298 \\
\textbf{Ours} &  \textbf{21.21} & \textbf{0.634} & \textbf{0.206}  & \textbf{23.51} & \textbf{0.797} & \textbf{0.191} \\
\bottomrule
\end{tabular}%
}
\vspace{-0.6em}
\end{table}

\subsection{More Analysis on Distractor Awareness}
To verify the critical role of cross-view geometric consistency in distractor awareness, we conduct an ablation study where the input to the distractor head $\mathcal H_{\mathrm{dis}}$ in Eq. \ref{eq:eq2} is changed from the geometry backbone's output $F_i$ to the DINO features $S_i$ of the corresponding views.
As shown in Fig.~\ref{fig:dino_head_comparison}, relying on DINO semantics is insufficient to accurately identify transient distractors, specifically manifesting as misjudging distractor regions or failing to localize them.
This demonstrates that geometric consistency established through cross-view interactions is essential for learning reliable distractor awareness.

\begin{figure*}[t]
\centering
\setlength{\tabcolsep}{.5pt}
\renewcommand{\arraystretch}{1.5}
\newcommand{\rawattnspotimg}[1]{\raisebox{-0.5\height}{\includegraphics[width=.119\textwidth]{fig/distractor_awareness/raw_attention_vs_head_spot/#1}}}
\newcommand{\rawattnrowlabel}[1]{\raisebox{-0.5\height}{\rotatebox{90}{\small\vphantom{Ag}#1}}}

\begin{tabular}{@{}c@{\hspace{2pt}}*{4}{c}@{\hspace{5pt}}*{4}{c}@{}}

\rawattnrowlabel{Source view} &
\rawattnspotimg{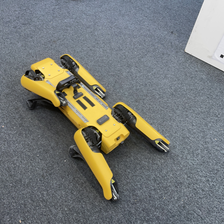} &
\rawattnspotimg{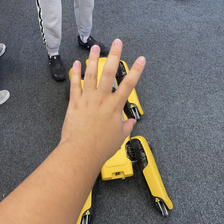} &
\rawattnspotimg{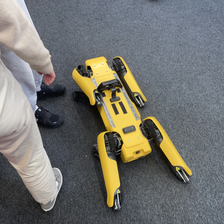} &
\rawattnspotimg{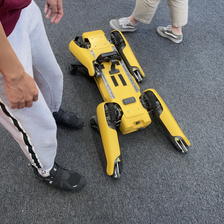} &
\rawattnspotimg{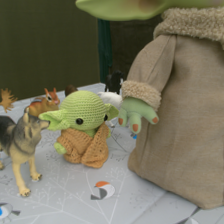} &
\rawattnspotimg{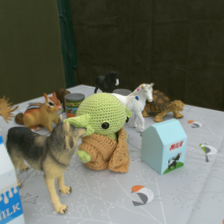} &
\rawattnspotimg{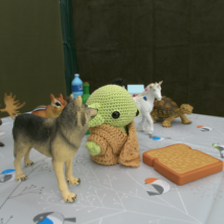} &
\rawattnspotimg{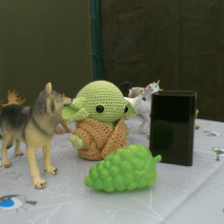} \\[4pt]

\rawattnrowlabel{Raw Weights} &
\rawattnspotimg{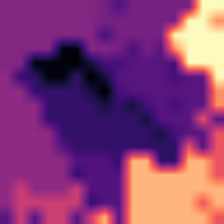} &
\rawattnspotimg{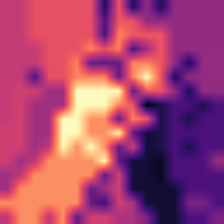} &
\rawattnspotimg{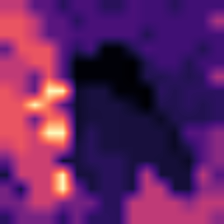} &
\rawattnspotimg{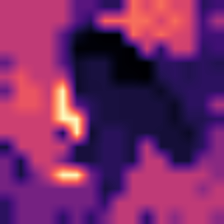} &
\rawattnspotimg{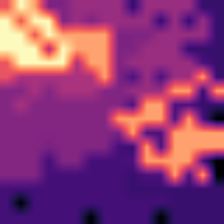} &
\rawattnspotimg{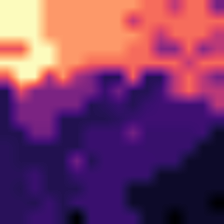} &
\rawattnspotimg{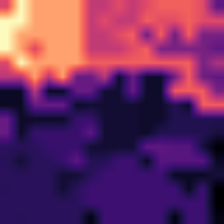} &
\rawattnspotimg{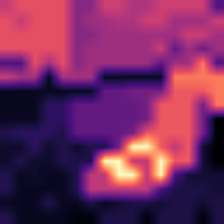} \\[4pt]

\rawattnrowlabel{Dist. map} &
\rawattnspotimg{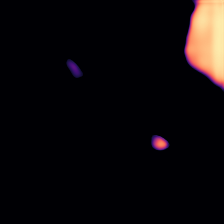} &
\rawattnspotimg{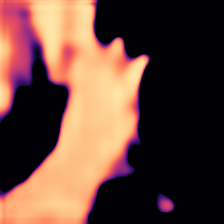} &
\rawattnspotimg{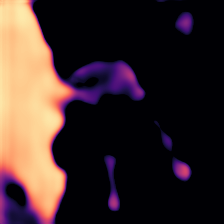} &
\rawattnspotimg{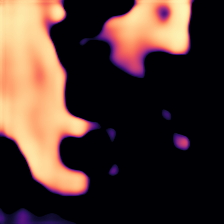} &
\rawattnspotimg{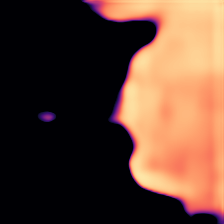} &
\rawattnspotimg{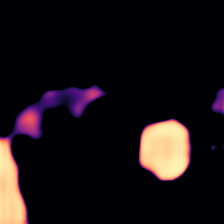} &
\rawattnspotimg{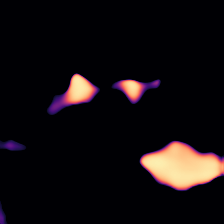} &
\rawattnspotimg{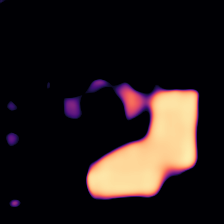} \\

\end{tabular}
\vspace{-0.4em}
\caption{\textbf{Visual comparison between raw attention weights and distractor maps predicted by the distractor head $\mathcal{H}_{\text{dis}}$.}}
\vspace{-0.6em}
\label{fig:raw_attn_vs_head_spot}
\end{figure*}
\begin{figure*}[!t]
\centering
\setlength{\tabcolsep}{0.4pt}
\newcommand{\scw}{.115\textwidth}
\newcommand{\sourcecountrowlabel}[1]{%
  \begin{minipage}[b][\scw][c]{.020\textwidth}%
  \centering\rotatebox[origin=c]{90}{\small #1}%
  \end{minipage}%
}
\begin{tabular}{@{}r*{8}{c}@{}}
\sourcecountrowlabel{Source view} & \includegraphics[width=\scw]{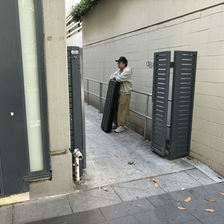} & \includegraphics[width=\scw]{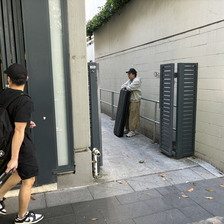} & \includegraphics[width=\scw]{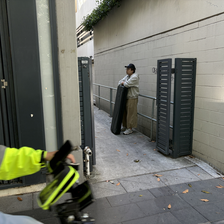} & \includegraphics[width=\scw]{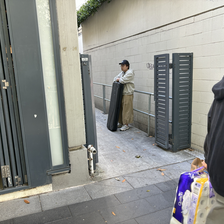} & \includegraphics[width=\scw]{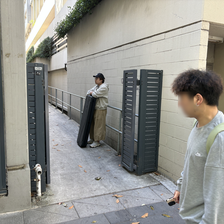} & \includegraphics[width=\scw]{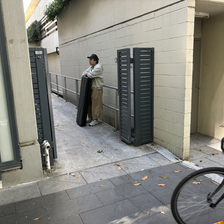} & \includegraphics[width=\scw]{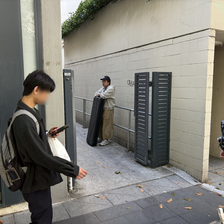} & \includegraphics[width=\scw]{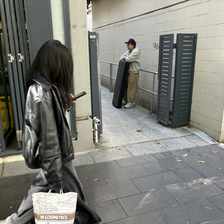} \\[-5pt]
\sourcecountrowlabel{$N=2$} & \includegraphics[width=\scw]{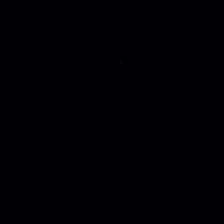} & \includegraphics[width=\scw]{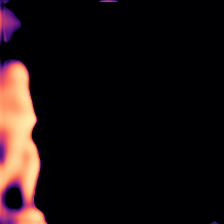} & \includegraphics[width=\scw,height=\scw]{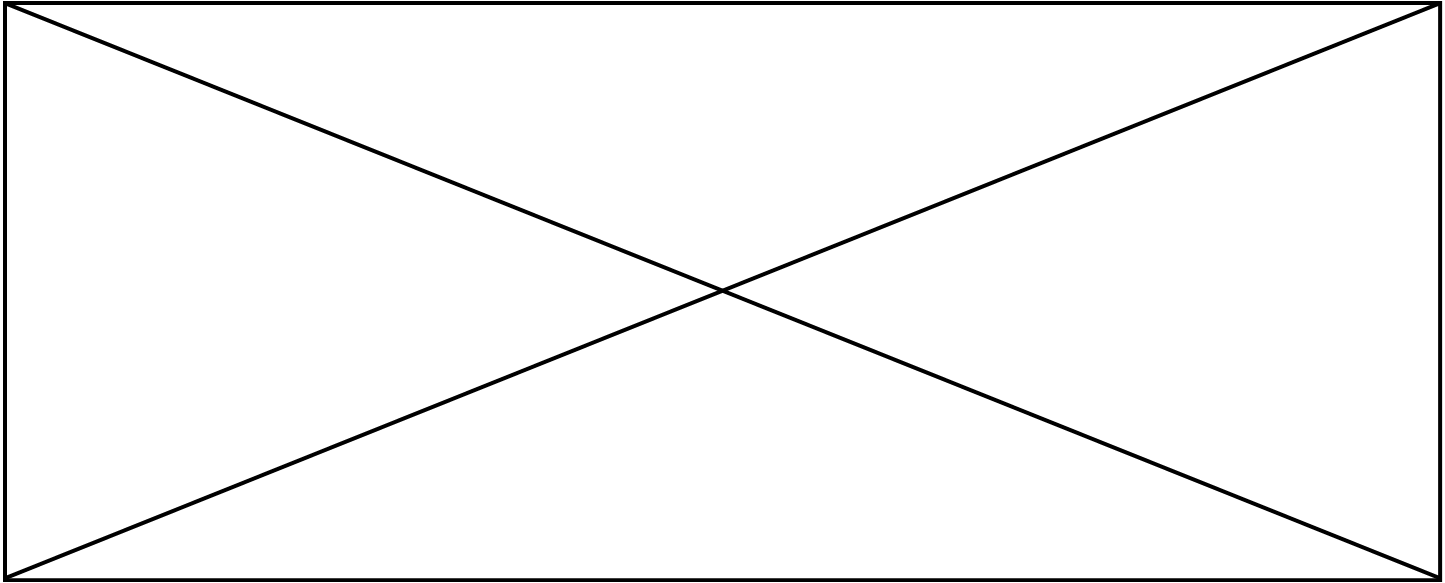} & \includegraphics[width=\scw,height=\scw]{fig/distractor_awareness/source_count/absent_view.png} & \includegraphics[width=\scw,height=\scw]{fig/distractor_awareness/source_count/absent_view.png} & \includegraphics[width=\scw,height=\scw]{fig/distractor_awareness/source_count/absent_view.png} & \includegraphics[width=\scw,height=\scw]{fig/distractor_awareness/source_count/absent_view.png} & \includegraphics[width=\scw,height=\scw]{fig/distractor_awareness/source_count/absent_view.png} \\[-5pt]
\sourcecountrowlabel{$N=4$} & \includegraphics[width=\scw]{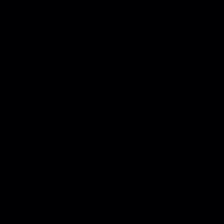} & \includegraphics[width=\scw]{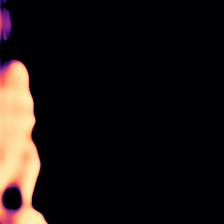} & \includegraphics[width=\scw]{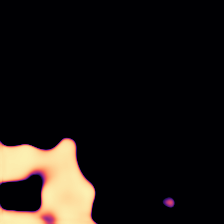} & \includegraphics[width=\scw]{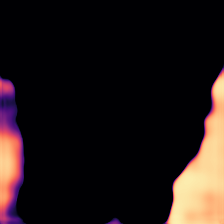} & \includegraphics[width=\scw,height=\scw]{fig/distractor_awareness/source_count/absent_view.png} & \includegraphics[width=\scw,height=\scw]{fig/distractor_awareness/source_count/absent_view.png} & \includegraphics[width=\scw,height=\scw]{fig/distractor_awareness/source_count/absent_view.png} & \includegraphics[width=\scw,height=\scw]{fig/distractor_awareness/source_count/absent_view.png} \\[-5pt]
\sourcecountrowlabel{$N=6$} & \includegraphics[width=\scw]{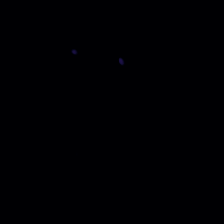} & \includegraphics[width=\scw]{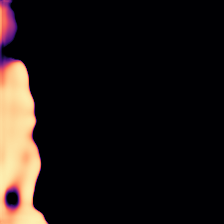} & \includegraphics[width=\scw]{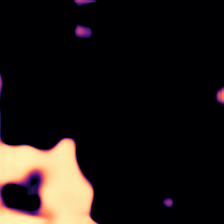} & \includegraphics[width=\scw]{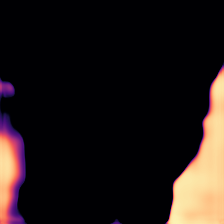} & \includegraphics[width=\scw]{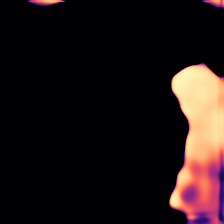} & \includegraphics[width=\scw]{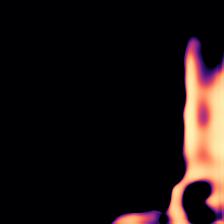} & \includegraphics[width=\scw,height=\scw]{fig/distractor_awareness/source_count/absent_view.png} & \includegraphics[width=\scw,height=\scw]{fig/distractor_awareness/source_count/absent_view.png} \\[-5pt]
\sourcecountrowlabel{$N=8$} & \includegraphics[width=\scw]{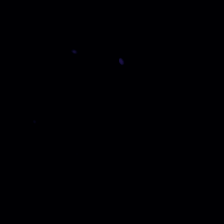} & \includegraphics[width=\scw]{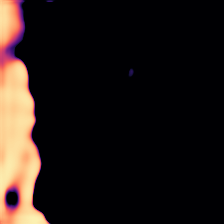} & \includegraphics[width=\scw]{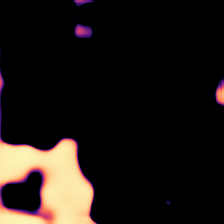} & \includegraphics[width=\scw]{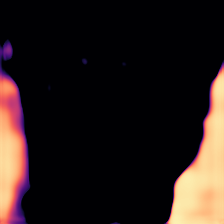} & \includegraphics[width=\scw]{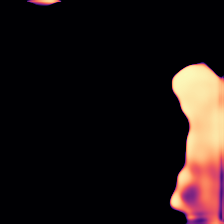} & \includegraphics[width=\scw]{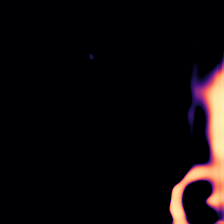} & \includegraphics[width=\scw]{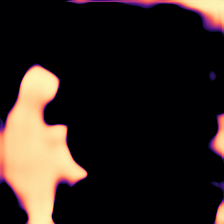} & \includegraphics[width=\scw]{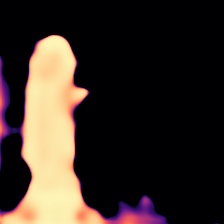} \\[1pt]
\end{tabular}\par\vspace{1pt}
\begin{tabular}{@{}r*{8}{c}@{}}
\sourcecountrowlabel{Source view} & \includegraphics[width=\scw]{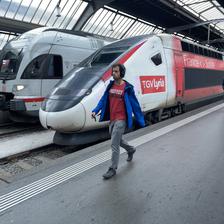} & \includegraphics[width=\scw]{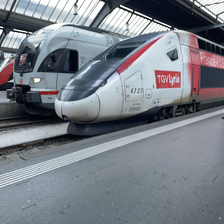} & \includegraphics[width=\scw]{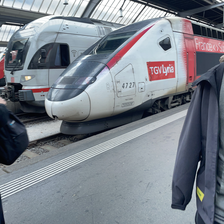} & \includegraphics[width=\scw]{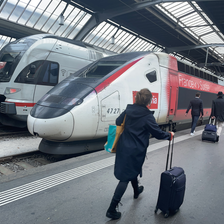} & \includegraphics[width=\scw]{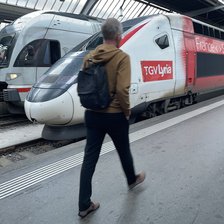} & \includegraphics[width=\scw]{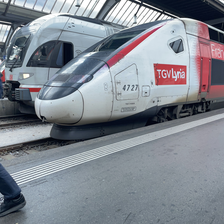} & \includegraphics[width=\scw]{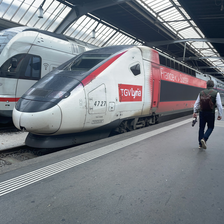} & \includegraphics[width=\scw]{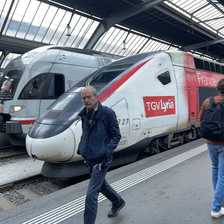} \\[-5pt]
\sourcecountrowlabel{$N=2$} & \includegraphics[width=\scw]{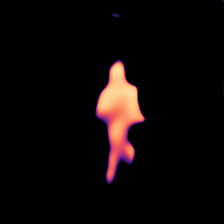} & \includegraphics[width=\scw]{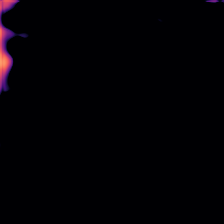} & \includegraphics[width=\scw,height=\scw]{fig/distractor_awareness/source_count/absent_view.png} & \includegraphics[width=\scw,height=\scw]{fig/distractor_awareness/source_count/absent_view.png} & \includegraphics[width=\scw,height=\scw]{fig/distractor_awareness/source_count/absent_view.png} & \includegraphics[width=\scw,height=\scw]{fig/distractor_awareness/source_count/absent_view.png} & \includegraphics[width=\scw,height=\scw]{fig/distractor_awareness/source_count/absent_view.png} & \includegraphics[width=\scw,height=\scw]{fig/distractor_awareness/source_count/absent_view.png} \\[-5pt]
\sourcecountrowlabel{$N=4$} & \includegraphics[width=\scw]{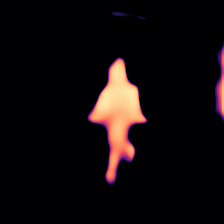} & \includegraphics[width=\scw]{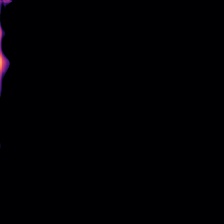} & \includegraphics[width=\scw]{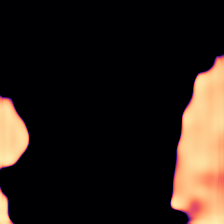} & \includegraphics[width=\scw]{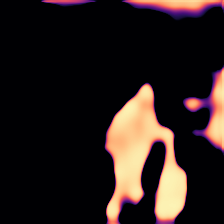} & \includegraphics[width=\scw,height=\scw]{fig/distractor_awareness/source_count/absent_view.png} & \includegraphics[width=\scw,height=\scw]{fig/distractor_awareness/source_count/absent_view.png} & \includegraphics[width=\scw,height=\scw]{fig/distractor_awareness/source_count/absent_view.png} & \includegraphics[width=\scw,height=\scw]{fig/distractor_awareness/source_count/absent_view.png} \\[-5pt]
\sourcecountrowlabel{$N=6$} & \includegraphics[width=\scw]{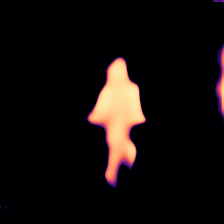} & \includegraphics[width=\scw]{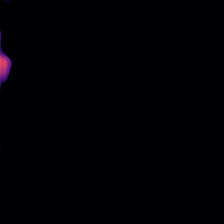} & \includegraphics[width=\scw]{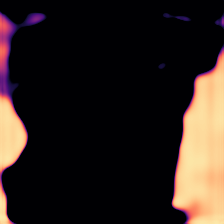} & \includegraphics[width=\scw]{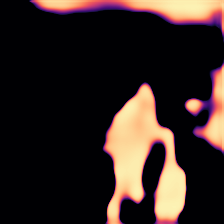} & \includegraphics[width=\scw]{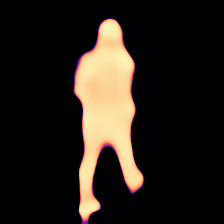} & \includegraphics[width=\scw]{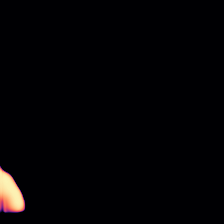} & \includegraphics[width=\scw,height=\scw]{fig/distractor_awareness/source_count/absent_view.png} & \includegraphics[width=\scw,height=\scw]{fig/distractor_awareness/source_count/absent_view.png} \\[-5pt]
\sourcecountrowlabel{$N=8$} & \includegraphics[width=\scw]{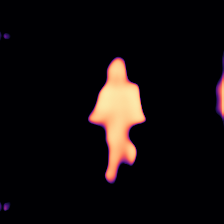} & \includegraphics[width=\scw]{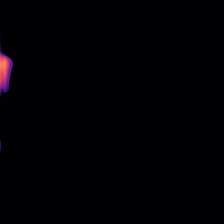} & \includegraphics[width=\scw]{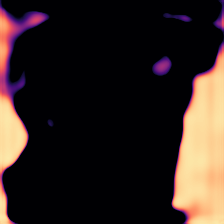} & \includegraphics[width=\scw]{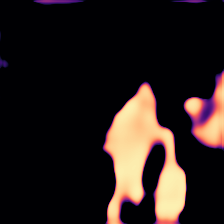} & \includegraphics[width=\scw]{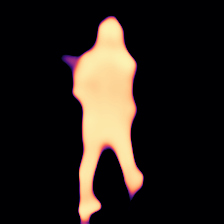} & \includegraphics[width=\scw]{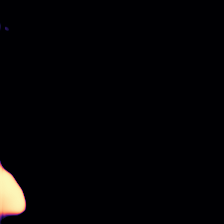} & \includegraphics[width=\scw]{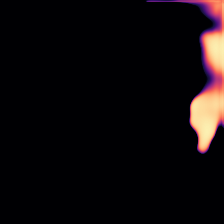} & \includegraphics[width=\scw]{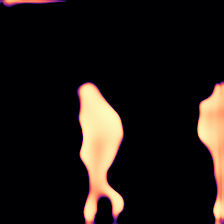} \\
\end{tabular}
\vspace{-0.6em}
\caption{\textbf{Effect of source-view count on distractor awareness.} Qualitative comparison of predicted distractor maps with different numbers of source views $N=4,6,8$. }
\vspace{-1.0em}
\label{fig:source_count_masks_corner_crab2}
\end{figure*}

\begin{figure*}[!t]
  \centering
  \captionsetup[subfigure]{font=normalsize} 
  \begin{subfigure}[t]{.48\textwidth}
    \centering
    \includegraphics[width=\linewidth]{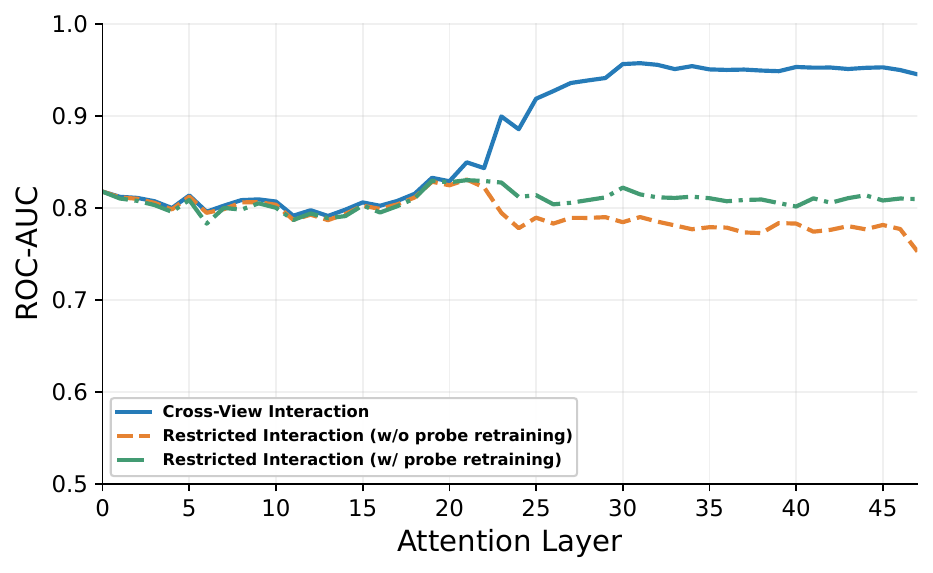}
    \caption{AnySplat}
  \end{subfigure} \hfill
  \begin{subfigure}[t]{.48\textwidth}
    \centering
    \includegraphics[width=\linewidth]{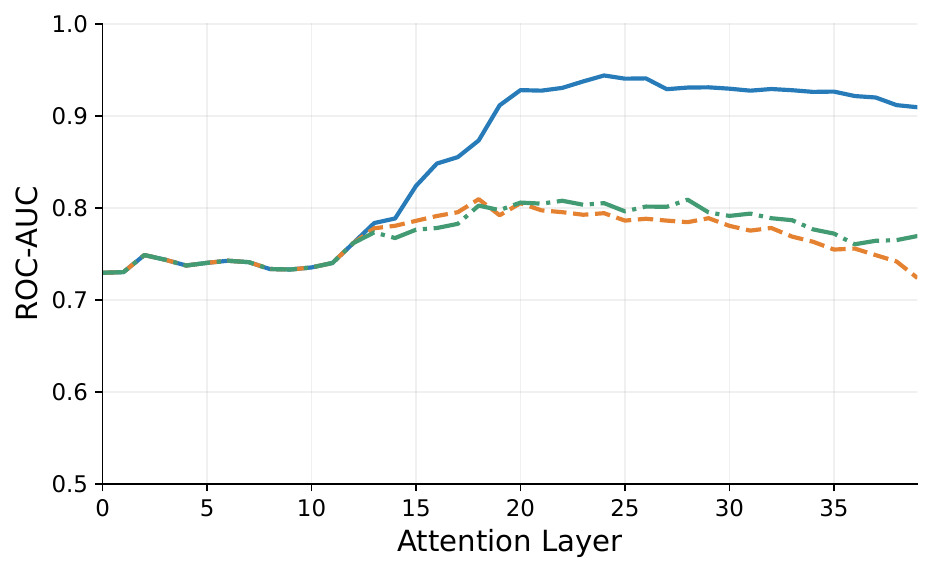}
    \caption{DA3}
  \end{subfigure}
  \vspace{-0.4em}
  \caption{\textbf{Feature separability in different feed-forward models.} The pretrained geometry backbones of AnySplat \cite{jiang2025anysplat} and DA3 \cite{lin2026depth} also exhibit the ability to distinguish transient distractors from static structures, and both benefit from cross-view interactions.}
    \vspace{-0.2em}
  \label{fig:backbone_layer_auc}
\end{figure*}
\begin{figure*}[!t]
  \centering
  \definecolor{backbonegtpose}{RGB}{85,85,85}
  \definecolor{backboneanypose}{RGB}{217,130,43}
  \definecolor{backboneda3pose}{RGB}{76,155,121}
  \definecolor{backboneyonopose}{RGB}{40,123,183}
  \newcommand{\posecolorlabel}[2]{{\setlength{\fboxsep}{1pt}\colorbox{#1!25}{\textcolor{black}{#2}}}}
  \newcommand{\backbonerender}[1]{\includegraphics[width=.137\textwidth]{fig/observation/backbone_render_comparison/#1}}
  \newcommand{\backbonepose}[1]{{\setlength{\fboxsep}{0pt}\setlength{\fboxrule}{.35pt}\fcolorbox{black!18}{white}{\includegraphics[width=.137\textwidth]{fig/observation/backbone_render_comparison/#1}}}}
  \begin{tabular}{@{}c@{\hspace{2pt}}c@{\hspace{2pt}}c@{\hspace{2pt}}c@{\hspace{2pt}}c@{\hspace{2pt}}c@{\hspace{2pt}}c@{}}
    \multicolumn{2}{c}{\small AnySplat} & \multicolumn{2}{c}{\small DA3} & \multicolumn{2}{c}{\small YoNoSplat} & \small GT \\[1pt]
    \backbonerender{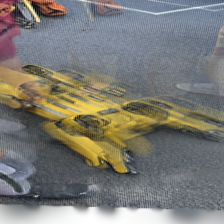} & \backbonepose{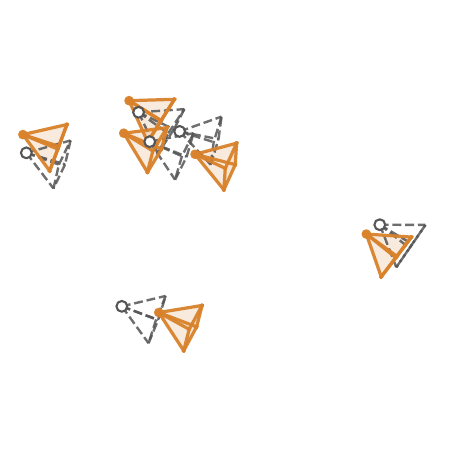} & \backbonerender{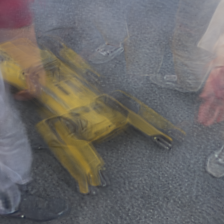} & \backbonepose{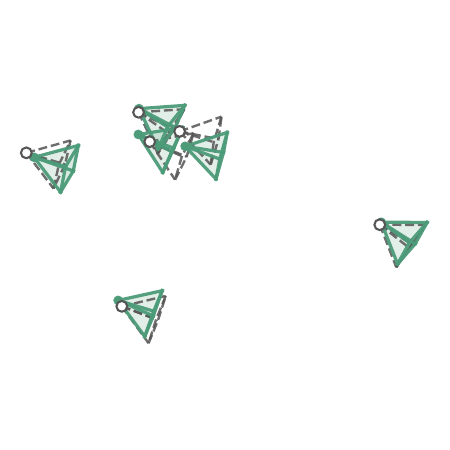} & \backbonerender{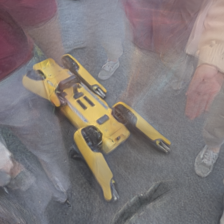} & \backbonepose{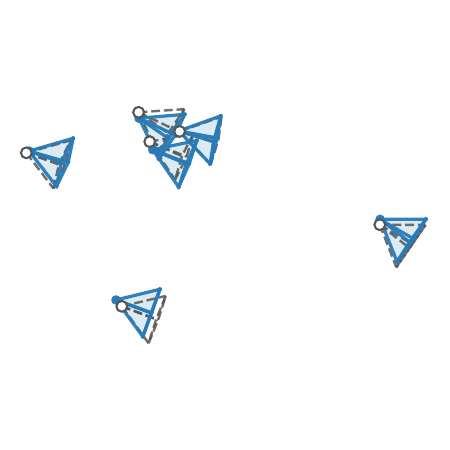} & \backbonerender{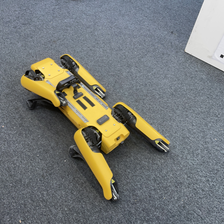} \\[1pt]
    \backbonerender{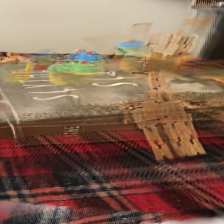} & \backbonepose{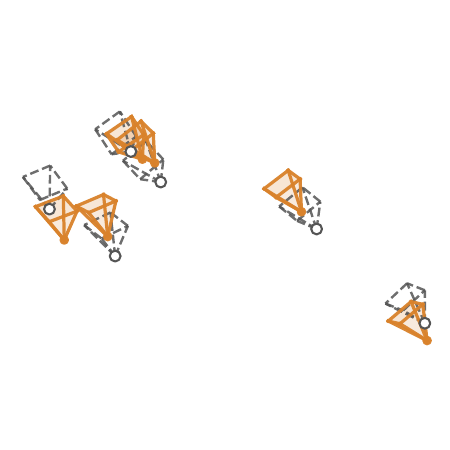} & \backbonerender{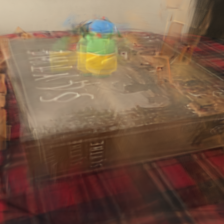} & \backbonepose{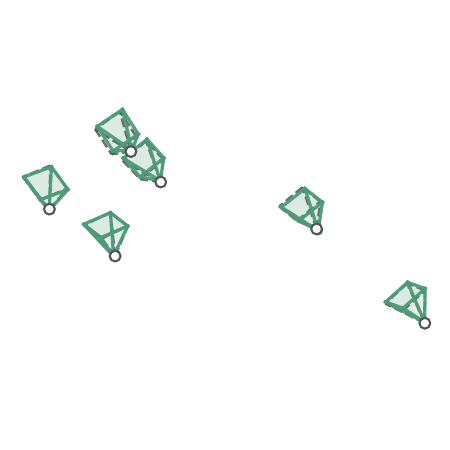} & \backbonerender{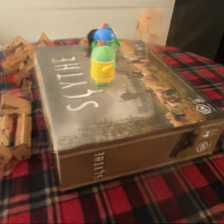} & \backbonepose{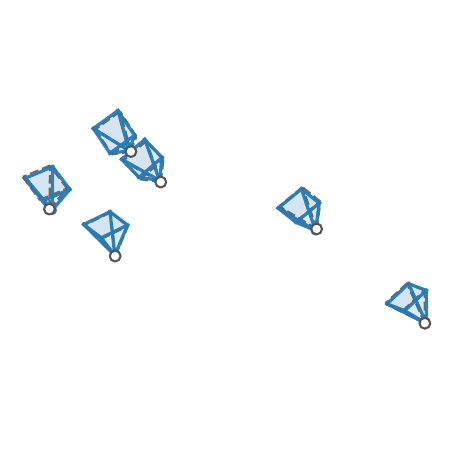} & \backbonerender{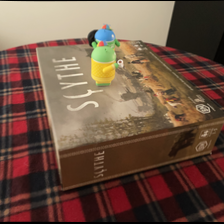} \\[1pt]
    \backbonerender{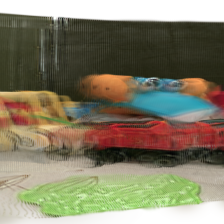} & \backbonepose{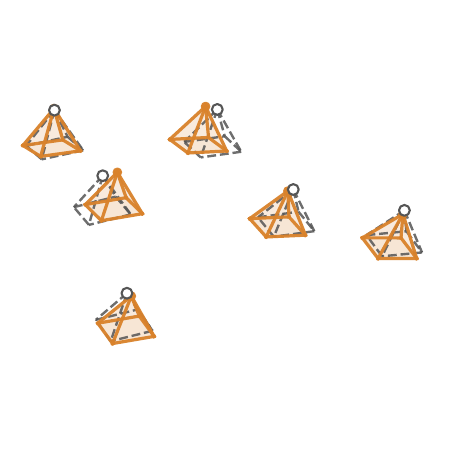} & \backbonerender{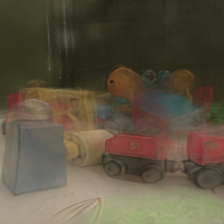} & \backbonepose{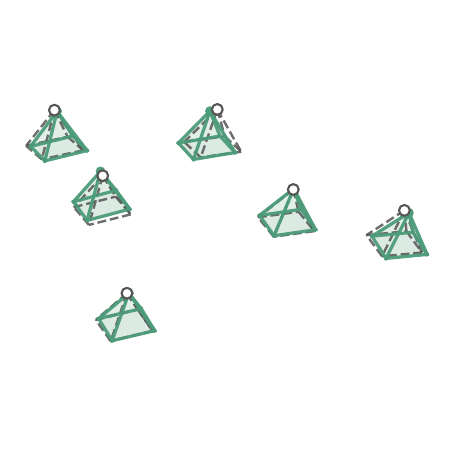} & \backbonerender{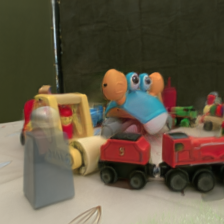} & \backbonepose{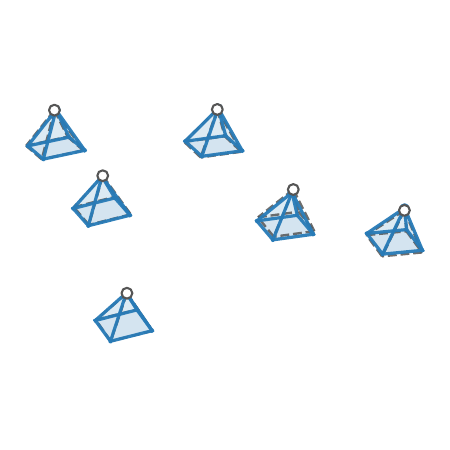} & \backbonerender{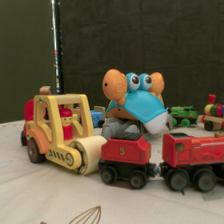}
  \end{tabular}
  \vspace{-0.4em}
  \caption{\textbf{Novel view rendering and pose estimation of different feed-forward methods.} Note that dashed gray pyramids show \posecolorlabel{backbonegtpose}{ground-truth} poses; orange, green, and blue pyramids show the predictions of \posecolorlabel{backboneanypose}{AnySplat} \cite{jiang2025anysplat}, \posecolorlabel{backboneda3pose}{DA3} \cite{lin2026depth} and \posecolorlabel{backboneyonopose}{YoNoSplat} \cite{ye2026yonosplat}, respectively.}
  \vspace{-0.2em}
  \label{fig:backbone_render_comparison}
\end{figure*}

Although the diagnostic experiments in Sec. \ref{sec:obser} show that the pretrained geometry backbone implicitly encodes geometric consistency cues that distinguish transient distractors from static structures through cross-view interactions, with deeper-layer features exhibiting pronounced linear separability, 
it should be noted that these experiments serve solely to analyze the underlying mechanism. 
Specifically, the linear probes rely on mask-supervised training on RobustNeRF \cite{sabour2023robustnerf} and DAVIS \cite{pont20172017}, which does not imply that the backbone's raw attention weights can be directly used for distractor localization. 
To verify this, we directly utilize the final-layer attention weights for Attention Modulation and Opacity Gate, thereby eliminating the step of training the distractor head $\mathcal{H}_{\text{dis}}$.
As shown in Tab.~\ref{tab:raw_attn} and Fig.~\ref{fig:raw_attn_vs_head_spot}, this strategy leads to a significant degradation in distractor-free reconstruction performance.
This is because attention weights inherently reflect inter-feature correlation rather than observation reliability; 
directly treating them as distractor confidence leads to  erroneous suppression or under-suppression. 
In contrast, by training the distractor head $\mathcal{H}_{\text{dis}}$ on the geometry backbone's output features $F_i$ with a self-supervised objective built upon cross-view rendering residuals, which decodes the discriminative cues implicitly encoded in the geometry backbone into pixel-wise distractor maps $D_i$, providing more reliable guidance for subsequent distractor suppression.

To investigate the impact of the number of source views $N$ on distractor awareness, we set the number of input source views to $N \in \{2, 4, 6, 8\}$ for qualitative evaluation. As shown in Fig.~\ref{fig:source_count_masks_corner_crab2}, under all four settings, the distractor head $\mathcal H_{\mathrm{dis}}$ accurately localizes the distractor regions, and the predicted distractor maps remain overall stable. This demonstrates that our distractor awareness strategy can effectively extract geometric consistency cues from limited cross-view observations, exhibiting strong robustness to variations in the number of source views.

\subsection{Feed-forward Baseline Analysis}
In this paper, we use YoNoSplat \cite{ye2026yonosplat} as the base feed-forward model and conduct an in-depth analysis of the feature separability between transient distractors and static structures in its pretrained geometry backbone, revealing the correlation between this separability and cross-view interactions.
To verify the generality of the observation in Sec. \ref{sec:obser}, we further investigate other feed-forward methods, such as AnySplat \cite{jiang2025anysplat} and DA3 \cite{lin2026depth}.
As shown in Fig.~\ref{fig:backbone_layer_auc}, both models similarly contain discriminative cues capable of distinguishing between transient distractors and static structures, and equally benefit from cross-view interactions.
This indicates that this property is not unique to YoNoSplat \cite{ye2026yonosplat}, but rather a common characteristic of such feed-forward methods built upon geometry backbones.

\begin{table}[t]
\centering
\caption{\textbf{Cross-backbone transfer results.} “\textit{+Ours}” indicates that our distractor suppression strategy is incorporated into AnySplat \cite{jiang2025anysplat} and DA3 \cite{lin2026depth}.}
\vspace{-0.5em}
\label{tab:cross_backbone_transfer}
\setlength{\tabcolsep}{3pt}
\small
\resizebox{\columnwidth}{!}{%
\begin{tabular}{@{}l|ccc|ccc@{}}
\toprule
\multicolumn{1}{@{}l|}{\multirow{2}{*}{Variant}} & \multicolumn{3}{c|}{On-the-go (distractor)} & \multicolumn{3}{c@{}}{RE10K (static)} \\
\cmidrule(lr){2-4}\cmidrule(lr){5-7}
& PSNR$\uparrow$ & SSIM$\uparrow$ & LPIPS$\downarrow$ & PSNR$\uparrow$ & SSIM$\uparrow$ & LPIPS$\downarrow$ \\
\midrule
AnySplat & 16.69 & 0.419 & 0.382 & 23.18 & 0.796 & 0.172 \\
\quad \textit{+Ours} & \textbf{17.94} & \textbf{0.451} & \textbf{0.316} & 22.63 & 0.789 & 0.178 \\
DA3 & 17.48 & 0.393 & 0.359 & 21.28 & 0.704 & 0.196 \\
\quad \textit{+Ours} & \textbf{18.33} & \textbf{0.432} & \textbf{0.308} & 20.92 & 0.690 & 0.199 \\
\bottomrule
\end{tabular}%
}
\vspace{-0.6em}
\end{table}

\begin{figure*}[t]
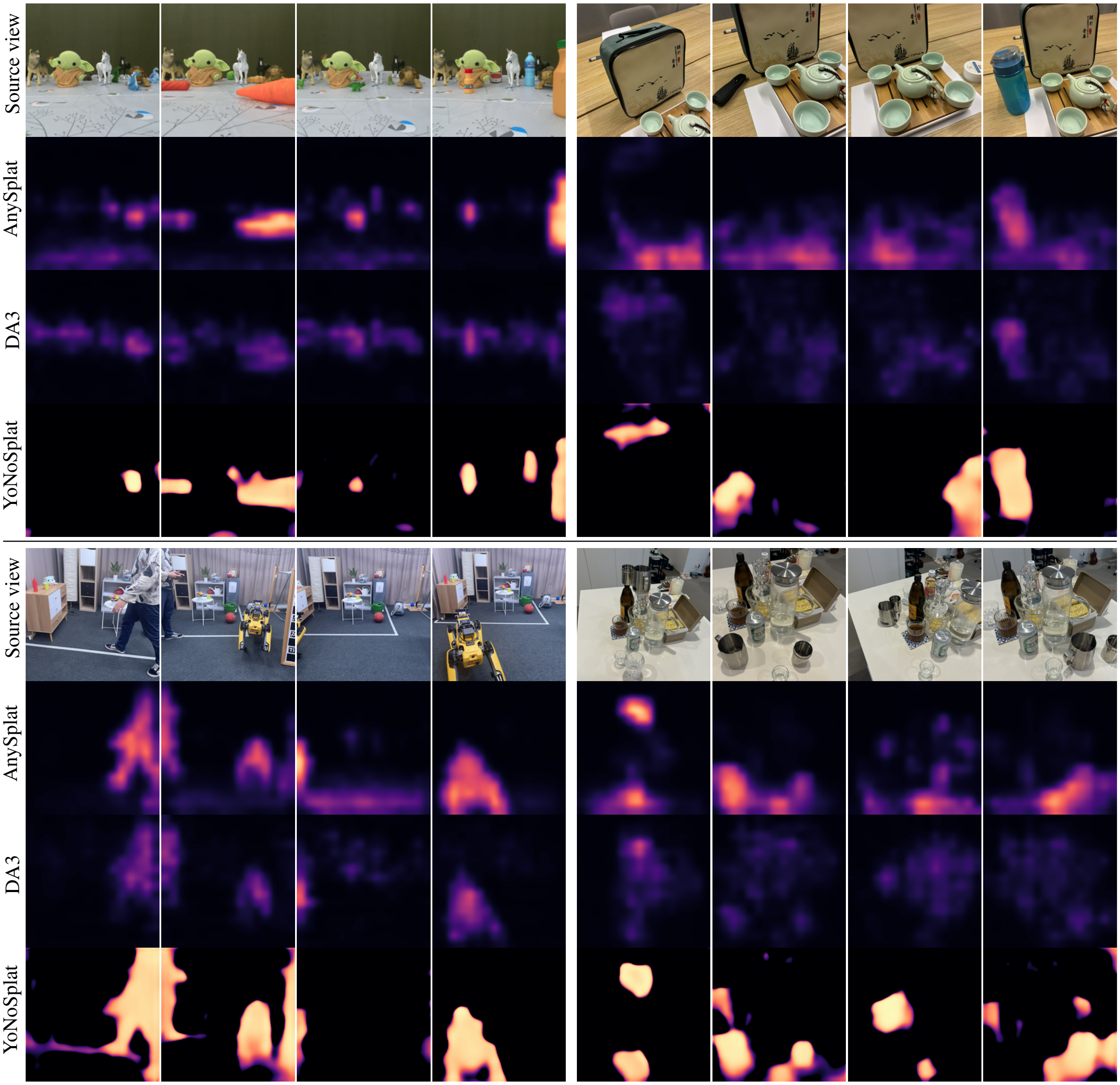

\centering
\setlength{\tabcolsep}{.5pt}
\renewcommand{\arraystretch}{1.12}
\def\bdmcell#1#2#3{\raisebox{-0.5\height}{\includegraphics[width=.118\textwidth]{fig/backbone_distractor_masks/#1/#2_#3.png}}}
\begin{tabular}{@{}c@{\hspace{2pt}}*{4}{c}@{\hspace{5pt}}*{4}{c}@{}}
\rotatebox[origin=c]{90}{\small Source view} &
\bdmcell{pdf9_03_yoda_clean_012}{input}{0} &
\bdmcell{pdf9_03_yoda_clean_012}{input}{1} &
\bdmcell{pdf9_03_yoda_clean_012}{input}{2} &
\bdmcell{pdf9_03_yoda_clean_012}{input}{3} &
\bdmcell{pdf9_06_yoda_clean_039}{input}{0} &
\bdmcell{pdf9_06_yoda_clean_039}{input}{2} &
\bdmcell{pdf9_06_yoda_clean_039}{input}{4} &
\bdmcell{pdf9_06_yoda_clean_039}{input}{5} \\
\rotatebox[origin=c]{90}{\small AnySplat} &
\bdmcell{pdf9_03_yoda_clean_012}{anysplat}{0} &
\bdmcell{pdf9_03_yoda_clean_012}{anysplat}{1} &
\bdmcell{pdf9_03_yoda_clean_012}{anysplat}{2} &
\bdmcell{pdf9_03_yoda_clean_012}{anysplat}{3} &
\bdmcell{pdf9_06_yoda_clean_039}{anysplat}{0} &
\bdmcell{pdf9_06_yoda_clean_039}{anysplat}{2} &
\bdmcell{pdf9_06_yoda_clean_039}{anysplat}{4} &
\bdmcell{pdf9_06_yoda_clean_039}{anysplat}{5} \\
\rotatebox[origin=c]{90}{\small DA3} &
\bdmcell{pdf9_03_yoda_clean_012}{da3}{0} &
\bdmcell{pdf9_03_yoda_clean_012}{da3}{1} &
\bdmcell{pdf9_03_yoda_clean_012}{da3}{2} &
\bdmcell{pdf9_03_yoda_clean_012}{da3}{3} &
\bdmcell{pdf9_06_yoda_clean_039}{da3}{0} &
\bdmcell{pdf9_06_yoda_clean_039}{da3}{2} &
\bdmcell{pdf9_06_yoda_clean_039}{da3}{4} &
\bdmcell{pdf9_06_yoda_clean_039}{da3}{5} \\
\rotatebox[origin=c]{90}{\small YoNoSplat} &
\bdmcell{pdf9_03_yoda_clean_012}{yonosplat}{0} &
\bdmcell{pdf9_03_yoda_clean_012}{yonosplat}{1} &
\bdmcell{pdf9_03_yoda_clean_012}{yonosplat}{2} &
\bdmcell{pdf9_03_yoda_clean_012}{yonosplat}{3} &
\bdmcell{pdf9_06_yoda_clean_039}{yonosplat}{0} &
\bdmcell{pdf9_06_yoda_clean_039}{yonosplat}{2} &
\bdmcell{pdf9_06_yoda_clean_039}{yonosplat}{4} &
\bdmcell{pdf9_06_yoda_clean_039}{yonosplat}{5} \\
\midrule
\rotatebox[origin=c]{90}{\small Source view} &
\bdmcell{pdf9_07_corner_extra_003}{input}{1} &
\bdmcell{pdf9_07_corner_extra_003}{input}{2} &
\bdmcell{pdf9_07_corner_extra_003}{input}{4} &
\bdmcell{pdf9_07_corner_extra_003}{input}{5} &
\bdmcell{pdf9_10_071125_GlassyContainers_extra_085}{input}{0} &
\bdmcell{pdf9_10_071125_GlassyContainers_extra_085}{input}{1} &
\bdmcell{pdf9_10_071125_GlassyContainers_extra_085}{input}{3} &
\bdmcell{pdf9_10_071125_GlassyContainers_extra_085}{input}{5} \\
\rotatebox[origin=c]{90}{\small AnySplat} &
\bdmcell{pdf9_07_corner_extra_003}{anysplat}{1} &
\bdmcell{pdf9_07_corner_extra_003}{anysplat}{2} &
\bdmcell{pdf9_07_corner_extra_003}{anysplat}{4} &
\bdmcell{pdf9_07_corner_extra_003}{anysplat}{5} &
\bdmcell{pdf9_10_071125_GlassyContainers_extra_085}{anysplat}{0} &
\bdmcell{pdf9_10_071125_GlassyContainers_extra_085}{anysplat}{1} &
\bdmcell{pdf9_10_071125_GlassyContainers_extra_085}{anysplat}{3} &
\bdmcell{pdf9_10_071125_GlassyContainers_extra_085}{anysplat}{5} \\
\rotatebox[origin=c]{90}{\small DA3} &
\bdmcell{pdf9_07_corner_extra_003}{da3}{1} &
\bdmcell{pdf9_07_corner_extra_003}{da3}{2} &
\bdmcell{pdf9_07_corner_extra_003}{da3}{4} &
\bdmcell{pdf9_07_corner_extra_003}{da3}{5} &
\bdmcell{pdf9_10_071125_GlassyContainers_extra_085}{da3}{0} &
\bdmcell{pdf9_10_071125_GlassyContainers_extra_085}{da3}{1} &
\bdmcell{pdf9_10_071125_GlassyContainers_extra_085}{da3}{3} &
\bdmcell{pdf9_10_071125_GlassyContainers_extra_085}{da3}{5} \\
\rotatebox[origin=c]{90}{\small YoNoSplat} &
\bdmcell{pdf9_07_corner_extra_003}{yonosplat}{1} &
\bdmcell{pdf9_07_corner_extra_003}{yonosplat}{2} &
\bdmcell{pdf9_07_corner_extra_003}{yonosplat}{4} &
\bdmcell{pdf9_07_corner_extra_003}{yonosplat}{5} &
\bdmcell{pdf9_10_071125_GlassyContainers_extra_085}{yonosplat}{0} &
\bdmcell{pdf9_10_071125_GlassyContainers_extra_085}{yonosplat}{1} &
\bdmcell{pdf9_10_071125_GlassyContainers_extra_085}{yonosplat}{3} &
\bdmcell{pdf9_10_071125_GlassyContainers_extra_085}{yonosplat}{5} \\
\end{tabular}
\vspace{-0.4em}
\caption{\textbf{Distractor map comparison across feed-forward models.} AnySplat \cite{jiang2025anysplat} and DA3 \cite{lin2026depth} are insufficient to support reliable distractor-aware learning under self-supervision, with their predicted distractor regions exhibiting noticeable localization deviations.}
\vspace{-0.2em}
\label{fig:backbone_distractor_masks}
\end{figure*}

However, feature-level separability does not necessarily imply that the model can provide a reliable training foundation for distractor awareness learning. 
As shown in Fig.~\ref{fig:backbone_render_comparison} and Fig.~\ref{fig:backbone_distractor_masks}, both AnySplat \cite{jiang2025anysplat} and DA3 \cite{lin2026depth} exhibit noticeable structural distortions and reconstruction degradation under the pose-free setting.
Since the distractor head $\mathcal{H}_{\mathrm{dis}}$ uses cross-view rendering residuals as self-supervision signals, camera estimation errors and reconstruction errors of static structures are inevitably entangled into the residuals, making it difficult for the distractor head $\mathcal{H}_{\mathrm{dis}}$ to stably learn to localize distractors.

Furthermore, we apply the distractor head $\mathcal H_{\mathrm{dis}}$ trained on YoNoSplat \cite{ye2026yonosplat} to AnySplat \cite{jiang2025anysplat} and DA3 \cite{lin2026depth}, using its predicted distractor maps $D_i$ for Attention Modulation and Opacity Gate, followed by robustness distillation to transfer robust modeling capabilities.
As shown in Tab.~\ref{tab:cross_backbone_transfer}, both models achieve improved performance on distractor-corrupted scenes while preserving their geometric modeling capabilities on static scenes. These results demonstrate the applicability of the proposed distractor suppression strategy across different feed-forward models.
It is worth noting that both feed-forward models use ground-truth pose inputs, thereby isolating distractor suppression from camera pose estimation error and validating the effectiveness of cross-backbone transfer in isolation; this setting differs from the pose-free approach applied to YoNoSplat \cite{ye2026yonosplat} in the main experiments on distractor suppression.

\begin{figure*}[t]
\centering
\setlength{\tabcolsep}{2pt}
\begin{tabular}{@{}cccccc@{}}
\small Source view 1 & \small Source view 2 & \small Source view 3 & \small Source view 4 & \small Rendering & \small GT \\[1pt]
\includegraphics[width=.151\textwidth]{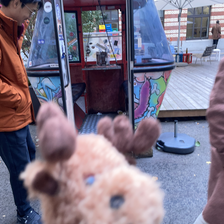} &
\includegraphics[width=.151\textwidth]{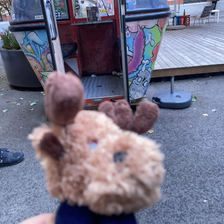} &
\includegraphics[width=.151\textwidth]{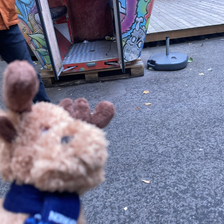} &
\includegraphics[width=.151\textwidth]{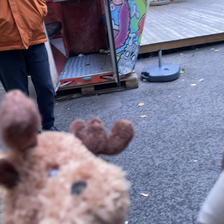} &
\includegraphics[width=.151\textwidth]{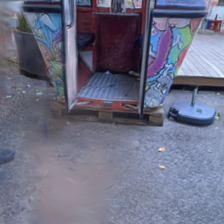} &
\includegraphics[width=.151\textwidth]{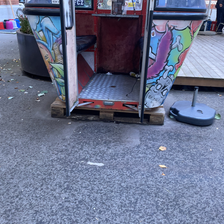} \\[1pt]
\includegraphics[width=.151\textwidth]{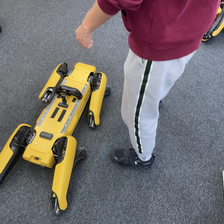} &
\includegraphics[width=.151\textwidth]{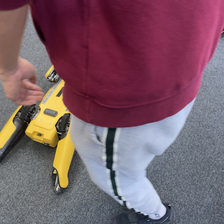} &
\includegraphics[width=.151\textwidth]{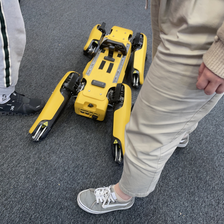} &
\includegraphics[width=.151\textwidth]{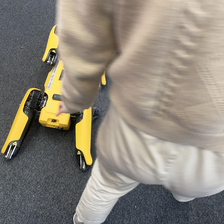} &
\includegraphics[width=.151\textwidth]{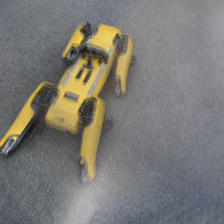} &
\includegraphics[width=.151\textwidth]{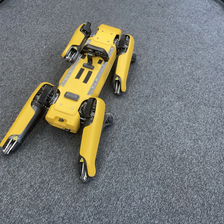} \\[1pt]
\includegraphics[width=.151\textwidth]{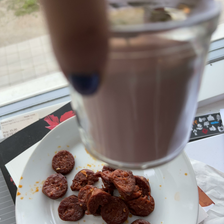} &
\includegraphics[width=.151\textwidth]{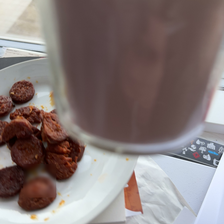} &
\includegraphics[width=.151\textwidth]{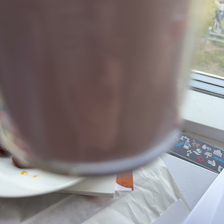} &
\includegraphics[width=.151\textwidth]{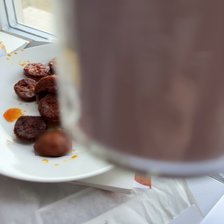} &
\includegraphics[width=.151\textwidth]{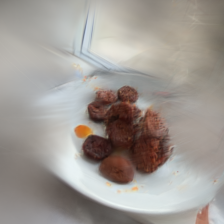} &
\includegraphics[width=.151\textwidth]{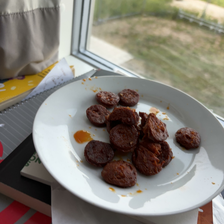} \\

\end{tabular}
\vspace{-0.4em}
\caption{\textbf{Failure cases under severe occlusion.} Four source views, novel-view renderings from DF³-3DGS and corresponding Ground-Truth views.}
  \vspace{-0.2em}
\label{fig:limitation_severe_occlusion}
\end{figure*}
\begin{figure*}[t]
\centering
\setlength{\tabcolsep}{.5pt}
\renewcommand{\arraystretch}{1.5}
\newcommand{\staticmisjudgmentbox}[4]{\put(#1,#2){\color{red}\framebox(#3,#4){}}}
\newcommand{\redboxedmask}[2]{%
  \begingroup
  \setlength{\unitlength}{\dimexpr .118\textwidth/224\relax}%
  \linethickness{.7pt}%
  \begin{picture}(224,224)
    \put(0,0){\includegraphics[width=.118\textwidth]{#1}}%
    #2%
  \end{picture}%
  \endgroup
}
\begin{tabular}{@{}c@{\hspace{2pt}}*{4}{c}@{\hspace{5pt}}*{4}{c}@{}}
\rotatebox[origin=c]{90}{\small Source view} &
\raisebox{-0.5\height}{\includegraphics[width=.118\textwidth]{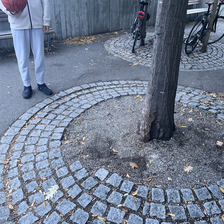}} &
\raisebox{-0.5\height}{\includegraphics[width=.118\textwidth]{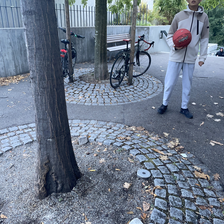}} &
\raisebox{-0.5\height}{\includegraphics[width=.118\textwidth]{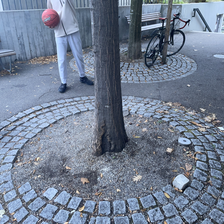}} &
\raisebox{-0.5\height}{\includegraphics[width=.118\textwidth]{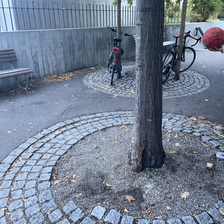}} &
\raisebox{-0.5\height}{\includegraphics[width=.118\textwidth]{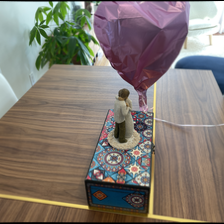}} &
\raisebox{-0.5\height}{\includegraphics[width=.118\textwidth]{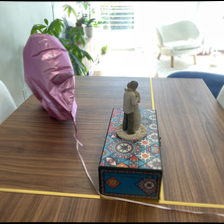}} &
\raisebox{-0.5\height}{\includegraphics[width=.118\textwidth]{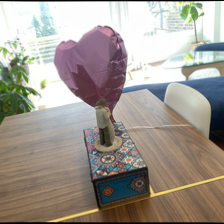}} &
\raisebox{-0.5\height}{\includegraphics[width=.118\textwidth]{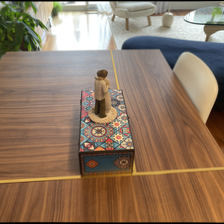}} \\[4pt] 
\rotatebox[origin=c]{90}{\small Dist. map} &
\raisebox{-0.5\height}{\includegraphics[width=.118\textwidth]{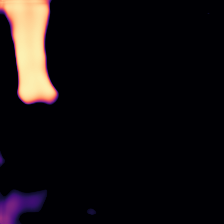}} &
\raisebox{-0.5\height}{\redboxedmask{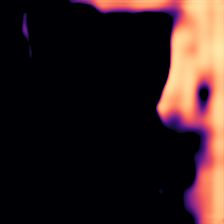}{\staticmisjudgmentbox{77}{206}{104}{16}\staticmisjudgmentbox{194}{2}{28}{220}}} &
\raisebox{-0.5\height}{\redboxedmask{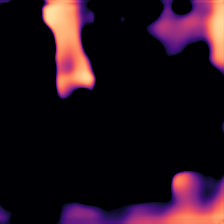}{\staticmisjudgmentbox{143}{152}{79}{67}\staticmisjudgmentbox{35}{2}{187}{72}}} &
\raisebox{-0.5\height}{\includegraphics[width=.118\textwidth]{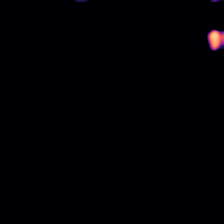}} &
\raisebox{-0.5\height}{\redboxedmask{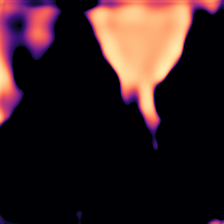}{\staticmisjudgmentbox{2}{91}{79}{131}}} &
\raisebox{-0.5\height}{\redboxedmask{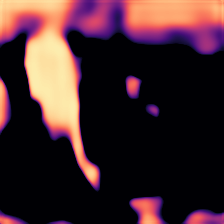}{\staticmisjudgmentbox{2}{166}{212}{56}}} &
\raisebox{-0.5\height}{\redboxedmask{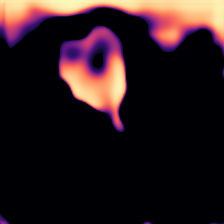}{\staticmisjudgmentbox{7}{176}{215}{46}}} &
\raisebox{-0.5\height}{\redboxedmask{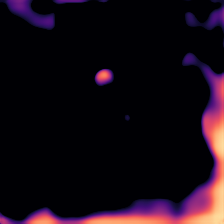}{\staticmisjudgmentbox{25}{2}{145}{38}\staticmisjudgmentbox{180}{2}{42}{156}}} \\[4pt] 
\rotatebox[origin=c]{90}{\small Rendering} &
\raisebox{-0.5\height}{\includegraphics[width=.118\textwidth]{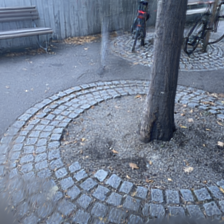}} &
\raisebox{-0.5\height}{\includegraphics[width=.118\textwidth]{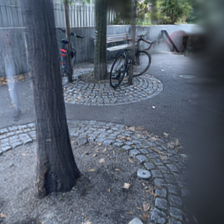}} &
\raisebox{-0.5\height}{\includegraphics[width=.118\textwidth]{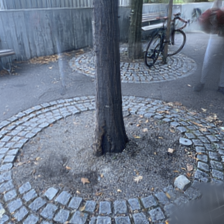}} &
\raisebox{-0.5\height}{\includegraphics[width=.118\textwidth]{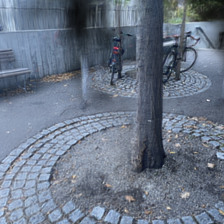}} &
\raisebox{-0.5\height}{\includegraphics[width=.118\textwidth]{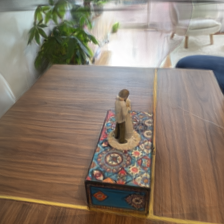}} &
\raisebox{-0.5\height}{\includegraphics[width=.118\textwidth]{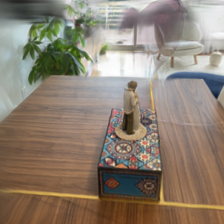}} &
\raisebox{-0.5\height}{\includegraphics[width=.118\textwidth]{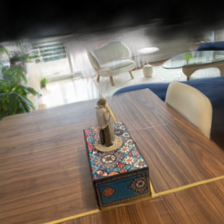}} &
\raisebox{-0.5\height}{\includegraphics[width=.118\textwidth]{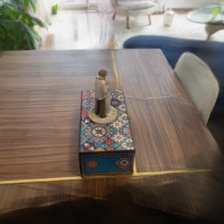}} \\
\end{tabular}
\vspace{-0.4em}
\caption{\textbf{Failure cases of static structure misjudgment.} }
  \vspace{-0.2em}
\label{fig:limitation_static_structures}
\end{figure*}

\subsection{Limitation Analysis}
DF³-3DGS still has the following limitations: 
\textbf{1) Sensitivity to severe occlusion.} Under sparse-view inputs, extensive occlusion caused by distractors can severely limit the valid observations available for recovering scene geometry, leading to missing structures or noticeable artifacts in the reconstruction results, as shown in Fig.~\ref{fig:limitation_severe_occlusion}.
\textbf{2) Misjudgment of static structures.} Under large view disparities, static structures may also produce significant reconstruction errors due to cross-view structural conflicts, and are subsequently misjudged by the model as transient distractors, which compromises the accuracy and completeness of the scene reconstruction to some extent, as shown in Fig.~\ref{fig:limitation_static_structures}.
In the future, we will focus on advanced geometric consistency modeling and observation compensation strategies, thereby improving robustness in extreme scenarios.

\end{document}